\documentclass{article}
\usepackage{iclr2027_conference,times}
\usepackage{amsmath,amssymb,amsthm,mathtools}
\usepackage{booktabs,tabularx,array}
\usepackage{threeparttable}
\usepackage{multirow}
\newcolumntype{L}[1]{>{\raggedright\arraybackslash}p{#1}}
\newcolumntype{C}[1]{>{\centering\arraybackslash}p{#1}}
\newcolumntype{Y}{>{\raggedright\arraybackslash}X}
\usepackage{microtype,xcolor,graphicx,tikz}
\usetikzlibrary{arrows.meta}
\usepackage{flafter,placeins,needspace}
\usepackage{etoc}
\usepackage[hidelinks]{hyperref}
\usepackage{url}
\usepackage[capitalize,noabbrev]{cleveref}
\newtheorem{theorem}{Theorem}
\newtheorem{lemma}[theorem]{Lemma}
\newtheorem{proposition}[theorem]{Proposition}
\newtheorem{corollary}[theorem]{Corollary}
\theoremstyle{definition}

\newcommand{\R}{\mathbb{R}}

\newcommand{\cF}{\mathcal{F}}

\newcommand{\cE}{\mathcal{E}}

\DeclareRobustCommand{\appendixtitle}[1]{{#1}}
\title{How Much Can Loops Replace Parameters? {Sharp Parameter--Computation Frontiers for Looped Neural Networks}}
\iclrfinalcopy
\author{Enming Liang$^{1,*}$, \quad Minghua Chen$^{1,2}$\thanks{\fontsize{8}{9.5}\selectfont Corresponding authors: Enming Liang (\href{mailto:enming.cityu@gmail.com}{enming.cityu@gmail.com}) and Minghua Chen (\href{mailto:minghua@cuhk.edu.cn}{minghua@cuhk.edu.cn}).}\\
$^1$Department of Data Science, City University of Hong Kong\\
$^2$School of Data Science, The Chinese University of Hong Kong, Shenzhen}
\begin{document}
\etocdepthtag.toc{main}
\maketitle

\begin{abstract}
    Reusing neural modules across depth is common in recurrent networks, iterative refinement, and recurrent-depth language models, as it enables more computation without a proportional increase in parameter storage. Despite promising recent results, how the amount and timing of reuse jointly determine approximation accuracy remains largely open. We study multi-stage looped ReLU networks with $J$ stored modules and a budget of $T$ calls. We first establish a sharp \emph{{parameter--computation frontier}}: for bounded unit-Lipschitz functions on $[0,1]^d$, the optimal worst-case uniform error is of order $(JT)^{-1/d}$ for fixed $d$ and every $1 \le J \le T$, achieved by an explicit recurrent construction with {$\widetilde O(d^2)$ parameters per module, where $\widetilde O$ hides logarithmic factors in $d$}. {Keeping the product $JT$ fixed allows fewer stored modules to be offset by proportionally more calls, preserving the approximation order.} {We then study \emph{loop allocation}---how calls are distributed and ordered across modules. For every prescribed sequence, we establish a matching error rate of order $W^{-1/d}$, where $W$ sums the number of distinct modules visited through each call. Thus two sequences with identical per-module call counts can attain different rates. The $(JT)^{-1/d}$ frontier is retained precisely when} a constant fraction of the call budget remains after a constant fraction of the modules has been visited. In particular, both calling each module for an equal number of consecutive steps and repeatedly cycling through the modules meet this condition, whereas spending most calls before reaching later modules may not. Together, these results characterize how parameter sharing and call order shape approximation under exact arithmetic.
    \end{abstract}

\section{Introduction}
\label{sec:paper-introduction}
Reusing a neural module across depth allows a model to perform more computation
without storing new weights at every step. Recurrent networks and deep
equilibrium models repeatedly apply a shared state update
\citep{elman1990finding,bai2019deq}. Algorithm unrolling and iterative
refinement use closely related repeated-update structures, with either shared
or step-specific parameters \citep{gregor2010lista,monga2021unrolling}.
Language models apply parameter sharing through cross-layer recurrence and
recurrent depth
\citep{lan2020albert,dehghani2019universal,geiping2025recurrent}.
\begin{figure}[!t]
\centering
\includegraphics[width=\linewidth]{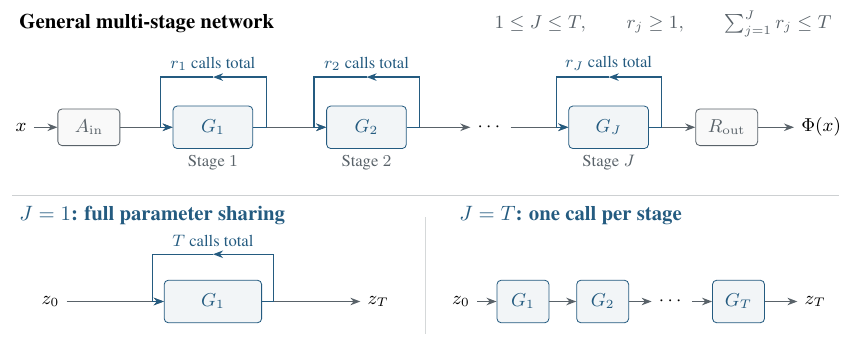}
\vspace{-7mm}
\caption{\small Multi-stage parameter sharing and its endpoints.
Stage $j$ reuses $G_j$ for $r_j$ calls.
The endpoints use one shared module ($J=1$) or one call per
separately stored module ($J=T$).
Input/output maps are omitted in the endpoint panels.
}
\label{fig:paper-decoder}
\vspace{-2mm}
\end{figure}

Despite this widespread use, how parameter sharing shapes
approximation accuracy remains insufficiently understood.
{Practical looped architectures vary where and how modules are reused.
Studies compare looping a middle block with looping the full stack
\citep[Appendix~B.4 and Table~2]{saunshi2025latent}, and grouped with interleaved calls
to shared blocks \citep[Section~3]{csordas2024moeut}.}
These choices motivate two questions: {\it how much computation can replace
parameter storage, and how does loop allocation---the distribution and
order of calls across modules---affect approximation?}

{We study uniform approximation of bounded unit-Lipschitz functions
on $[0,1]^d$ using $J$ stored ReLU modules and at most $T$ calls,
with $1\le J\le T$. Each call evaluates one complete module, whose size
depends only on $d$, not on the budgets or target accuracy.
{In our main results, we measure storage by the number of
stored real-valued weights and use exact arithmetic, following
quantitative ReLU approximation
\citep{yarotsky2018optimal,zhang2023compositions}.}
To address the first question, we consider multi-stage networks:
each module is repeated within one stage before passing its state
to the next module (\cref{fig:paper-decoder}).
For the second, we allow returns to earlier modules, including cyclic
reuse, while keeping the call sequence independent of the input and target.
{Our main results characterize the parameter--computation frontier
and the approximation rate under each prescribed call sequence.}}

\noindent$\rhd$~\textbf{A sharp {parameter--computation tradeoff}.}
We establish matching upper and lower bounds of order $(JT)^{-1/d}$ for every
$1 \le J \le T$. {Keeping $JT$ fixed trades stored modules for calls while preserving the approximation order.} The two
endpoints recover known regimes: $J=1$ recovers the $T^{-1/d}$ scale of
repeated fixed-size composition \citep{zhang2023compositions}, while
$J \asymp T$ recovers the $T^{-2/d}$ scale of fully untied deep ReLU networks
\citep{yarotsky2018optimal}.
The upper-bound construction stores local target values in module parameters
and decodes them over shifted fine grids; shared spatial features keep each
dense module at width $O(d)$, hidden depth $O(\log(d+1))$, and
{$\widetilde O(d^2)$ parameters}, adapting established spatial encoding and
sequential decoding \citep{yarotsky2020phase}. The lower bound combines signed
Lipschitz grid data, which require VC dimension of order $\varepsilon^{-d}$ at
error $\varepsilon$, with the $O_d(JT)$ capacity allowed by the parameter and
call budgets \citep{yarotsky2017error,goldberg1995bounding}.
{Appendix~\ref{app:paper-descriptions} studies how finite bit
budgets for storing weights and finite-precision arithmetic affect the
approximation guarantees.}

\noindent$\rhd$~\textbf{Loop allocation: why module order matters.}
Beyond the baseline multi-stage looped network, we allow any fixed call order,
including returns to previously visited modules. The budgets $J$ and $T$ alone
no longer determine the rate. {Let $n_t$ count the modules visited
by call $t$, and write $W=\sum_{t=1}^T n_t$. We prove matching bounds of
order $W^{-1/d}$: each module contributes according to how many calls
remain from its first visit onward. A sequence therefore retains the
$(JT)^{-1/d}$ frontier precisely when} a constant fraction of the calls remains
after a constant fraction of the modules has been reached. Thus calling each
module for roughly $T/J$ consecutive steps and cycling repeatedly through all
modules both retain the frontier, whereas spending most calls before reaching
later modules may not. {The construction loads local target codes
on first visits and decodes them in several windows, giving earlier-loaded
codes more time. The windows share a decoder, preserving the same module-size
bounds. The lower bound tracks how many parameter variables are available
to each call,}
{adapting VC-dimension techniques for piecewise-linear networks to shared
modules and first-visit times \citep{bartlett2019nearly}}.

\section{Background and related work}
\label{sec:paper-background}
\vspace{-2mm}
\begin{table}[t]
\centering
\begin{threeparttable}
\caption{Uniform approximation of scalar functions under the original resource budgets. Recurrent sequence models are discussed in the related work.}
\label{tab:paper-prior}
\scriptsize
\setlength{\tabcolsep}{3pt}
\renewcommand{\arraystretch}{1.06}
\begin{tabularx}{\linewidth}{@{}
  L{.08\linewidth} %
  L{.05\linewidth} %
  Y                 %
  L{.32\linewidth} %
  L{.27\linewidth} %
@{}}
\toprule
\textbf{Work} & \textbf{Target} & \textbf{Network map}\tnote{a} &
\textbf{Width / depth / budget}\tnote{a} & \textbf{Guarantee / error rate}\tnote{b} \\
\midrule
\citet{yarotsky2018optimal} & $\mathcal C_d$ & $\mathrm{FF}_\theta$ &
$w=2d+10$, $h=O(P/d^2)$;
$P$: NN parameter count &
$L^\infty$: $O_d(\omega_f(c_dP^{-2/d}))$ \\
\addlinespace[4pt]
\citet{zhang2023compositions} & $\mathcal C_d$ &
$A_{\mathrm{out}}\circ G^{3r+2d-1}\circ A_{\mathrm{in}}$ &
$w_g=4^{d+5}d$, $h_g=2d+3$;
$r$: loop index &
$L^\infty$: $\le6\sqrt d\,\omega_f(r^{-1/d})$ \\
\addlinespace[4pt]
\citet{zhang2026affine} & $\mathcal H_d^\alpha$ &
$\mathrm{FF}_{A\xi_f+a}$;  $\xi_f\in\mathbb R^M$ &
$w\le N_d$, $h\le L_{d,P}$;
{$N_d=O(d3^d)$};
$M$: target latent coordinates; $P$: NN parameter count &
$L^\infty$: $\asymp_{\alpha,d}[P\min\{M,P\}]^{-\alpha/d}$ \\
\addlinespace[4pt]
\textbf{This work}\tnote{c} & $\cF_d^{\mathrm{Lip}}$ &
$R_{\mathrm{out}}\circ G_J^{r_J}\circ\cdots\circ G_1^{r_1}\circ A_{\mathrm{in}}$ &
$w_g=108d+42$;
$h_g=8+\lceil\log_2d\rceil$;$\quad$
$J$: stored modules; $T$: call budget &
$L^\infty$: $\asymp_d(JT)^{-1/d}$ \\
\bottomrule
\end{tabularx}
\begin{tablenotes}[flushleft]
\scriptsize
\setlength{\itemsep}{1.5pt}
\item[] \textit{Notation.} $\mathcal C_d=C([0,1]^d)$; $\cF_d^{\mathrm{Lip}}$ and $\mathcal H_d^\alpha$ are bounded unit Lipschitz and H\"older classes on the cube ($0<\alpha\le1$).
$\omega_f$ is the modulus of continuity; $\omega_f(t)\le t$ for unit-Lipschitz targets.
\item[a] $\mathrm{FF}_\theta=A_{h+1}\circ\rho\circ A_h\circ\cdots\circ\rho\circ A_1$,
with affine $A_i$ and coordinatewise ReLU $\rho(t)=\max\{t,0\}$.
The maps $A_{\mathrm{in}}$ and $A_{\mathrm{out}}$ are affine. $R_{\mathrm{out}}$ denotes our ReLU readout and $G^r$ the $r$-fold composition of a ReLU module $G$. Subscript $g$ refers to one module.
\item[b] In the affine-latent row, $w,h$ denote width and hidden depth.
$P$ counts the generated network's parameter slots, but not the
coefficients of the fixed generator $(A,a)$. The matching rate requires
$P\ge P_d^\star$ and $\min\{M,P\}\ge4$; see
Appendix~\ref{app:paper-affine-comparison}.
\item[c] $1\le J\le T$, integer $r_j\ge1$, and $\sum_jr_j\le T$. Each module $G_j$ has {$\widetilde O(d^2)$} parameters.
The affine input and ReLU output maps are evaluated once and add
{$\widetilde O(d^2)$ parameters and operations;
$\widetilde O$ suppresses logarithmic factors in $d$.}
\end{tablenotes}
\end{threeparttable}
\vspace{-4mm}
\end{table}

\subsection{Parameter sharing in architectures and applications}
\label{sec:bg-architectures}
\vspace{-2mm}

{Parameter sharing increases effective depth without storing new weights
at every step, as in shared-layer and recurrent-depth language models
\citep{lan2020albert,dehghani2019universal,geiping2025recurrent}.
Loops also support in-context algorithm learning \citep{yang2024looped}
and combine with denoising flows or shortcut-consistency training
\citep{suleymanzade2026loopedflows,jeddi2026loopformer}.}
{A related approach, algorithm unrolling, turns iterative solvers for
signal and image processing into trainable shared or step-specific updates
\citep{gregor2010lista,monga2021unrolling}. Viewing depth as state evolution
connects these designs to residual networks and neural ODEs
\citep{he2016resnet,chen2018neuralode}. Equilibrium models define outputs
through fixed points \citep{bai2019deq,bai2020mdeq}, while adaptive computation
learns when to stop \citep{graves2016act,banino2021pondernet}.}

{These designs raise questions about how much reuse helps and where it
should occur. Studies compare sharing at matched depth
\citep{schwethelm2026recurrence}, its effects on reasoning and memorization
\citep{saunshi2025latent}, middle-layer versus full-stack repetition at matched
parameter and FLOP budgets \citep[Appendix~B.4 and Table~2]{saunshi2025latent}, and
interleaved versus grouped calls \citep[Section~3]{csordas2024moeut}.
These comparisons motivate separating call counts from call order; their
attention and input-dependent routing remain outside our ReLU model.}

\subsection{Theoretical perspectives on repeated computation}
\label{sec:bg-theory}
\vspace{-2mm}

{Universal approximation guarantees expressiveness but not resource
requirements \citep{cybenko1989approximation,leshno1993nonpolynomial}.
Matching approximation bounds establish optimal rates for a given function
class, norm, and architecture. For Lipschitz targets at fixed dimension,
$P$ regular-grid values give error $O(P^{-1/d})$, whereas $P$-parameter deep
ReLU networks attain $O(P^{-2/d})$ through potentially discontinuous weight
selection \citep{yarotsky2018optimal}. Encoding grid values in real weights
and decoding them through layers explains this gain
\citep{yarotsky2020phase}; see \cref{app:paper-approximation-background}
for further background.}

Accuracy can also improve with fixed module size: repeated ReLU composition and
fixed recurrent neural networks (RNNs) establish this for continuous and
one-dimensional targets, respectively
\citep{zhang2023compositions,abadie2026rnn}. Sequence-model guarantees concern
maps between sequences, under length, regularity, and error assumptions that
differ from scalar uniform approximation
\citep{schaefer2007rnn,jiao2024rnn,xu2025looped}. Other constructions separate
target information from computation, either through a few target-dependent
(intrinsic) parameters and decoders whose size depends on accuracy
\citep{shen2022intrinsic}, or through composition over a fixed module
vocabulary \citep{cai2024vocabulary}.
{A fixed affine map can generate the weights of a feedforward
network from $M$ target-dependent coordinates. With deployed parameter
budget $P$, this affine-latent model attains the analogous $(PM)^{-1/d}$
rate for Lipschitz targets under its budget conditions with $M\le P$.
The explicit construction has a feedforward width bound of $O(d3^d)$
\citep{zhang2026affine}. Our looped construction attains $(JT)^{-1/d}$
with reusable modules of width $O(d)$ and $\widetilde O(d^2)$ parameters
each.}
Table~\ref{tab:paper-prior} compares uniform approximation of scalar functions
under the original budgets; dimension-dependent costs appear in
{\cref{app:paper-resource-comparison,app:paper-affine-comparison}}.

The approximation rates above assume exact arithmetic, while storage can be measured in more than one way.
Capacity bounds connect real parameter counts and computation to approximation lower bounds
\citep{goldberg1995bounding,koiran1998vc,bartlett2019nearly,siegel2024optimal},
whereas encoding entropy measures the bits needed to describe an accurate
approximant \citep{yarotsky2020phase,guhring2021encodable}.
{Quantized-weight} networks involve a separate depth--precision tradeoff
\citep{ou2024three}.

{Beyond approximation rates, computational and dynamical analyses study
what repeated updates can compute and retain. {A looped Transformer can
execute programs supplied in its input, which also serves as working memory
\citep{giannou2023programmable}; a fixed recurrent ReLU network can approximate
computable functions whose codes are supplied in its initial input
\citep{bournez2025universal}.}
{Hard-attention Transformers are Turing complete under arbitrary-precision
computation \citep{perez2021turing}, while looped Transformers can simulate
chain-of-thought steps using additional tokens and model capacity
\citep{saunshi2025latent}.}
Circuit bounds for fixed-depth, log-precision Transformers further clarify
the role of depth and precision \citep{merrill2023parallelism}.
Fixed-weight recurrent models also approximate continuous functions from
prompts whose length supplies both target information and recurrent steps
\citep{petrov2024incontext}.
From a dynamical perspective, contractive RNNs forget older inputs
\citep{miller2019stable}. Monotone equilibrium networks admit convergent
solvers \citep{winston2020monotone}, modern Hopfield networks retrieve
patterns through attractor dynamics \citep{ramsauer2021hopfield}, and
idealized self-attention exhibits long-time clustering
\citep{geshkovski2025perspective}.
Implicit-model theory characterizes locally Lipschitz maps as fixed points
of target-dependent operators shared across iterations, subject to regularity
and contraction conditions but no finite ReLU parameter budget
\citep{liu2026implicit}. Together, these results describe both the expressive
benefits of iteration and the information it can lose.}

These perspectives suggest that both the stored information and the time at
which it becomes available can matter, but they do not quantify the joint
effect within a bounded-size shared-module network. We therefore ask how the
best uniform approximation error for bounded Lipschitz functions scales with
$J$ stored ReLU modules and $T$ calls, and which fixed call orders preserve
that scale. Our results answer both questions while keeping the
dimension-dependent local costs explicit.

\section{Multi-stage looped networks}
\vspace{-2mm}

\label{sec:paper-model}
{We first formalize the baseline multi-stage model in
\cref{fig:paper-decoder}. The number $J$ counts distinct stored modules, while
$T$ bounds their complete evaluations. {The size of each local component
is bounded in terms of $d$ alone, independently of $J$, $T$, and the target
accuracy.}}

\textbf{Stages and calls.}
Write $G^r$ for $r$-fold composition. A multi-stage network is
\begin{equation}
 \Phi=R_{\mathrm{out}}\circ G_J^{r_J}\circ\cdots\circ G_1^{r_1}
                  \circ A_{\mathrm{in}},
 \qquad 1\le J\le T,\quad r_j\ge1,\quad \sum\nolimits_{j=1}^Jr_j\le T.
 \label{eq:paper-stagewise}
\end{equation}
{{The affine map $A_{\mathrm{in}}:\mathbb R^d\to\mathbb R^m$
initializes a state $z\in\mathbb R^m$. Each ReLU module
$G_j:\mathbb R^m\to\mathbb R^m$ updates this state, and the ReLU readout
$R_{\mathrm{out}}:\mathbb R^m\to\mathbb R$ returns the approximation. Both the modules and the readout are feedforward
networks built from affine maps and coordinatewise ReLUs.}
{Stage $j$ applies $G_j$ for $r_j$ consecutive calls before passing the
state to the next stage.}
A module call evaluates all of its internal layers; the
input and output maps are each evaluated once. Repeated calls reuse the same
parameters. Distinct stored modules are counted separately. {Thus $J=1$
gives full sharing. When $J=T$, the budget forces $r_j=1$ for every $j$,
giving one separately stored module per call.}}

\textbf{Module size and resource counts.}
{We count real-valued weights and evaluate the network in exact
arithmetic.}
{We fix an upper bound $m\le m_d=O(d)$ on the state dimension, and bounds
$q_d,u_d=\widetilde O(d^2)$ on the stored parameters and scalar operations
of each module and each input or readout map. Here $\widetilde O$ suppresses
logarithmic factors in $d$.
{The constants in these bounds are fixed throughout; the constructions
below satisfy them.}}
Let $P$ count all stored scalar parameters, including the input and output maps,
and {let $U$ count all executed scalar arithmetic and ReLU operations.}
Then $P\le q_d(J+2)$ and $U\le u_d(T+2)$.
Thus $J$ controls parameter storage and $T$ controls executed computation, up to
dimension-dependent local costs.

\textbf{Functions and error.}
Fix $d\ge1$ and consider $ \cF_d^{\mathrm{Lip}}
=\{f:[0,1]^d\to[-1,1]:|f(x)-f(y)|\le\|x-y\|_2
                   \text{ for all }x,y\}$.
We measure error by $\|f-\Phi\|_\infty=\sup_{x\in[0,1]^d}|f(x)-\Phi(x)|$.
{A common Lipschitz bound $L_0\ge1$ changes only the error constant:
apply the unit-Lipschitz result to $f/L_0$ and rescale the output.}
We write
$a\lesssim_d b$ for $a\le C_db$, where
$C_d>0$ depends only on $d$ and the fixed module-size bounds;
$\gtrsim_d$ reverses the inequality and $\asymp_d$ means both hold.
Other subscripts allow the indicated additional dependence.

\textbf{Worst-case approximation error.} {For fixed local size bounds
$m_d,q_d,u_d$ and budgets $J,T$, define}
\begin{equation}
      \cE_d(J,T)=\inf_{\mathcal A}\ \sup_{f\in\cF_d^{\mathrm{Lip}}}\
            \inf_\theta\|f-\Phi_{\mathcal A,\theta}\|_\infty.
      \label{eq:paper-minimax}
\end{equation}
{{Here} the outer optimization ranges over admissible
contiguous multi-stage designs of the form \eqref{eq:paper-stagewise}
{within these size bounds}. A
design $\mathcal A$ specifies the architectures of $A_{\mathrm{in}}$,
$R_{\mathrm{out}}$, and the modules $G_1,\ldots,G_J$, the stage lengths
$r_1,\ldots,r_J$, and all target-independent coefficients. These
choices may depend on $(d,J,T)$ but not on the target function. Once
$\mathcal A$ is fixed, we choose the real parameters $\theta$ separately
for each target $f$.}
{Thus the outer infimum may choose the stage lengths, while calls to each
module remain in one consecutive stage.}

\section{The approximation frontier of multi-stage loops}
\label{sec:paper-frontier}

\begin{figure}[t]
\centering
\begin{minipage}[b]{.57\linewidth}
    \centering
    \includegraphics[width=\linewidth]{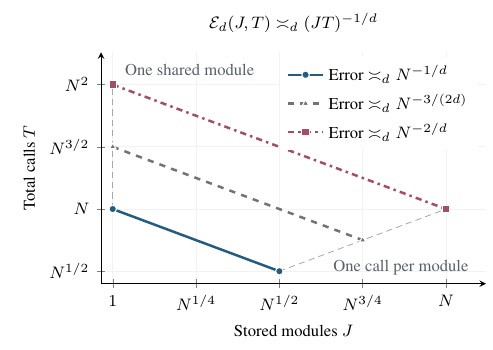}
    {\footnotesize\color[HTML]{596269} (a) Parameter--computation tradeoff}
    \end{minipage}\hfill
\begin{minipage}[b]{.41\linewidth}
\centering
\includegraphics[width=\linewidth]{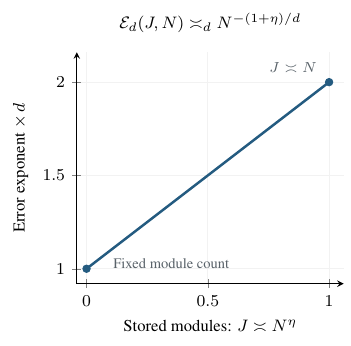}
{\footnotesize\color[HTML]{596269} (b) Accuracy at fixed calls}
\end{minipage}
\vspace{-2mm}
\caption{\small Two views of the {parameter--computation tradeoff}.
(a) At a fixed error order, more stored modules require fewer calls.
(b) At a fixed call budget $T=N$, storing $J\asymp N^\eta$ modules
gives error of order $N^{-(1+\eta)/d}$.
Both panels fix $d$ and the local size bounds; $N$ is a common reference scale.}
\label{fig:paper-frontiers}
\vspace{-2mm}
\end{figure}

\begin{theorem}[Uniform approximation frontier]
\label{thm:paper-main}
{For all integers $T\ge1$ and $1\le J\le T$, the optimal worst-case
uniform approximation error satisfies}
\begin{equation}
 c_d(JT)^{-1/d}\le\cE_d(J,T)
 \le C\sqrt d\,(JT)^{-1/d},
 \label{eq:paper-frontier}
\end{equation}
{where $c_d>0$ depends only on $d$ and the fixed local size bounds,
and $C>0$ is absolute.}
{The upper bound is attained by a fixed local ReLU architecture, independent of $J$ and
$T$, with dense modules of state dimension and width $O(d)$,}
hidden depth $O(\log(d+1))$, and $O(d^2\log(d+1))$ parameters per module.
The input and output maps are stored and evaluated once and together add
$O(d^2\log^2(d+1))$ parameters and operations.
{Parameter counts include all matrix entries and biases.} Every admissible
design satisfies the same worst-case lower bound.
\end{theorem}
\textbf{{Trading parameters for computation.}}
The product $JT$ acts as the effective approximation budget. At fixed dimension,
the relation $JT\asymp_d\varepsilon^{-d}$ describes the tradeoff between {stored modules and calls} at accuracy $\varepsilon$: using fewer stored modules requires
proportionally more calls. Equivalently,
\[
  T\asymp_d\frac{\varepsilon^{-d}}{J},\quad \forall\;
  1\le J\lesssim_d\varepsilon^{-d/2},
\]
up to integer rounding. {The endpoints make this tradeoff concrete: a
single shared module needs $T\asymp_d\varepsilon^{-d}$ calls, while one call
per module gives $J=T\asymp_d\varepsilon^{-d/2}$. For error $N^{-1/d}$, the
intermediate choice $(J,T)\asymp(N^{1/4},N^{3/4})$ lies between
$(1,N)$ and $(N^{1/2},N^{1/2})$; all three have $JT\asymp N$, as shown in
\cref{fig:paper-frontiers}(a).}
{Including the input and output maps, the construction uses
$\widetilde O(Jd^2)$ stored parameters and $\widetilde O(Td^2)$ scalar
operations; Equation~\eqref{eq:paper-main-dense-cost} in Appendix~\ref{app:paper-log-depth} gives the explicit totals.}

\textbf{The approximation cost of sharing.}
{At a fixed call budget $T$, the cost of sharing appears in three
representative rates:}
\begin{equation}
 \cE_d(1,T)\asymp_d T^{-1/d},\qquad
 \cE_d(J,T)\asymp_d T^{-3/(2d)}\ \text{for }J\asymp T^{1/2},\qquad
 \cE_d(T,T)\asymp_d T^{-2/d}.
 \label{eq:paper-sharing-cost}
\end{equation}
{The middle case illustrates partial sharing. More generally,
\cref{fig:paper-frontiers}(b) shows the full interpolation: if
$J\asymp T^\eta$ with $0\le\eta\le1$, the error is of order $T^{-(1+\eta)/d}$.}
Relative to the untied endpoint, parameter sharing incurs an error ratio
$\cE_d(J,T)/\cE_d(T,T)\asymp_d(T/J)^{1/d}$.
Consequently, matching the untied error within a budget-independent
constant requires $J\asymp T$.
$J\asymp T/\log T$ has the same polynomial exponent but
still loses a factor $(\log T)^{1/d}$. {At $J=1$, the rate matches the
uniform upper bound for repeated fixed-size composition
\citep[Theorem~1.3]{zhang2023compositions}; the matching lower bound follows
from \cref{thm:paper-main}.} The untied endpoint agrees with
the optimal deep-ReLU scale \citep{yarotsky2018optimal}.

\textbf{{The bit cost of the frontier.}}
{Our construction keeps the same error order with fewer stored
weights by encoding longer descriptions in those weights and using
more calls to decode them. Let $I$ be the number of bits available to
select the complete target-dependent parameter assignment through a fixed
rule. Under exact evaluation, the optimal error is of order
$[1+\min\{I,JT\}]^{-1/d}$ (\cref{prop:paper-global} in
Appendix~\ref{app:paper-total-descriptions}). At fixed $I$, the error follows
the $(JT)^{-1/d}$ rate until $JT$ reaches the scale of $I$, after which it
stays of order $(1+I)^{-1/d}$. Attaining the full frontier therefore requires
$\Omega_d(JT)$ bits of target description.}

{To count the cost of storing the selected weights, let $S$ be the
total bit budget for the coefficient arrays, including fixed entries,
the input and output maps, and separately stored copies. With the encoding
in Appendix~\ref{sec:paper-coefficient-bits} and exact evaluation, the
optimal error is of order $[1+\min\{S,JT\}]^{-1/d}$ for $S\ge C_dJ$
(\cref{prop:paper-dense-storage} in Appendix~\ref{sec:paper-dense-storage}).
Reaching the full frontier under this encoding therefore requires
$\Omega_d(JT)$ bits of actual storage. The construction attains it
with $O_d(JT)$ stored bits. For example, fix $T$ and take a common
budget $S$ that is a sufficiently large multiple of $T^2$. Then $S\ge JT$
for every $J\le T$, so the two endpoints in \eqref{eq:paper-sharing-cost}
have error orders $T^{-1/d}$ and $T^{-2/d}$ under the same storage budget.}

{The lower bound on the target description length $I$ also tells us
how large a common bit allowance for the components must be. If each module and end map selects
its weights from a fixed codebook using at most $\ell$ bits, the complete
target description uses at most $(J+2)\ell$ bits. Attaining the frontier
therefore requires a common allowance of at least order $T$ bits per
component; conversely, $\ell\ge C_dT$ suffices for sufficiently large $T$
(\cref{thm:paper-local} in
Appendix~\ref{app:paper-local-descriptions}).}

\subsection{Proof scheme}
\label{sec:paper-construction}
{The upper bound stores encoded local function values in module
parameters and recovers them through repeated calls, adapting
real-weight encoding and digit extraction
\citep{yarotsky2018optimal,yarotsky2020phase,zhang2023compositions}.
Sharing spatial features across shifted grids ensures uniform accuracy
with small modules. The lower bound combines Lipschitz grid packings
with parameter--runtime bounds on VC dimension
\citep{yarotsky2017error,goldberg1995bounding}.}
{The complete proof appears in Appendix~\ref{app:paper-main-proof}.}

\textbf{Upper bound.} {We first construct a uniform approximant for a given
grid, then fit its resolution to the storage and call budgets.}

{\textit{(i) Encode and decode local values.}
Divide the domain into $B$ coarse blocks, each containing $F$ fine cells.
{The fine cells have side length of order $(BF)^{-1/d}$}, so Lipschitz continuity
bounds the variation within each cell by $O(\sqrt d\,(BF)^{-1/d})$.
Along a path of adjacent cells, grid-scale quantization makes successive
integer values differ by only $-1$, $0$ or $1$. Each block's first value
(the anchor) and increments are stored in a real-valued code.
{Each of the $B$ stored modules holds one such code per grid.}
The network scans the blocks to select the input's code, then repeats the
last module to recover the value for its fine cell, reading one digit per
update. Loading takes $B$ calls, anchor recovery takes
$L=O(\log(BF+1))$, and fine-cell traversal takes $F$.
{\Cref{fig:paper-spatial-construction} in Appendix~\ref{app:paper-main-proof}
illustrates this one-grid process.}
Longer codes therefore require more calls without enlarging the module
(\cref{app:paper-decoder-tools,lem:paper-log-decoder}).}

{\textit{(ii) Ensure uniform accuracy.}
{Continuous selectors may mix codes near grid boundaries. We combine
$2d+1$ shifted grids so that at least $d+1$ predictions are accurate at every
input, then take their median with a ReLU output network. A coordinatewise
median-of-three construction provides a related boundary-repair precedent
\citep[Lemma~3.4]{lu2021smooth}; the simultaneous-shift guarantee used here is
proved in \cref{lem:paper-shifted-grids}.}
The copies share coordinate features while retaining separate codes and
decoded values, keeping state dimension and width at $O(d)$.
All copies advance in one call; the median is evaluated once.
{The module realization has depth $O(\log(d+1))$
(\cref{app:paper-log-depth}).}}

{\textit{(iii) Fit the resource budgets.}
The construction gives}
\begin{equation}
 \text{error}\le C\sqrt d\,(BF)^{-1/d},\qquad
 \text{stored modules}=B,\qquad \text{calls}=B+L+F.
 \label{eq:paper-decoder-budget}
\end{equation}
{For sufficiently large $T$, choose $B\asymp_d J$ while reserving a
constant fraction of calls for fine-cell updates
{($F\asymp_d T$ with $B+L+F\le T$)}, giving $BF\gtrsim_d JT$.
Appendix~\ref{app:paper-budget-completion} gives the integer grid sizes
and shows that zero output suffices for smaller $T$ (\cref{thm:paper-log-frontier}).
{At $J=1$, the single module stores one code per shifted grid.
Its first call loads the codes into the state, and later calls read
them digit by digit. At $J=T$, about $T/8$
modules supply codes, up to grid rounding; splitting repeated calls into
separately stored copies and adding identity stages where needed gives one
call per stage (\cref{lem:exact-stage-count}).}}

\textbf{Lower bound.}
{We compare the labelings required for approximation with network capacity.}

{\textit{(i) Approximation requires many labelings.}
On a suitably spaced grid of order $\varepsilon^{-d}$ points, every
assignment of values $\pm\varepsilon$ extends to a unit-Lipschitz function.
Uniform error below $\varepsilon$ requires realizing every binary labeling
of these points, hence VC dimension at least of order $\varepsilon^{-d}$
{\citep[proof of Theorem~4, Eq.~(38)]{yarotsky2017error}}.}

{\textit{(ii) Storage and calls limit capacity.}
For each fixed design $\mathcal A$, the parameter--runtime bound gives
\citep[Theorem~2.3]{goldberg1995bounding}}
\[
 \operatorname{VCdim}\{x\mapsto\mathbf1[\Phi_{\mathcal A,\theta}(x)>0]:\theta\}
 \le C(P+1)(U+1)\le C_dJT.
\]
{The last inequality uses the fixed local size bounds: stored parameters
scale with $J$, and executed computation scales with $T$. Combining the two
estimates gives $\varepsilon^{-d}\lesssim_d JT$, hence the lower rate
$(JT)^{-1/d}$. This holds for every admissible contiguous multi-stage design,
whereas the upper bound uses a particular call allocation.
The full lower-bound argument appears in \cref{app:paper-capacity}.}

\begin{figure}[t]
\centering
\includegraphics[width=\linewidth]{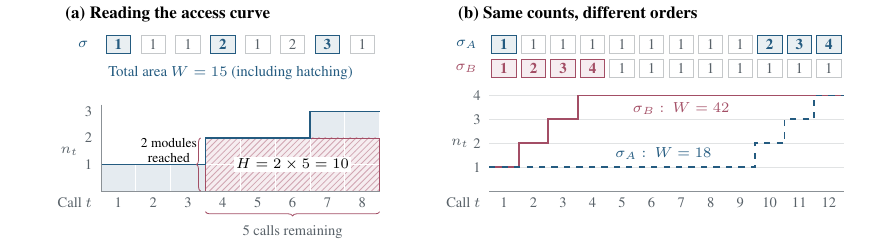}
\caption{\small {Shaded boxes mark first visits.
(a) The full area under the access curve is $W$; the largest right-aligned rectangle has area $H$.
(b) With identical per-module call counts, earlier first visits increase the access area from $18$ to $42$.}}
\label{fig:paper-access-curve}
\end{figure}

\section{How call allocation affects approximation}
\label{sec:paper-allocation}
{Looped architectures differ not only in how often they reuse modules,
but also in how they arrange the calls. For example, interleaved
$(G_1,G_2,G_1,G_2,G_1,G_2)$ and grouped
$(G_1,G_1,G_1,G_2,G_2,G_2)$ calls have been compared
for two shared blocks \citep{csordas2024moeut}.
We therefore extend the multi-stage model to any predetermined sequence
of $T$ calls to $J$ stored modules, allowing returns to earlier modules.
{We ask how the prescribed sequence determines the approximation
rate, which sequences retain the parameter--computation frontier, and
whether changing call order alone can change the rate.}}

{Fix $\sigma=(\sigma_1,\ldots,\sigma_T)$, where
$\sigma_t\in\{1,\ldots,J\}$ identifies the module called at step $t$.
The sequence is independent of the input and target, and each module
appears at least once. All calls to the same module share its parameters:}
\begin{equation}
 z_0=A_{\mathrm{in}}(x),\qquad
 z_t=G_{\sigma_t}(z_{t-1}),\qquad
 \Phi(x)=R_{\mathrm{out}}(z_T).
 \label{eq:paper-call-sequence}
\end{equation}
{For fixed $\sigma$, let $\mathfrak D_d(\sigma)$ be the admissible network
designs, including target-independent coefficients, under the same local
size bounds as before.}
{As in \eqref{eq:paper-minimax}, the optimal worst-case error for this
prescribed sequence is}
\begin{equation}
\cE_d(\sigma):=
\inf_{\mathcal A\in\mathfrak D_d(\sigma)}
\sup_{f\in\cF_d^{\mathrm{Lip}}}\inf_\theta
\|f-\Phi^\sigma_{\mathcal A,\theta}\|_\infty,
\label{eq:paper-sequence-minimax}
\end{equation}
where $\Phi^\sigma_{\mathcal A,\theta}$ denotes the network above.
{The design is chosen for the whole function class, while $\theta$ is
fitted separately to each target function.}

{Beyond the total storage and call budgets, the sequence determines when
each module first becomes available. Calls made before a module's first visit
cannot use its parameters; later calls can build on the information it has
introduced into the state. We therefore track how many modules have been
visited at each call and how much computation remains once they are available.}

{Relabel modules by first appearance and define
$\tau_j=\min\{t:\sigma_t=j\}$, so $1=\tau_1<\cdots<\tau_J$.
Let $n_t=\#\{j:\tau_j\le t\}$ count the modules visited by call $t$.
The step function $t\mapsto n_t$ is the \emph{access curve}, illustrated in
\cref{fig:paper-access-curve}(a). We measure both its total area $W$ and the
area $H$ of its largest right-aligned rectangle:}
\begin{equation}
 \begin{aligned}
 W(\sigma)&=\sum_{t=1}^T n_t, &
 H(\sigma)&={\max_{1\le t\le T}n_t(T-t+1)}.
 \end{aligned}
 \label{eq:paper-schedule-quantities}
\end{equation}
{Module $j$ contributes one to $n_t$ from call $\tau_j$ through $T$, so
$W=\sum_{j=1}^J(T-\tau_j+1)$. This area determines the approximation rate
and satisfies $W\le JT$ since $n_t\le J$. At call $t$, the rectangle has
height $n_t$ and width $T-t+1$, including the current call. Its largest
possible area $H$ tells us when the sequence reaches the budget frontier.}

\Needspace{3\baselineskip}
\begin{theorem}[Uniform approximation with a prescribed call sequence]
\label{thm:paper-allocation}
{Under exact evaluation and the fixed local size bounds, every
prescribed sequence $\sigma$ of $T$ calls visiting all $J$ modules satisfies}
\begin{equation}
 {c_d W(\sigma)^{-1/d}\le\cE_d(\sigma)
              \le C_d W(\sigma)^{-1/d},}
 \label{eq:paper-allocation}
\end{equation}
{where $c_d,C_d>0$ depend only on $d$ and the local size bounds,
not on $J,T$ or $\sigma$. In particular,
$\cE_d(\sigma)\ge c_d(JT)^{-1/d}$ since $W(\sigma)\le JT$.
The upper bound is attained with state dimension and module width
$O(d)$, hidden depth $O(\log(d+1))$, and $\widetilde O(d^2)$ parameters
per module, while executing every call in $\sigma$.
The multi-window construction and its exact dimensions are established in
\cref{lem:paper-multi-window-upper} of Appendix~\ref{app:paper-multi-window};
the lower bound is proved in Appendix~\ref{app:paper-sequence-capacity}.}
\end{theorem}

\phantomsection\label{sec:paper-timing-criterion}
\textbf{When is the frontier retained?}
{Fix $d$ and consider a family of prescribed sequences as $J,T$ vary.
By \cref{thm:paper-allocation}, the family retains the frontier precisely
when $W$, or equivalently $H$, is of order $JT$, with constants independent
of the budgets (Appendix~\ref{app:paper-sequence-consequences}):}
\begin{equation}
 \cE_d(\sigma)=O((JT)^{-1/d})
 \quad\Longleftrightarrow\quad W(\sigma)=\Omega(JT)
 \quad\Longleftrightarrow\quad H(\sigma)=\Omega(JT).
 \label{eq:paper-sequence-criterion}
\end{equation}
For every $1\le J\le T$, three families of call sequences retain the frontier:
\textit{{balanced grouped calls}} {(roughly $T/J$ consecutive calls per module)},
\textit{repeated cycles} (with a final partial cycle if needed), and
\textit{an initial full pass} (visit all $J$ modules once before any further reuse).
Their access curves are shown in
\cref{fig:paper-sequence-access-comparison}(b--d) of
Appendix~\ref{app:paper-sequence-consequences}.

{What these patterns share is visible in the rectangle: at some call
$t$, its height $n_t$ is a fixed fraction of $J$ or more, and its width
$T-t+1$ is a fixed fraction of $T$ or more. The remaining calls can thus
use information from many modules, even when the sequence returns to an
earlier one. Since neither side can exceed its respective budget, such a
rectangle exists precisely when $H$ is of order $JT$. This gives a necessary
and sufficient timing condition; the fractions may depend on the fixed
error multiplier (\cref{cor:paper-timing} in
Appendix~\ref{app:paper-sequence-consequences}).}

\textbf{Same counts, different orders.}
{The condition asks whether enough calls remain after many modules
have been visited. Per-module call counts alone cannot answer this:
the two sequences below have identical counts for every module.
Both call $G_1$ $T-J+1$ times and every other module once, but place
the extra calls to $G_1$ before or after the other modules are reached:}
\begin{equation}
 \begin{aligned}
 \sigma_A=\bigl(\underbrace{1,\ldots,1}_{T-J+1\text{ calls}},
                       2,\ldots,J\bigr), \qquad
 \sigma_B=\bigl(1,2,\ldots,J,
                   \underbrace{1,\ldots,1}_{T-J\text{ calls}}\bigr).
 \end{aligned}
 \label{eq:paper-same-count-sequences}
\end{equation}
{Modules $2,\ldots,J$ are first visited after
$T-J+1$ calls in $\sigma_A$ but within the first $J$ calls of $\sigma_B$.
{For $J=4$ and $T=12$, the earlier first visits in $\sigma_B$ raise its
access curve sooner, increasing the total area from $18$ to $42$
(\cref{fig:paper-access-curve}(b)).} In general,
{$W$ is of order $T+J^2$ for $\sigma_A$, and of order $JT$
for $\sigma_B$. Applying \cref{thm:paper-allocation} gives}}
\begin{equation}
 \cE_d(\sigma_A)\asymp_d(T+J^2)^{-1/d},\qquad
 \cE_d(\sigma_B)\asymp_d(JT)^{-1/d}.
 \label{eq:paper-same-count-rates}
\end{equation}
{
For $J\asymp\sqrt T$, the two error orders are $T^{-1/d}$ and
$T^{-3/(2d)}$. The extra calls to $G_1$ thus support a better
approximation rate when the other modules have already been visited.
In $\sigma_A$, the long initial loop can use information stored in
$G_1$, but not information first encountered in $G_J$.

These are best-approximation rates for separately designed and fitted
networks, as specified by \eqref{eq:paper-sequence-minimax}; they do
not compare two call orders of one trained network.
For this pair, the order gap appears only in the intermediate regime when both $J$ and
$T/J$ grow without bound, such as $J\asymp\sqrt T$.
If $J$ stays bounded, every sequence has
error of order $T^{-1/d}$; if $J\asymp T$, every sequence has error of
order $T^{-2/d}$, matching the untied deep-ReLU endpoint
\citep{yarotsky2018optimal}. Thus, with $J\asymp T$, call order may
affect constants but cannot change the minimax approximation rate.

}

{The comparison above allows each module to store real-valued weights.
If a finite bit budget limits what each module can store, early access is
useful only to the extent that the module can supply target information.
When the input map, initialization and readout are target-independent,
suitably chosen codebooks attain the full frontier precisely when a fixed
fraction of the modules each have a budget of at least a constant multiple
of $T$ bits and are reached with a fixed fraction of the calls remaining
(Appendix~\ref{app:paper-unequal-descriptions}).}

\subsection{Proof scheme}
\textbf{Upper bound.}
{With a single decoding window, codes loaded early must wait for the
last selected module before decoding can begin
(Appendix~\ref{app:paper-sequence-upper}). To use those earlier calls, we
group modules by how many calls remain at their first visit and give each
group its own decoding window once its codes are available. Earlier groups
receive longer windows and can encode larger spatial blocks, all at the
same fine-grid resolution. For each shifted grid, an input needs only the
code for its own block, so all blocks in a group can share one window.
Together the groups resolve a number of fine cells of order
$\sum_j(T-\tau_j+1)=W$, giving uniform error $O_d(W^{-1/d})$.
Successive windows reuse the same working state, so the module size does
not increase (Appendix~\ref{app:paper-multi-window}).}

{\textbf{Lower bound.} A return to a module reuses its weights, so
call $t$ depends on the weights of at most $n_t$ modules. We group calls
with comparable $n_t$ and count each group's activation patterns from
the signs of polynomials in the available parameters
\citep[Section~4 and Lemma~17]{bartlett2019nearly}. The leading term in
the bound on the logarithm of the number of output labelings is then at
most $C_d\sum_t n_t=C_dW$. \Cref{lem:paper-allocation-capacity} in
Appendix~\ref{app:paper-sequence-capacity} controls the remaining
logarithmic term and gives VC dimension $O_d(W)$.
The same Lipschitz grid argument as before then yields error
$\gtrsim_d W^{-1/d}$.}

\section{Extensions to other norms and regularity}
\label{sec:paper-generalizations}
\vspace{-2mm}
{We also extend the multi-stage approximation result (Theorem \ref{thm:paper-main}) to finite $L^p$
error and H\"older targets.}

\textbf{Finite \texorpdfstring{$L^p$}{Lp} error.}
\label{sec:paper-finite-lp}
{For $1\le p<\infty$ with Lebesgue measure on the cube, bounded errors
on sufficiently thin transition regions can be tolerated, so a single decoder
and an affine readout replace the shifted copies and median.
A single repeated module already attains the Lipschitz $T^{-1/d}$ rate
with five hidden layers \citep[Theorem~1.1]{zhang2023compositions}.
Our multi-stage construction attains the joint $(JT)^{-1/d}$ upper rate for
all $1\le J\le T$ with constant-depth modules and one decoding update per call.
Its full costs are $P=O((J+1)d^2)$ and $U=O((T+1)d^2)$
(\cref{prop:paper-finite-lp}). The construction and proof appear in
\cref{app:paper-finite-lp}.}

\textbf{H\"older targets with uniform error.}
{For $[-1,1]$-valued targets satisfying
$|f(x)-f(y)|\le\|x-y\|_2^\alpha$, $0<\alpha\le1$,
rescaling the quantization yields the sharp uniform rate $(JT)^{-\alpha/d}$
without changing the decoder architecture or resource counts
(\cref{cor:paper-holder}). Thus lower regularity slows approximation,
while $\alpha=1$ recovers the Lipschitz result. The proof appears in
\cref{app:paper-holder}.}

\section{Discussion}
\label{sec:paper-discussion}
\vspace{-2mm}
{Together, our results answer how much repeated
computation can replace stored parameters in these looped networks. For bounded
unit-Lipschitz targets, $J$ stored modules and $T$ calls attain the sharp
uniform-error order $(JT)^{-1/d}$ when the calls are suitably arranged;
keeping $JT$ fixed lets more calls compensate for fewer modules. The
arrangement matters because a module's parameters cannot be used before its
first call. {For a prescribed sequence, the matching rate
$W^{-1/d}$ quantifies this effect through the total area under its access
curve.} Even with identical call counts per module, delaying access to
some modules can worsen the rate, whereas returning to an earlier module after
the others have been reached can preserve the frontier.}

{The frontier counts real-valued parameters under exact arithmetic, as is
standard in these approximation results
\citep{yarotsky2018optimal,yarotsky2020phase,zhang2023compositions}.
Thus a small parameter count need not mean a short description of the target.
If the complete target-dependent parameter assignment is limited to $I$ bits,
the minimax error is of order $[1+\min\{I,JT\}]^{-1/d}$
(Appendix~\ref{app:paper-total-descriptions}). Once $JT>I$, more calls cannot
improve this order because there is no more target information to decode.}
{Counting the bits in the coefficient arrays themselves gives a
corresponding storage requirement for a prescribed sequence $\sigma$.
Under the encoding of Appendix~\ref{sec:paper-dense-storage}, attaining
error of order $W(\sigma)^{-1/d}$ requires order $W(\sigma)$ stored bits,
and the multi-window construction achieves this cost.}

{How precisely must the network then be evaluated?}
Prior work studies universal approximation under floating-point arithmetic,
including interval guarantees for rounded target maps
\citep{park2024expressive,hwang2025floating}.
{For our construction, under the rounding and
state projection of Appendix~\ref{app:paper-rounded-execution},
$O_d(T)$ bits per scalar suffice to preserve the constructive upper bound.
If all target-dependent choices reside in the $O_d(J)$
coefficients, a fixed number of bits per coefficient rules out the full
$(JT)^{-1/d}$ frontier as $T$ grows. This counting argument applies to every
sequence; a matching lower bound that distinguishes first-visit times
under rounding remains open.}

\textbf{Limitations and future work.}
{The main theorems concern the best worst-case approximation of bounded
Lipschitz functions by looped neural networks built from bounded-size ReLU modules.
{For each budget, the architecture and call schedule are fixed across the function class, while the target-dependent weights may be chosen separately for each function. The bounds do not show that training finds those weights. They also do not guarantee that running the same trained network for more calls improves its output at test time.}}

{Stored parameters and module calls do not directly determine inference
latency or energy, which also depend on hardware and implementation. The call
sequence is fixed across inputs and targets; adaptive stopping or
input-dependent routing would add controller and execution costs. Finally, the $(JT)^{-1/d}$ rate describes how error scales at fixed $d$;
dimension-dependent constants may matter at practical budgets. Extending the analysis to
adaptive schedules, structured target classes, or average error under a data
distribution would address some of these gaps.}

{{For looped language models, our results motivate studying when each
block is first called under matched parameter and call budgets.}
{With several blocks, invoking a context-forming block early leaves
more subsequent updates that can use the resulting state. With one shared
block, the question is
when the state acquires the context needed by later updates, as
illustrated by contextual token identifiers
\citep[Section~3.4]{xu2025looped}.}
Empirical studies have compared middle with full-stack looping
\citep[Appendix~B.4 and Table~2]{saunshi2025latent} and grouped with interleaved calls
\citep[Section~3]{csordas2024moeut}. In our ReLU model, {balanced grouped
calls and repeated cycles} attain the same $(JT)^{-1/d}$ approximation order.
{Extending the analysis requires accounting for attention, token
interactions, and prediction loss. Matched training comparisons could test
whether earlier access to task-relevant context improves performance.}}

\label{page:main-end}

\subsection*{AI use statement}
The authors formulated the research questions and directed the development of the theory and experiments. We used agentic AI tools to explore proof strategies, develop and check intermediate arguments, and draft portions of the proofs. We also used them to design and implement the numerical comparisons in Appendix E, identify relevant literature, and refine the text and figures. The authors take responsibility for the proofs, experimental findings, citations, and final manuscript.

\subsubsection*{Acknowledgments}
This work is supported in part by a General Research Fund from Research Grants Council, Hong Kong (Project No.~11200124), a Collaborative Research Fund from Research Grants Council, Hong Kong (Project No.~C1049-24G), and a Start-up Research Grant from The Chinese University of Hong Kong, Shenzhen (Project No.~UDF01004086). The authors would also like to thank the anonymous reviewers for their helpful comments.

{
\bibliographystyle{iclr2027_conference}
\bibliography{references}
}
\appendix
\etocdepthtag.toc{appendices}
\clearpage
\begingroup
\makeatletter
\small
\setlength{\baselineskip}{0.9\baselineskip}
\setlength{\parskip}{2pt}
\renewcommand*\l@section[2]{\addvspace{3pt}{\bfseries\@dottedtocline{1}{0em}{2em}{#1}{#2}}}
\renewcommand*\l@subsection{\@dottedtocline{2}{1.5em}{3em}}
\makeatother
\etocsettagdepth{main}{none}
\etocsettagdepth{appendices}{subsection}
\etocsettocstyle{\section*{Appendix contents}}{}
\tableofcontents
\endgroup

\section{Approximation background and comparison with prior work}
\label{app:paper-approximation-background}
This section supplies background for \cref{sec:bg-theory}: what universal
approximation guarantees, how a rate strengthens that guarantee, and which
resource choices matter when comparing rates.

\subsection{Classical universal approximation}
Consider a single-hidden-layer network with activation function $\sigma$:
\[
 g_N(x)=\sum_{i=1}^N a_i\sigma(w_i^\top x+b_i),
 \qquad a_i,b_i\in\mathbb R,\quad w_i\in\mathbb R^d.
\]
For any continuous sigmoidal activation, these networks are dense in
$\mathcal C_d$ under the uniform norm: for every $f\in\mathcal C_d$ and
$\varepsilon>0$, some finite width $N$ and weight assignment give
$\|f-g_N\|_\infty<\varepsilon$
\citep[Theorem~2]{cybenko1989approximation}.
The width is chosen for each target and requested accuracy.

Uniform density on compact sets also holds for continuous, bounded,
nonconstant activations; related results establish density in finite
$L^p(\mu)$ norms for finite input measures
\citep[Theorems~1--2]{hornik1991approximation}.
For continuous activations with biases, nonpolynomiality is the necessary
and sufficient condition for this single-hidden-layer uniform density
property. This includes ReLU, which is continuous and is not a polynomial
on $\mathbb R$ \citep[Theorem~1]{leshno1993nonpolynomial}.
These statements concern the existence of an approximant. They do not
provide a sharp relation between accuracy and network size, or guarantee
that a particular training method finds the required weights.

\subsection{What an optimal rate means}
A quantitative comparison fixes a bounded target class, an error norm and
a network family with a specified resource budget. For a parameter budget
$P$, write $E(P)$ for the best worst-case error in that model. A sharp
polynomial rate has the form
\[
 cP^{-\gamma}\le E(P)\le CP^{-\gamma},
 \qquad \gamma>0,
\]
where $c,C>0$ do not depend on $P$. The upper bound supplies approximants
for every target; the lower bound prevents any admissible design from
improving the worst-case order. The constants depend only on the fixed dimension and function class. Matching polynomial exponents with an unresolved
logarithmic factor is weaker than this two-sided comparison.

Optimality therefore refers to approximation order within the specified
model. It does not identify an exact finite-budget minimizer, require every
target to be equally difficult, or give an optimization algorithm.
In this paper, the analogous budget is $(J,T)$ and the design is chosen
before the target, as specified in \eqref{eq:paper-minimax}.
\Cref{thm:paper-main} gives matching bounds while permitting the call
allocation to be chosen; \cref{thm:paper-allocation} asks what remains
possible when the call sequence is prescribed.

\subsection{From approximation rates to shared computation}
Early quantitative bounds already showed that the target class matters.
For functions with a bounded first Fourier moment, a network with $N$
sigmoidal units achieves integrated squared error $O(N^{-1})$, hence
$L^2$ error $O(N^{-1/2})$. The constant depends on the Fourier bound and
domain, and the result is not a uniform-error guarantee for the whole
Lipschitz ball \citep[Theorem~1]{barron1993universal}.

For smoothness classes, constructive ReLU approximation relates accuracy
to both depth and parameter count. On the unit ball of
$W^{s,\infty}([0,1]^d)$, for integer $s\ge1$, uniform accuracy
$\varepsilon\in(0,1/2)$ is attainable with depth
$O_{d,s}(\log(1/\varepsilon))$ and
$O_{d,s}(\varepsilon^{-d/s}\log(1/\varepsilon))$ weights and computation
units in the source's computation-graph model
\citep[Theorem~1]{yarotsky2017error}.
Allowing much greater depth and discontinuous target-to-weight assignments
leads to the sharp $P^{-2/d}$ uniform rate for bounded Lipschitz targets.
Continuous weight selection instead limits the exponent to $1/d$;
thus parameter count alone does not describe every approximation model
\citep[Theorems~1--2]{yarotsky2018optimal}.

Fixed-module composition and affine-latent approximation make reuse an
explicit resource choice
\citep{zhang2023compositions,zhang2026affine}.
Our model separates stored modules from their calls, as discussed in
\cref{sec:bg-theory}.

{We next detail the resource counts and assumptions behind the
comparisons in \cref{tab:paper-prior}.} The entries retain their original resource variables;
matching rate exponents alone do not imply that one theorem covers another.
Our model's resource convention is given in \cref{sec:paper-model}, and
\eqref{eq:paper-log-dense-counts} gives the complete costs of our construction.

\subsection{Dense parameters and repeated calls}
\label{app:paper-resource-comparison}
A dense network with input size $a$, output size $b$, and $h\ge1$ hidden
layers of width $w$ has
\[
 w(a+1)+(h-1)w(w+1)+b(w+1)
\]
weights and biases, including zero entries. Its scalar operation count has
the same order. Thus each added hidden layer in the width-$2d+10$ untied
construction costs order $d^2$ parameters. This gives the table's
$h=O(P/d^2)$ conversion when the budget supports the architecture; $P$ is
the source's total weight budget, denoted $W$ there
\citep[Theorem~2(b)]{yarotsky2018optimal}.

For the uniform repeated-composition construction, the state dimension is
$s_\infty=3^d(5d+4)-1$. Together with the width and depth in
\cref{tab:paper-prior}, this gives a sufficient dense module parameter count
$q_\infty=O(d^3 16^d)$. Including the affine input and output maps preserves
this storage order. The $n_\infty=3r+2d-1$ calls execute
$O(n_\infty q_\infty)$ scalar operations, and their unrolling has at most
$n_\infty(2d+3)$ hidden layers. Repetition reuses the same stored module;
the dimension-dependent module cost remains part of the comparison
\citep{zhang2023compositions}.

\subsection{Affine latent budgets and dimension-dependent constants}
\label{app:paper-affine-comparison}
The affine latent model fixes the architecture and the generator
$\theta_f=A\xi_f+a$ before choosing the target. Its budgets bound the
latent dimension by $M$ and the deployed network's dense parameter count
$P_\Phi$ by $P$. A dense representation of $(A,a)$ has
$P_\Phi M+P_\Phi$ entries, outside the budget $M$. Evaluating this dense
generator takes $O(P_\Phi M)$ operations once per materialized network;
inference then takes $O(P_\Phi)$ operations per input. These costs describe
the dense representation and need not apply to a structured or implicit
generator \citep[Section~2.4]{zhang2026affine}.

{For a fixed call sequence, we can unroll our modules into
a feedforward network by copying the stored coefficients at each call.
A fixed signed interface can pass a coordinate $v$ as
$(\rho(v),\rho(-v))$, so the next affine layer reads their difference
without multiplying coefficients from adjacent modules
\citep[Lemma~4.3]{zhang2026affine}. The generated feedforward budget
counts every copied slot and each fixed interface, whereas our
storage budget counts each stored module once. For our construction,
the dense slot count after unrolling is
$O(Td^2\log(d+1)+d^2\log^2(d+1))$, using the module and end-map sizes
in \eqref{eq:paper-main-dense-cost}.}

The width and depth symbols in \cref{tab:paper-prior} are defined by
\begin{align*}
 N_d&=3^d(\max\{20d,96\}+4),\\
 B_d&=(48+2d)N_d(N_d+1)+N_d(d+2)+1,\\
 L_{d,P}&=18\lfloor P/B_d\rfloor+30+2d.
\end{align*}
The sufficient upper-bound construction assumes
$\min\{M,P\}\ge4$ and $P\ge P_d^\star=2^{2d+2}B_d$.
For unit-Lipschitz targets its error bound is
\[
 (d+2)C_d[P\min\{M,P\}]^{-1/d},\qquad
 C_d=4\,8^{1/d}\sqrt d\,B_d^{2/d}.
\]
These dimension-dependent quantities specify a sufficient construction,
not necessary costs for all affine latent networks
{\citep[Theorem~3.1 and Eqs.~(7)--(10)]{zhang2026affine}}.
{The address
and point-fitting networks have width at most $\max\{20d,96\}$
before the boundary repair. Applying the coordinatewise three-way
shift and median gives the factor $3^d$ in $N_d$
\citep[Lemma~4.10 and Proposition~4.12]{zhang2026affine}.
The feedforward construction also uses a fixed prefix decoder
\citep[Lemma~4.6]{zhang2026affine}. Our $T$ calls cover code selection
and loading as well as decoding (\cref{sec:paper-construction}).
Sharing coordinate features lets each call advance $2d+1$ shifted
decoders together with width $O(d)$ per module. A separate readout
takes the median once (\cref{app:paper-log-depth}).}

\section{Approximation bounds and constructions}
\label{app:paper-main-proof}

We prove \cref{thm:paper-main} in four steps. Spatial encoding and shifted
grids give a uniform approximation at a chosen resolution. We then realize
the decoder with logarithmic-depth modules, fit its grid and stage counts
to the budgets, and establish the matching capacity lower bound.
Two supplementary results then give the constant-depth construction for
finite $L^p$ error and the uniform H\"older extension
(\cref{prop:paper-finite-lp,cor:paper-holder}).
{Figure~\ref{fig:paper-proof-roadmap} summarizes the proof dependencies,
including the results for prescribed sequences and finite descriptions.
Figure~\ref{fig:paper-spatial-construction} illustrates the encoding and
repeated decoding on one grid.}

\begin{figure}[!p]
\centering
\input{figures/proof_roadmap}
\medskip
\input{figures/spatial_construction}
\end{figure}

\subsection{Spatial encoding and uniform accuracy}
\label{app:paper-decoder-tools}
The upper bound rests on a spatial decoder that loads a block code and then
reads its cell values. We first establish correctness of a decoder on one grid,
then combine shifted grids to obtain uniform accuracy.
{\Cref{app:paper-log-depth} realizes these shifted copies with shared
spatial features and the module dimensions in the main theorem.}

\subsubsection{Encoding a block of grid values}
A reflected-coordinate snake visits every cell once, moving to a neighboring
cell at each step. Quantized Lipschitz values along this path have increments
in $\{-1,0,1\}$. The first value and these increments can therefore be
encoded as a real number whose digits are read by a fixed extraction rule.
Encoding neighboring quantized values by finite-alphabet increments and
recovering them sequentially follows established deep ReLU constructions
\citep{yarotsky2018optimal,yarotsky2020phase}.
Fixed-module iteration can implement the digit extraction itself
\citep[Proposition~3.2 and Appendix~D]{zhang2023compositions}.
The lemma below gives the version used here: it loads a code from one of
several stored modules, traverses the selected block, and maintains a bounded
state even in transition regions.
\clearpage
\def\mratSpatialDecoderStated{1}
\begin{lemma}[Fixed-cost sequential spatial decoder]
\label[lemma]{lem:finite-spatial-decoder}
Let $n,m\ge1$ be integers, $B=n^d$, $F=m^d$, $M=nm$, and
$L=\lceil\log_3(2M+1)\rceil$.  In every coarse block, order the fine cells by the
same canonical reflected-coordinate snake: start at the zero counter with all directions
positive, take coordinate zero as the fastest axis, and use the successor in
Appendix~\ref{app:decoder-machine}.  For each block $j$, let
$q_{j,0},\ldots,q_{j,F-1}$ be integers in this order satisfying
\[
 -M\le q_{j,k}\le M,\qquad q_{j,k}-q_{j,k-1}\in\{-1,0,1\}\quad(k\ge1).
\]
Encode $q_{j,0}+M$ in exactly $L$ ternary digits, followed by the $F-1$ digits
$q_{j,k}-q_{j,k-1}+1$, and let
\[
 e_j=\sum_{s=1}^{L+F-1}d_{j,s}4^{-s},\qquad d_{j,s}\in\{0,1,2\}.
\]
We call $e_j$ the block code; its base-four digits encode the initial
value and increments. For every $0<\tau<(2M)^{-1}$, there is a recurrent ReLU architecture chosen independently of the target with $B$
stage modules, state dimension $O_d(1)$, and a sparse computation graph of
size $O_d(1)$ per call, counting its affine coefficients and ReLU operations.
It uses exactly $B+L+F$ calls and has the following properties.  Modules $1,\ldots,B-1$ are called once and
the last module is called $1+L+F$ times.  Outside the width-$\tau$ transition set of the
global $M$-grid, the output is exactly $q_{j,k}/M$ for the unique fine cell
$(j,k)$ containing the input.  The output lies in $[-1,1]$ everywhere, and the transition set has
Lebesgue measure at most $C_dM\tau$.  The topology and schedule are independent of the
digits; only the $B$ affine coefficients $e_j$ are target dependent.
\end{lemma}

The transition set consists of strips near grid faces. The decoder is exact
outside these strips and bounded everywhere. We first give the selector and
digit-extraction primitives, then the complete recurrent transition, and
finally verify the lemma. In the formulas below, a superscript $+$ denotes a
state variable's value after the next call; update right-hand sides use the
current state.

\subsubsection{Selectors and digit extraction}
\label{app:paper-decoder-primitives}
Write $\rho(u)=\max\{u,0\}$ and define the plateau function
\[
 \eta_{[a,b],\tau}(u)
 :=\tau^{-1}\{\rho(u-a)-\rho(u-a-\tau)
 -\rho(u-b+\tau)+\rho(u-b)\}.
\]
It takes values in $[0,1]$, is one on $[a+\tau,b-\tau]$, and is zero
outside $[a,b]$. Taking the minimum of the $d$ coordinate plateaux gives a
box selector; the minimum is a fixed $O(d)$ ReLU circuit because
$\min\{u,v\}=u-\rho(u-v)$. Selectors for adjacent half-open grid cells have
disjoint interiors. Away from the grid transition set, exactly one relevant
selector is one and all others are zero. Including the exterior faces, a
union bound over the $O_d(M)$ coordinate hyperplanes gives transition-set
measure at most $C_dM\tau$.

For digit extraction, set
\[
 \psi_{\rm dig}(w)=3\rho(w-2/3)-3\rho(w-1)
          +3\rho(w-5/3)-3\rho(w-2),
 \qquad \operatorname{dig}_4(z)=\psi_{\rm dig}(4z).
\]
The four-ReLU map $\operatorname{dig}_4$ returns the leading digit of every legal base-four
code with digits in $\{0,1,2\}$. A direct check on its affine pieces gives
\begin{equation}
 0\le z\le2/3\quad\Longrightarrow\quad
 0\le 4z-\operatorname{dig}_4(z)\le2/3.
 \label{eq:safe-base-four-shift}
\end{equation}
Thus $z^+=4z-\operatorname{dig}_4(z)$ shifts a legal code and keeps every bounded intermediate
code in the prescribed interval.

\begingroup
\let\section\subsubsection
\section{Complete recurrent realization of the spatial decoder}
\label{app:decoder-machine}

This appendix supplies one affine--ReLU transition for all phases of
\cref{lem:finite-spatial-decoder}.  The prescribed schedule calls modules $1,\ldots,B$
once, then module $B$ another $L+F$ times.  Let $\zeta_j=\boldsymbol 1_{\{j=B\}}$
be a target-independent coefficient in module $j$.  Its only target-dependent coefficient is $e_j$.
All formulas below are evaluated at every call; binary ReLU gates select the updates.

\paragraph{State and gates.}
The $4d+10$ state variables are the unchanged input $x\in[0,1]^d$, the code
$z\in[0,2/3]$, origin $o\in[0,1]^d$, initial value $a\in[0,6]$, value and output
$q,y\in[-1,1]$, cell counters $c\in\{0,\ldots,m-1\}^d$, direction bits
$b\in\{0,1\}^d$, initial-value and fine-cell counters ${N_A}\in\{0,\ldots,L\}$ and
${N_F}\in\{0,\ldots,F\}$, and one-hot phase flags $(p_L,p_A,p_F,p_D)$.
Initially all state variables except $x$, the direction bits, and $p_L$ are zero;
$b_i=p_L=1$.  For $R>0$, use
\[
 G_R(s,v)=\rho(v)-\rho(v-Rs)-\rho(-v)+\rho(-v-Rs).
\]
When $s\in\{0,1\}$ and $|v|\le R$, this equals $sv$.  Also set
\[
 \operatorname{And}(s,t)=\rho(s+t-1),\qquad
 E_k(v)=\rho(v-k+1)-2\rho(v-k)+\rho(v-k-1).
\]
The first is Boolean conjunction on bits, and the second is the indicator $v=k$ on
integer inputs.  Clipping is implemented by
$\operatorname{clip}_{[a,b]}(v)=a+\rho(v-a)-\rho(v-b)$.

\paragraph{One-hot phase transitions.}
Using the old state, compute
\begin{align*}
 e_A&=\operatorname{And}(p_A,E_{L-1}({N_A})),&
 e_F&=\operatorname{And}(p_F,E_{F-1}({N_F})),\\
 \iota_0&=E_0({N_F}),&s_F&=\operatorname{And}(p_F,1-\iota_0).
\end{align*}
The counter and phase updates are
\begin{align*}
 {N_A^+}&={N_A}+p_A,&{N_F^+}&={N_F}+p_F,\\
 p_L^+&=(1-\zeta_j)p_L,&p_A^+&=p_A-e_A+\zeta_jp_L,\\
 p_F^+&=p_F-e_F+e_A,&p_D^+&=p_D+e_F.
\end{align*}
Induction along the prescribed schedule gives exactly $B$ loading calls, $L$ calls to decode the initial value,
and $F$ fine calls.  The flags and counters are input- and target-independent, so this
induction also holds on all spatial transition regions.  The done state is stationary.

\paragraph{Loading and decoding.}
Let $\theta_j(x)$ be the coarse selector and $v_j$ its fixed origin.  For $B=1$,
replace the selector by one and the origin by zero using a fixed binary coefficient;
the same padded circuit is used.  Compute bounded candidate values
\[
 z_L=\operatorname{clip}_{[0,2/3]}(z+\theta_j(x)e_j),\qquad
 o_L=\operatorname{clip}_{[0,1]^d}(o+\theta_j(x)v_j),
\]
and, with $r=\operatorname{dig}_4(z)$ from \cref{eq:safe-base-four-shift}, put
\[
 z_S=4z-r,\qquad a_A=\operatorname{clip}_{[0,6]}(3a+r/M).
\]
The actual code, origin, and initial value updates are
\begin{align*}
 z^+&=z+G_{2/3}(p_L,z_L-z)+G_{2/3}(p_A,z_S-z)
             +G_{2/3}(s_F,z_S-z),\\
 o_i^+&=o_i+G_1(p_L,o_{L,i}-o_i),\\
 a^+&=a+G_6(p_A,a_A-a).
\end{align*}
The safe-shift identity ensures all code differences fit their gate radius.  A fine
call shifts the code only after the first fine call, because that first call uses the
already decoded initial value.  The normalized current value is formed by
\[
 v_A=\operatorname{clip}_{[-1,1]}(a-1),\qquad
 v_\Delta=\operatorname{clip}_{[-1,1]}(q+(r-1)/M),\qquad
 v=v_\Delta+G_2(\iota_0,v_A-v_\Delta).
\]
{For the current fine-cell counter $c$, define}
\begin{equation}
 {\vartheta_c(x,o)=\min_{0\le i<d}
 \eta_{[c_i/M,(c_i+1)/M],\tau}(x_i-o_i).}
 \label{eq:paper-fine-selector}
\end{equation}
Then
\[
 y_F=\operatorname{clip}_{[-1,1]}
       \bigl(y+G_2(\vartheta_c(x,o),v-y)\bigr),\qquad
 q^+=q+G_2(p_F,v-q),\quad y^+=y+G_2(p_F,y_F-y).
\]
Thus the current decoded value is stored during the same call.  No product of two
state variables has been used: products with $M^{-1}$, fixed origins, or $e_j$ are
affine coefficients, while Boolean and bounded selections use the displayed ReLU gates.

\paragraph{Reflected-coordinate successor.}
Coordinate zero is the fastest axis.  Set $\kappa_0=1$.  For $i=0,\ldots,d-1$, form
\begin{align*}
 l_i&=\rho(1-c_i)-\rho(-c_i),&
 h_i&=\rho(c_i-m+2)-\rho(c_i-m+1),\\
 t_i&=\operatorname{And}(b_i,h_i)+\operatorname{And}(1-b_i,l_i),&
 f_i&=\operatorname{And}(\kappa_i,t_i),\\
 v_i&=\operatorname{And}(\kappa_i,1-t_i),&
 \kappa_{i+1}&=f_i,\\
 \Delta c_i&=\operatorname{And}(v_i,b_i)-\operatorname{And}(v_i,1-b_i),&
 \Delta b_i&=f_i-2\operatorname{And}(b_i,f_i).
\end{align*}
Here $l_i,h_i$ are endpoint bits, $t_i$ indicates that the current direction is blocked,
$f_i$ flips that direction and carries to the next coordinate, and $v_i$ permits a move.
Write $c_i^+=c_i+G_1(p_F,\Delta c_i)$ and $b_i^+=b_i+G_1(p_F,\Delta b_i)$.
The selector above reads $c$, before this update.  Induction on the number of coordinates
shows that successive slices traverse the lower-dimensional path in alternating
directions.  Thus all $m^d$ cells are visited once, successive cells share a face, and
the terminal carry makes no out-of-grid move.  For $m=1$, both endpoint bits are one;
each coordinate flips without moving, which covers the singleton case.

\paragraph{State bounds and fixed cost.}
{One-hot gating, the safe shift, and clipping preserve the displayed
state bounds, including where selectors take intermediate values.
The loading and decoding induction is given in \cref{app:spatial-decoder}.}

The direct circuit uses $35d+56$ ReLU evaluations and $O_d(1)$ affine operations per
call.  These counts do not depend on $n,m,B,L,F$, the code, or the phase.  Target-independent
coefficients such as $\tau^{-1}$ and $M^{-1}$ and the parameter entries for them are
counted in the common resource bounds.  To use a budget-independent compact state cube, conjugate
the transition by the diagonal normalization
$a\mapsto a/6$, ${N_A\mapsto N_A/L}$, ${N_F\mapsto N_F/F}$,
$c_i\mapsto c_i/\max\{1,m-1\}$, together with affine normalization of $z,q,y$.
Coordinatewise clipping of the normalized output makes every module a map of the full
cube into itself and is inactive on reachable states.  This adds only $O_d(1)$ operations
and parameters; the explicit $35d+56$ count refers to the unnormalized transition before
this affine normalization and coordinatewise clipping.

\endgroup

\begingroup
\let\section\subsubsection
\section{Correctness of the sequential spatial decoder}
\label{app:spatial-decoder}

The selectors and digit reader are given in
\cref{app:paper-decoder-primitives}, and the complete state transition is
given in \cref{app:decoder-machine}. It remains to verify the loading and
decoding invariants and the stated resource bounds.

\begin{proof}[Proof of \cref{lem:finite-spatial-decoder}]
\textit{Loading the coarse code.}
The phase flags in \cref{app:decoder-machine} select exactly $B$ loading
calls, $L$ initial-value calls, and $F$ fine calls. For an input outside the
transition set, exactly one coarse selector is one. Thus after loading,
$z=e_j$ and {$o=v_j$} for the matching block $j$. For $B=1$, the constant
selector loads its code and the origin is zero.

\textit{Decoding and storing.}
After the next $L$ calls, initial-value induction gives
$a=(q_{j,0}+M)/M$, and $z$ contains precisely the remaining increment digits.
The current-value state $q$ is still zero; the first fine call sets it to
$a-1=q_{j,0}/M$ without consuming an increment digit. {The counter $c$ and loaded origin $o$ determine the fine-cell
selector in \eqref{eq:paper-fine-selector}.}
Before each later fine call $k$, where $1\le k<F$, the counter points to cell
$k$, $q=q_{j,k-1}/M$, and the leading unread digit is
$q_{j,k}-q_{j,k-1}+1$. The update reads that digit, shifts the code, and sets
the current value to $q_{j,k}/M$. On every fine call, including the first,
the output is assigned this value exactly when the input matches the current
cell; otherwise it is unchanged. Only then is the counter advanced.
The reflected-coordinate successor in \cref{app:decoder-machine} uses
$O(d)$ gates and visits all $m^d$ cells once, in alternating reflected slices.
Induction over the calls therefore gives the value of the unique matching
fine cell.

\textit{Bounds and resource counts.}
The one-hot gates, safe digit shift \eqref{eq:safe-base-four-shift}, and
candidate clips preserve the state bounds on every input, including the
transition strips. On a legal selected code, clipping leaves every active
decoding update unchanged, so it does not alter the preceding induction. In
particular, $y\in[-1,1]$ everywhere. The selector construction in
\cref{app:paper-decoder-primitives} gives transition-set measure at most
$C_dM\tau$.

All phase flags, counters, clips, minima, digit shifts, and gates use a fixed
number of state coordinates and $O_d(1)$ sparse affine--ReLU operations per
call. Their fixed coefficients depend only on $d,n,m,\tau$ and the stage
index, while the code coefficient appears only in its stage's affine loading
branch. The transition in \cref{app:decoder-machine} supplies the stated
state, call, and target-dependence counts.
\end{proof}

\endgroup

\subsubsection{Uniform accuracy from shifted grids}
For the Lipschitz class, a strict majority of $2d+1$ shifted copies will be
accurate at every input. Their median gives the required uniform error.
The use of shifts and medians to remove grid transition regions is an
existing approximation tool; a coordinatewise median-of-three version is
given in earlier work \citep[Lemma~3.4]{lu2021smooth}.
The following lemma instead arranges $2d+1$ simultaneous shifts. This form
allows all copies to use the same coordinate features in our recurrent
implementation.

\begin{lemma}[Shifted grids for Lipschitz approximation]
\label[lemma]{lem:paper-shifted-grids}
Let $n,m\ge1$ be integers, $M=nm\ge2$ and $Q=2d+1$.
Write $\boldsymbol1$ for the all-ones vector in $\mathbb R^d$. Put
\[
 \delta_r=\frac{r-d}{QM},\qquad
 u_r(x)=\frac{x+\boldsymbol1}{3}+\delta_r\boldsymbol1,\qquad
 \tau=\frac1{4QM},\qquad 0\le r<Q.
\]
For $f\in\cF_d^{\mathrm{Lip}}$, define
\[
 g_r(v)=\tfrac13 f\!\left(\operatorname{clip}_{[0,1]^d}
                  (3v-\boldsymbol1-3\delta_r\boldsymbol1)\right).
\]
Quantizing $g_r$ at the fine-cell centers by $q=\lfloor Mg_r\rfloor$
gives valid block codes for \cref{lem:finite-spatial-decoder}.
If $y_r(x)$ equals the decoded value $q/M$ whenever $u_r(x)$ lies outside
the width-$\tau$ grid transition set, then
\begin{equation}
 \left\|f-3\operatorname{med}(y_0,\ldots,y_{Q-1})\right\|_\infty
 \le\frac{3(1+\sqrt d/2)}{M}.
 \label{eq:paper-shifted-grid-error}
\end{equation}
No restriction is imposed on the remaining copies' real-valued outputs.
\end{lemma}
\begin{proof}
Each $g_r$ is bounded by one and is unit-Lipschitz. Adjacent cell centers
are distance $1/M$ apart, so the quantized integers belong to $[-M,M]$
and their successive differences lie in $\{-1,0,1\}$.

The shifted inputs lie inside the cube, at distance greater than $\tau$
from its exterior faces: $1/3-d/(QM)>1/12$ whereas $\tau\le1/24$.
For each coordinate, the residues of $Mu_{r,i}(x)$ modulo one are spaced
by $1/Q$. A transition interval has circular length $2M\tau=1/(2Q)$,
so at most one shift is bad for that coordinate. Thus at most $d$ copies
are bad, and at least $d+1$ are good at every input.

For a good copy, the selected cell center is at distance at most
$\sqrt d/(2M)$ from $u_r(x)$, and quantization costs at most $1/M$.
Since $3g_r(u_r(x))=f(x)$,
\[
 |3y_r(x)-f(x)|\le\frac{3(1+\sqrt d/2)}{M}.
\]
An interval containing a strict majority of the $Q$ values also contains
their median, proving \eqref{eq:paper-shifted-grid-error}.
\end{proof}

\subsection{Logarithmic-depth modules}
\label{app:paper-log-depth}
{The single-grid decoder establishes how to recover the encoded values.
To combine shifted grids with the module dimensions in \cref{thm:paper-main},
we share their coordinate features,}
compute traversal carries in parallel, and clip the normalized state at the
end of each call. These changes preserve the valid decoding trajectories;
on the remaining inputs, clipping keeps the state bounded. Each call still
completes one decoding update. Only codes and decoded values need separate
registers for each shifted copy. An affine input map initializes the state,
and the output network takes the median once. Appendix~\ref{app:paper-budget-completion}
chooses the grid sizes for the given module and call budgets.

\subsubsection{One decoding update in a fixed-size module}
\label{sec:paper-log-update}
Write $C_{01}(t)=\rho(t)-\rho(t-1)$ for clipping to $[0,1]$ and, for
$s\in[0,1]$, define the ReLU gate
\[
 G_R(s,v)=v-\rho(v-Rs)+\rho(-v-Rs).
\]
This lies between zero and $v$. If $|v|\le R$, it equals $sv$ when $s$
is binary; also $G_R(0,v)=0$ for every real $v$, without a size restriction.
The identity $\rho(v)-\rho(-v)=v$ shows that this is the gate in
\cref{app:decoder-machine}, written with two ReLU nodes. Put $Q=2d+1$.

\begin{lemma}[A complete decoding update in one call]
\label[lemma]{lem:paper-log-decoder}
For integers $d,n\ge1$ and $m\in4\mathbb N$, let $M=nm$, $B=n^d$, $F=m^d$
and $L=\lceil\log_3(2M+1)\rceil$.
There is a dense module architecture chosen independently of the target with
\[
 s_g=13d+10,\qquad w_g=108d+42,\qquad
 h_g=8+\lceil\log_2d\rceil,
\]
where every hidden layer has width $w_g$.
Using $B$ stored modules, an affine input map and a ReLU median output map,
every $f\in\cF_d^{\mathrm{Lip}}$ admits an assignment with
$B+L+F$ module calls and
\begin{equation}
 \|f-\Phi\|_\infty\le\frac{3(1+\sqrt d/2)}{M}.
 \label{eq:paper-log-grid-error}
\end{equation}
The first $B-1$ modules are called once and the last is repeated.
The budget argument in \cref{sec:all-budget-frontier} shows that restricting
$m$ to a multiple of four does not change the main rate.
The state stays in its normalized cube, and further calls to the last
module leave the decoder output unchanged.
\end{lemma}
\begin{proof}
\emph{Step 1. Set up shifted grids and block codes.}
Set
\[
 u=\frac{x+\boldsymbol1}{3},\qquad
 \delta_r=\frac{r-d}{QM},\quad 0\le r<Q,\qquad
 \tau=\frac1{4QM}.
\]
Use the quantized block values for $g_r$ from \cref{lem:paper-shifted-grids}.
Each code contains the $L$ ternary digits of $q_{\mathrm{first}}+M$ and the
$F-1$ successive increments shifted into $\{0,1,2\}$.  These digits are
stored in base four, so every code belongs to $[0,2/3]$ and the safe digit
shift \eqref{eq:safe-base-four-shift} applies.
By \cref{lem:paper-shifted-grids}, preserving the spatial decoder on
good copies suffices for the median to give \eqref{eq:paper-log-grid-error}.
We implement these updates while keeping the entire state bounded.

{The state separates shared spatial information from the four registers
needed by each shifted copy. The following table summarizes all coordinates;
the shared features $A,D$ are constructed in Step 2.}
\begin{center}
\small
\begin{tabular}{@{}llc@{}}
\toprule
State variables & Role & Coordinates \\
\midrule
$u,A,D$ & Shared input coordinates and spatial features & $3d$ \\
$c,b$ & Shared cell counters and directions & $2d$ \\
$N_A,N_F$ & Shared decoding counters & $2$ \\
$p_L,p_A,p_F,p_D$ & Shared loading, initial-value, fine-cell, done phases & $4$ \\
$(z_r,a_r,q_r,y_r)_{r=0}^{Q-1}$ & Code, initial value, current value, output per copy & $4Q$ \\
\midrule
Total, with $Q=2d+1$ & & $13d+10$ \\
\bottomrule
\end{tabular}
\end{center}

Each copy retains four registers: the unread code $z_r$, the initial-value
accumulator $a_r$, the current value $q_r$, and the selected output $y_r$.
They start at zero. All copies share the fine-cell counters, direction bits
and four phase flags of \cref{app:decoder-machine}. We denote its two
scalar counters by $N_A,N_F$, counting decoded
initial-value digits and visited fine cells. Initially $N_A=N_F=0$, all
cell counters are zero, all directions are positive, and only the loading
flag $p_L$ is one. The phase transitions use the thresholds $L,F$ and are
independent of the copy registers.

\emph{Step 2. Build two shared features per coordinate.}
The copies need not store separate coarse-cell origins.  Write
$t_i=nu_i$ and $\operatorname{tri}(t)=2\operatorname{dist}(t,\mathbb Z)$.
Retain two feature arrays $A,D\in\R^d$, initialized affinely by
$A_i=2t_i$ and $D_i=1/2-2t_i$.  When the loading stage has origin
$o=\alpha/n$, let $R=n^{d-1}$ and add
\begin{align*}
 \Delta A_i&=\frac{-4\rho(t_i-\alpha_i-1/2)
                         +4\rho(t_i-\alpha_i-1)}{R},\\
 \Delta D_i&=\frac{4\rho(t_i-\alpha_i-1/4)
                         -4\rho(t_i-\alpha_i-3/4)}{R},
\end{align*}
using the bounded gate $G_2(p_L,\cdot)$, where $p_L$ is the loading
flag.  Each coordinate index occurs $R$ times in the list of $B$ origins.
Summing these hinge differences gives, at the end of loading,
\[
 A_i=\operatorname{tri}(t_i),\qquad
 D_i=\operatorname{tri}(t_i-1/4).
\]
For example, the slope of the first expression changes from $2$ to
$-2$ at each half-integer and back to $2$ at each integer.  The second
has its changes at quarter-integers.  Their initial values fix the
corresponding triangular functions.  Throughout loading, $A_i$ decreases
from $2t_i$ to its final value and $D_i$ increases from $1/2-2t_i$;
the bounds $0\le A_i\le2n$ and $-2n\le D_i\le1$ therefore hold.
The features remain fixed during decoding.

\emph{Step 3. Recover the coordinates for each shifted copy.}
Taking a fractional part creates jumps at integers. We use two coordinate
representations, with jumps at integers and half-integers respectively, and
choose the one whose jump is farther from the current cell center. The shared
triangular features recover this coordinate away from the jump; a mask
suppresses the transition region.
Put $\eta=n\tau=1/(4Qm)$ and $\kappa=1/(2\eta)$.
For one coordinate, let $\xi=C_{01}(A)$. After loading,
$\xi=\operatorname{tri}(t)$ and $D=\operatorname{tri}(t-1/4)$.
For a fine-cell counter $c\in\{0,\ldots,m-1\}$, write
$k=(c+1/2)/m$, $h=1/m$ and $\epsilon=n\delta_r$.
We need a coordinate offset $\Delta$ and a mask $V$ with two properties
on these completed features and legal counters:
\begin{itemize}
\item If a good shifted copy matches the cell, so that
$\operatorname{frac}(t+\epsilon)=k+w$ with $|w|<h/2-\eta$, then
$\Delta=w-\epsilon$ and $V=1$.
\item Whenever $V>0$, the offset satisfies $\Delta\equiv t-k\pmod1$.
\end{itemize}
The first property ensures that the matching cell is selected. The second
will exclude every other cell. We construct the offset and mask as follows.
Define two coordinate recovery functions
\begin{align*}
 F_0(\xi,D)&=1-\xi/2-
                 \rho(1-\xi-\kappa\rho(D-1/2)),\\
 F_H(\xi,D)&=(1+\xi)/2-
                 \rho(\xi-\kappa\rho(1/2-D)).
\end{align*}
For $0\le\xi\le1$ and arbitrary $D$,
\[
 \xi/2\le F_0\le1-\xi/2,\qquad
 (1-\xi)/2\le F_H\le(1+\xi)/2.
\]
\Needspace{7\baselineskip}
{Let $s=\operatorname{frac}(t)$. For $s\in[\eta,1/2]$,
$D\le1/2$ and $\xi=2s$, so $F_0=s$. For
$s\in[1/2,3/4]$, $D-1/2=1-\xi$ and $\kappa\ge1$; for
$s\in[3/4,1-\eta]$, $D-1/2=\xi$ and $\kappa\xi\ge1$.
The outer ReLU in $F_0$ therefore vanishes in both latter intervals,
giving $F_0=s$ whenever $t$ is at distance at least $\eta$ from an
integer. Since $\operatorname{tri}(t+1/2)=1-\xi$ and
$\operatorname{tri}(t+1/4)=1-D$, the identity
$F_H(\xi,D)=F_0(1-\xi,1-D)$ gives
$F_H=\operatorname{frac}(t+1/2)$ away from the half-integer jumps.}

Since $m$ is a multiple of four, the representation selectors have the simple form
\[
 U_c=C_{01}(c-3m/4+1),\qquad
 q_c=C_{01}(c-m/4+1)-U_c.
\]
They belong to $[0,1]$ even at noninteger counters. At integer counters,
the selection is
\[
\begin{array}{c|c|c}
 \text{Cell counter} & (q_c,U_c) & \text{Recovered coordinate}\\ \hline
 0\le c<m/4 & (0,0) & F_H\\
 m/4\le c<3m/4 & (1,0) & F_0\\
 3m/4\le c<m & (0,1) & F_H
\end{array}
\]
{For the half-shifted representation, subtracting $1/2$ and adding
$U_c$ selects the coordinate representative near the current cell center
$k$: the lower quarter uses $F_H-1/2$, and the upper quarter uses
$F_H+1/2$.}
Set
\begin{align*}
 \Delta_0&=F_0-k,&
 \Delta_H&=F_H-k-1/2+U_c,\\
 V_0&=C_{01}((\xi-2\eta)/(2\eta)),&
 V_H&=C_{01}((1-\xi-2\eta)/(2\eta)),\\
 \Delta&=\Delta_H+G_2(q_c,\Delta_0-\Delta_H),&
 V&=V_H+G_1(q_c,V_0-V_H).
\end{align*}
The difference of the two coordinate offsets has absolute value at most $3/2$, and
both masks belong to $[0,1]$.  Consequently these selections are bounded
also before the features reach their triangular values.

The selected jump is at least $1/4\ge1/m$ from the chosen cell center.
Thus one distance estimate covers every grid used here.

We now verify the two required properties. Since
$|\epsilon|\le h/2-2\eta$, if a good shifted copy matches the current
cell, write $\operatorname{frac}(t+\epsilon)=k+w$ with
$|w|<h/2-\eta$.  The desired coordinate offset is $\Delta_*=w-\epsilon$, with
$|\Delta_*|<h-3\eta$.  It remains on the selected coordinate branch, more
than $3\eta$ from its jump.  The formulas therefore give
$\Delta=\Delta_*$ and $V=1$.  {Conversely,
$\xi=2\operatorname{dist}(t,\mathbb Z)$, so $V_0>0$ implies that $t$
is more than $\eta$ from every integer. Likewise
$1-\xi=2\operatorname{dist}(t,\mathbb Z+1/2)$, so $V_H>0$ implies
that $t$ is more than $\eta$ from every half-integer. On legal integer
counters, $q_c$ selects one of these exact representations; the integer
$U_c$ does not change its residue. Hence $V>0$ implies
$\Delta\equiv t-k\pmod1$.}

\emph{Step 4. Select cells and update the state variables.}
Five balanced min/max reductions give
\begin{align*}
 l_c&=\max_i(o_i-u_i),& r_c&=\min_i(o_i+1/n-u_i),\\
 l_f&=-1/(2m)-\min_i\Delta_i,&
 r_f&=1/(2m)-\max_i\Delta_i,& V_*&=\min_iV_i.
\end{align*}
The coarse selector for copy $r$ is
\[
 \theta_{L,r}=\rho\bigl(\min\{1,(\delta_r-l_c)/\tau,
                                      (r_c-\delta_r)/\tau\}\bigr).
\]
When $B=1$, this same formula is identically one on actual inputs:
$u_i\in[1/3,2/3]$ and $|\delta_r|+\tau<1/(2m)\le1/8$ keep the point
inside the coarse-cell plateau. The effective fine selector is
\[
 \theta_{F,r}=\rho\bigl(\min\{p_F,V_*,
                      (n\delta_r-l_f)/\eta,(r_f-n\delta_r)/\eta\}\bigr).
\]
All copies share the minimum of $p_F$ and $V_*$, computed once.
Thus $0\le\theta_{F,r}\le p_F$, with $\theta_{F,r}=1$ for a good matching
copy on a fine-cell call ($p_F=1$). If the selector is positive, every coordinate mask
is positive and $-h/2<\Delta_i+n\delta_r<h/2$; the congruence just
proved places the shifted point inside the current cell.  Thus a good
nonmatching copy has selector zero.

Each stage stores $Q$ block codes $w_r$, its coarse-block origin and the
last-loading-stage flag. Here are all four register updates, evaluated
from the old state. Let $\omega_r=\operatorname{dig}_4(z_r)$ be the next digit, and set
\begin{align*}
 \iota_0&=E_0(N_F),& s_F&=\rho(p_F-\iota_0),\\
 v_{\Delta,r}&=q_r+(\omega_r-1)/M,&
 v_r&=v_{\Delta,r}+G_2(\iota_0,a_r-1-v_{\Delta,r}),
\end{align*}
where $E_0$ is the integer equality test in \cref{app:decoder-machine}.
Thus $v_r$ uses the decoded initial value on the first fine call and an
increment on subsequent calls. The updates are
\begin{align}
 z_r^+={}&z_r+G_{2/3}(p_L,\theta_{L,r}w_r)
              +G_{2/3}(p_A,3z_r-\omega_r)
              +G_{2/3}(s_F,3z_r-\omega_r),\nonumber\\
 a_r^+={}&a_r+G_6(p_A,2a_r+\omega_r/M),\nonumber\\
 q_r^+={}&q_r+G_2(p_F,v_r-q_r),\qquad
 y_r^+=y_r+G_2(\theta_{F,r},v_r-y_r).
 \label{eq:paper-log-register-updates}
\end{align}
The product $\theta_{L,r}w_r$ is affine in the selector because $w_r$ is
a stored coefficient. The code shifts on each initial-value call and on
every fine call after the first. No intermediate candidate is clipped;
the complete state is clipped once at the end of the call.

The common reflected counter needs no serial chain of carries. To
distinguish its blocked bits from the coordinates $t_i=nu_i$, write these
bits as $\beta_i$. The carries, indexed as in \cref{app:decoder-machine}, are
\[
 \kappa_0=1,\qquad
 \kappa_{i+1}=\rho\!\left(\sum_{j=0}^{i}\beta_j-i\right),
 \qquad 0\le i<d.
\]
On the valid Boolean trajectory these are prefix conjunctions, so the
flip and move flags can be written
\[
 f_i=\kappa_{i+1},\qquad v_i=\kappa_i-\kappa_{i+1}.
\]
Indeed, $\kappa_{i+1}=\kappa_i\beta_i$ on that trajectory, giving
$v_i=\kappa_i(1-\beta_i)$. This replaces the separate ReLU conjunction for
$v_i$ by an affine difference. The remaining counter increments and one-hot
phase equations are unchanged. Equality with the original counter is needed
only on its valid trajectory; final clipping bounds the full state map.

{\emph{Step 5. Bound the state and preserve decoding accuracy.}}
{The state listed in Step 1 has $s_g=13d+10$ coordinates.} Use raw intervals $[0,2/3]$ for $z_r$,
$[0,6]$ for $a_r$, $[-1,1]$ for $q_r,y_r$, $[0,L]$ for $N_A$ and
$[0,F]$ for $N_F$. Together with the feature bounds and counter ranges,
these give a bounding box with positive side lengths;
constant state variables can be assigned any positive scale. Normalize it affinely
to $[0,1]^{s_g}$ {and apply the clipping map $C_{01}(v)=\rho(v)-\rho(v-1)$ coordinatewise at the end of every call.}
This defines a map of the whole cube without requiring intermediate
candidates to stay in their state intervals.

\phantomsection
\label{par:paper-good-copy-invariant}
{Clipping preserves the decoded values because good copies stay within
these intervals.} The common features, counters and phases update
independently of all copy state variables, and each copy reads only its own
state variables and this common state. On a good copy, loading selects exactly
one valid code. Each prefix of the initial-value encoding divided by $M$ lies in $[0,2]$.

On the first fine call, the decoded initial value candidate lies in $[-1,1]$;
the unused increment candidate lies in $[-1/M,1/M]$ because the current
value is still zero. Thus the radius-two gate selects the initial value exactly.
Each later fine call reads a valid increment and produces the next
quantized value in $[-1,1]$. All active writes therefore fit their gate
radii and reproduce the original decoder. Inactive writes vanish for
arbitrary candidate values, including after decoding ends.
Inductively, the common state and every good copy already lie in their
prescribed intervals, so final clipping leaves them unchanged. Other copies
are bounded by clipping and cannot affect the good copies.

{\emph{Step 6. Realize the dense module and count its width and depth.}}
The following table bounds the ReLU nodes before final normalization and
clipping, and the maximum number of successive ReLU evaluations needed
for each group. Put $\ell=\lceil\log_2d\rceil$. We count repeated hinges
as separate nodes.
\begin{center}
\begin{tabular}{@{}lcc@{}}
\toprule
Operation & ReLU nodes (at most) & Maximum depth \\
\midrule
Coordinate offsets and masks & $20d$ & $3$ \\
Five balanced reductions & $5(d-1)$ & $3+\ell$ \\
Coarse and effective fine windows & $6Q+1$ & $6+\ell$ \\
First-fine and fine-shift flags & $4$ & $2$ \\
Code, initial value, value and output updates & $18Q$ & $7+\ell$ \\
Shared features, counters and phases & $22d+8$ & $5$ \\
\midrule
Before final clipping & $95d+32$ & $7+\ell$ \\
\bottomrule
\end{tabular}
\end{center}

{The offset and mask circuit uses $18d$ hinges when $\xi=C_{01}(A)$ is
shared; the table's $20d$ bound also allows recomputing $\xi$.}
{Per copy, the $18$ hinges split into four for digit reading, two for
value selection, six for code writes, and two each for the initial-value,
current-value and output writes. Shared terms use $8d$ feature hinges,
$14d$ counter hinges (four endpoint, two blocked-bit, one prefix, two move,
one direction and four gated-update hinges per coordinate), and eight
phase-test hinges; the affine move flag costs none.}
{Coordinate offsets and masks reach depth $3$, followed by at most
$\ell$ reduction layers. The minimum of the two fine-window terms and
$\min\{p_F,V_*\}$ are computed in parallel; combining them and applying
the final ReLU gives selector depth $6+\ell$ and output-write depth
$7+\ell$. Other paths are shorter.}

A layered realization carries the $s_g$ normalized inputs and all previously
computed nonnegative ReLU values. At most $N=95d+32$ such values are needed, so
$s_g+N=108d+42$ channels suffice at every raw layer. Each new affine row
reads the inputs and its predecessor values; identity rows carry the others.
{The final hidden layer computes the two hinges for each coordinate's
normalized clipping, bringing the maximum hidden depth to $8+\ell$.} It also
carries the original normalized input if needed.
Its $3s_g$ channels fit the same width. The output affine map takes the
clipping differences and adds no hidden layer. Thus the realization has no
skip connections. Unused channels are padded by zeros, and every dense matrix
entry and bias is counted. Identity maps on the cube fit the same topology.

The majority argument therefore proves \eqref{eq:paper-log-grid-error}.
At the end of decoding all write
phases vanish, so further calls preserve the output.
\end{proof}

{The extension to prescribed call sequences will reuse earlier modules
after loading. The following lemma gives the properties needed to let these
modules decode on later visits.}
\begin{lemma}[Common decoding after loading]
\label[lemma]{lem:paper-decoder-reuse}
The modules constructed in \cref{lem:paper-log-decoder} have the following
properties: each maps the normalized state cube into itself; all loading
modules agree on the entire slice $p_L=0$; and their layered realizations
retain the original normalized input coordinates through the last hidden
layer.
\end{lemma}
\begin{proof}
Normalization and final clipping give the first property. For the second,
the block codes enter through
$G_{2/3}(p_L,\theta_{L,r}w_r)$ in \eqref{eq:paper-log-register-updates},
and their origin-dependent feature increments through $G_2(p_L,\cdot)$
in \cref{sec:paper-log-update}. These gates vanish at $p_L=0$ for every
candidate value. The last-load flag enters only through
$(1-\zeta_j)p_L$ and $\zeta_jp_L$ in the phase equations
(\cref{app:decoder-machine}); fine decoding uses shared features, not the
stored origin. Common normalization and clipping preserve this equality,
including away from valid trajectories. Third, the layered realization
retains the original normalized input coordinates through its last hidden
layer, alongside the values needed to form its output.
\end{proof}

\subsubsection{Counting the input and median output maps}
The affine input map has $s_g(d+1)$ parameters. The output map extracts
the $Q$ normalized output state variables, sorts them, and returns three times
their median in the original coordinates. Its cost is paid once, separately
from the recurrent calls.

For an explicit dense bound, put
\[
 k=\lceil\log_2Q\rceil,\qquad p=2^k,\qquad
 w_{\mathrm{out}}=2p,\qquad h_{\mathrm{out}}=k(k+1).
\]
Pad the normalized outputs by ones to length $p$; the $(d+1)$st order
statistic is still the median of the original $Q$ values. {We use the
classical bitonic sorting network. Its recursive merge adds $k$ rounds at
size $2^k$, so $D_k=D_{k-1}+k$, $D_0=0$, and hence
$D_k=k(k+1)/2$ parallel compare-exchange rounds
\citep{batcher1968sorting}.}

To realize these sorting rounds as a dense ReLU network, for nonnegative
$v,w$ one round computes $\rho(v-w)$ alongside the input
values, then forms $\min(v,w)=v-\rho(v-w)$ and
$\max(v,w)=w+\rho(v-w)$ in its next hidden layer. At most $3p/2$ channels
are needed in the first layer and $p$ in the second. Padding both to $2p$
gives the stated width and depth; extraction and padding are part of the
first affine map, and median selection and rescaling are part of the final
one. Hence sufficient complete dense counts are
\begin{align}
 q_g={}&w_g(s_g+1)+(h_g-1)w_g(w_g+1)+s_g(w_g+1),\nonumber\\
 b_g={}&s_g(d+1)+w_{\mathrm{out}}(s_g+1)
 +(h_{\mathrm{out}}-1)w_{\mathrm{out}}(w_{\mathrm{out}}+1)
 +w_{\mathrm{out}}+1.
 \label{eq:paper-log-dense-counts}
\end{align}
In particular, $q_g=O(d^2\log(d+1))$ and
$b_g=O(d^2\log^2(d+1))$. Fixed coefficients and zero entries are included.
The parameter count and scalar-operation count of one evaluation of each
component have the same order.
{Storing at most $J$ modules and executing at most $T$ calls therefore
gives the total resource bounds, including the input and output maps,}
\begin{equation}
 {P=O\!\left(Jd^2\log(d+1)+d^2\log^2(d+1)\right),\quad
 U=O\!\left(Td^2\log(d+1)+d^2\log^2(d+1)\right).}
 \label{eq:paper-main-dense-cost}
\end{equation}

\subsubsection{{Coefficient magnitude and exact storage}}
\label{sec:paper-coefficient-bits}
\begingroup\par
The decoder stores long digit strings in bounded real numbers. To separate
their size from the number of bits needed to represent them, we count the
final dense coefficients after normalization and layer assembly.
For a rational $x=a/b$ in lowest terms with $b\ge1$, set
$\operatorname{ht}(x)=\log_2\max\{1,|a|,b\}$.
Encode a sign and the positive integers $|a|+1$ and $b$ with self-delimiting
binary codes. This takes $O(1+\operatorname{ht}(x))$ bits per entry, including
zeros, and permits entries of different lengths. The design fixes the
order in which the coefficients are stored.

\begin{proposition}[Magnitude and representation of the coefficients]
\label[proposition]{prop:paper-coefficient-bits}
For every $1\le J\le T$, the construction for \cref{thm:paper-main}
uses rational coefficients of magnitude at most $C_d(T+2)^{a_d}$,
with the same state, width, depth and parameter counts.
In the grid construction, put $K=L+F-1$, and set $K=0$ in the
constant-output case. Each coefficient takes $O_d(K+\log(T+2))$
bits in the encoding above. Each coefficient that does not encode target
data takes $O_d(\log(T+2))$ bits. The resulting costs are
$O_d(T)$ bits
per module and $O_d(JT)$ bits for all coefficients, including the
input and readout and separately stored copies.
\end{proposition}

\begin{proof}
\emph{Encoded values.}
Each of the $Q=2d+1$ codes in a loading module is of the form
$w_r=\sum_{\nu=1}^K\gamma_{r,\nu}4^{-\nu}$ with
$\gamma_{r,\nu}\in\{0,1,2\}$. Its value lies in $[0,2/3]$, and its
denominator divides $4^K$, so $\operatorname{ht}(w_r)\le2K$.

\emph{Fixed coefficients.}
The other primitive coefficients come from the grid scales $n,m,M$,
their reciprocals, the origins $\alpha_i/n$, $n^{-(d-1)}$ and the
shifts $\delta_r=(r-d)/(QM)$. The selectors use $\tau^{-1}=4QM$,
$\eta^{-1}=4Qm$ and $\kappa=2Qm$. For instance, the raw coarse selector
slope is at most $4(2d+1)(JT)^{1/d}$ since $M^d=BF\le JT$.
Counter and phase tests use integer thresholds at most $T$ and biases
of order $d$. The gates, digit reader and comparators use fixed
rational constants. The state interval endpoints in the proof of
\cref{lem:paper-log-decoder} are fixed rationals or come from the feature
and counter bounds, so they have height $O_d(\log(T+2))$. We may choose
unit spans for constant coordinates. Subtracting endpoints preserves
this height order, and taking a reciprocal exchanges numerator and
denominator. The resulting normalization, input and readout coefficients
thus have height $O_d(\log(T+2))$ and magnitude $(T+2)^{O_d(1)}$.

\emph{Dense arrays.}
Substituting the normalization and combining affine expressions between
ReLU evaluations expresses each dense entry as a sum of products of the
primitives. The number of operations in each such expression depends
only on $d$, since a module implements one update. Using
\[
 \operatorname{ht}(x\pm y)\le\operatorname{ht}(x)+\operatorname{ht}(y)+1,
 \qquad
 \operatorname{ht}(xy)\le\operatorname{ht}(x)+\operatorname{ht}(y)
\]
gives the stated height bounds. The same finite products and sums give
the magnitude bound since each block code satisfies $|w_r|\le2/3$.
The dense realization carries earlier ReLU outputs through identity rows,
so forming the entries requires no extra layers or channels. The median
readout uses only target-independent coefficients.

Splitting a stage gives each new stage its own copy of the module weights
and biases. Identity modules and the constant-output construction use fixed
rational entries. Since $K\le T$, storing all $O_d(1)$ coefficients of
one module takes $O_d(T)$ bits. The two end maps use
$O_d(\log(T+2))$ bits together, giving the total bound.
\end{proof}
\par\endgroup

\subsection{Completing the stage and call budgets}
\label{app:paper-budget-completion}
The construction above specifies grid sizes and the calls they require.
We now choose those sizes within $(J,T)$ and obtain exactly $J$ stages
without changing the computed function.
\subsubsection{Exactly \texorpdfstring{$J$}{J} separately stored modules}
\label{sec:exact-stage-count}
\begin{lemma}[Stage splitting and padding]
\label[lemma]{lem:exact-stage-count}
Fix $1\le J\le T$ and a common module topology that realizes the identity
on the state space. A stagewise architecture chosen independently of the target using $k\le J$ modules and
$n\le T$ calls can be realized with exactly $J$ separately stored modules and at most
$T$ calls, with the same output and module-size bounds.
\end{lemma}
\begin{proof}
If $n\ge J$, split the original runs of repeated calls into exactly $J$ nonempty
pieces, in their original order, and store a separate copy of the corresponding
module for each piece.  Such a split exists because $k\le J\le n$: each split
increases the number of pieces by one, up to the $n$ individual calls.
If $n<J$, first split all $n$ calls and append $J-n$ identity modules.
The resulting call count is $\max\{n,J\}\le T$ and the composition is unchanged.
The splitting and padding rule is independent of the target. Each copy stores
its own parameters. The construction assigns equal values to these copies,
but their parameters are counted separately.

This construction needs no additional channels or layers. On a normalized cube, a dense
module of width at least the state dimension realizes identity by carrying
every coordinate through its hidden layers.

\end{proof}

The normalized decoder in \cref{lem:paper-log-decoder} already has this
identity realization. Its dimension bounds therefore apply after splitting
and padding. Lower bounds for at-most-$J$ designs also hold for the
exactly-$J$ subclass.
At $J=T$, positivity and $\sum_j r_j\le T$ force all $r_j=1$; this is an
untied composition of the fixed-size modules, not a claim about unrestricted
feedforward architectures.

\subsubsection{Choosing a grid within the available budget}
\label{sec:all-budget-frontier}
The next lemma separates grid rounding from the network construction.
It will be used both when the call allocation can be chosen and when it is
prescribed.
Restricting the number of fine cells per coordinate to a multiple of four
simplifies the coordinate selectors in \cref{app:paper-log-depth}.

\begin{lemma}[Grid sizes within a storage and call budget]
\label[lemma]{lem:paper-grid-budget}
Let $d,K,S$ be positive integers with $1\le K\le S$ and $S\ge8\cdot4^d$.
There are integers $n\ge1$ and $m\in4\mathbb N$ such that, with
$B=n^d$, $F=m^d$, $M=nm$ and $L=\lceil\log_3(2M+1)\rceil$,
\[
 B\le K,\qquad B+L+F\le S,\qquad
 BF\ge\frac{KS}{64\cdot4^d}.
\]
The choices depend only on $d,K,S$.
\end{lemma}
\begin{proof}
Set $u=S/8$ and choose
\[
 n=\left\lfloor\min\{K,u\}^{1/d}\right\rfloor,\qquad
 m=4\left\lfloor u^{1/d}/4\right\rfloor.
\]
Since $u^{1/d}\ge4$, these satisfy $B\le K$ and $B+F\le2u$.
The elementary inequality $3^k\ge2k+1$ for integers $k\ge1$ gives
\[
 3^{n+m}\ge(2n+1)(2m+1)\ge2nm+1,
 \qquad L\le n+m\le B+F.
\]
Consequently, $B+L+F\le2(B+F)\le4u=S/2\le S$.
Using $\lfloor v\rfloor\ge v/2$ for $v\ge1$ gives
$n\ge\min\{K,u\}^{1/d}/2$ and $m\ge u^{1/d}/2$. Thus
\[
 BF\ge4^{-d}\min\{K,S/8\}(S/8)
      \ge\frac{KS}{64\cdot4^d},
\]
where the last inequality uses $K\le S$.
\end{proof}

\subsubsection{The upper bound for every budget}
\begin{theorem}[The main upper bound with logarithmic-depth modules]
\label{thm:paper-log-frontier}
For every $d\ge1$, $T\ge1$ and $1\le J\le T$, a network design with the
module dimensions of \cref{lem:paper-log-decoder}, exactly $J$ stages and
at most $T$ calls satisfies
\[
 P\le Jq_g+b_g,\qquad U=O(Tq_g+b_g),\qquad
 \|f-\Phi\|_\infty\le C\sqrt d\,(JT)^{-1/d}
\]
for every $f\in\cF_d^{\mathrm{Lip}}$ after a suitable parameter assignment.
Here $q_g,b_g$ are as in \eqref{eq:paper-log-dense-counts} and $C$ is absolute.
\end{theorem}
\begin{proof}
For $T\ge8\cdot4^d$, apply \cref{lem:paper-grid-budget} with $(K,S)=(J,T)$
and then \cref{lem:paper-log-decoder}. The resulting error is at most
\[
 \frac{3(1+\sqrt d/2)}{(BF)^{1/d}}
 \le A_d(JT)^{-1/d},\qquad
 A_d=12(1+\sqrt d/2)64^{1/d}\le C\sqrt d,
\]
where $C$ is absolute. Identity on the normalized cube fits the same dense
topology, so \cref{lem:exact-stage-count} gives exactly $J$ stages without
changing its state, width or depth, or exceeding $T$ calls.

For $T<8\cdot4^d$, use $J$ single-call identity modules and set the output
map to zero. Since $|f|\le1$ and $J\le T$,
\[
 (JT)^{1/d}\le T^{2/d}<16\cdot64^{1/d}\le A_d,
\]
so the same error bound holds. Both branches use the same padded dense
topology. The module
and input/output costs therefore give $P\le Jq_g+b_g$ and $U=O(Tq_g+b_g)$.
\end{proof}

This proves the upper half of \cref{thm:paper-main}. The matching capacity
lower bound is proved next.

\subsection{Capacity and the approximation lower bound}
\label{app:paper-capacity}
This argument supplies the lower half of \cref{thm:paper-main}. It applies
to every fixed network design under the module-size bounds, independently of
the decoder used for the upper bound.
The proof follows the standard reduction from uniform approximation to
shattering signs on a grid \citep[Theorem~4]{yarotsky2017error}.
We give an elementary Lipschitz extension of the grid data, then apply the
parameter--runtime theorem with stored weights as parameters and all
recurrent calls included in the runtime \citep[Theorem~2.3]{goldberg1995bounding}.

\begin{lemma}[From sign capacity to uniform error]
\label[lemma]{lem:paper-capacity-error}
Let $\mathcal H$ be a class of functions on $[0,1]^d$ whose threshold class
$\{\mathbf1[\Phi>0]:\Phi\in\mathcal H\}$ has finite VC dimension $V$.
Then
\[
 \sup_{f\in\cF_d^{\mathrm{Lip}}}\inf_{\Phi\in\mathcal H}
       \|f-\Phi\|_\infty\ge\tfrac18(V+1)^{-1/d}.
\]
{If $\mathcal H$ is the output class of an admissible network design with
at most $P$ stored parameters and $U$ scalar operations, then its threshold
class has $V\le C(P+1)(U+1)$ for an absolute constant $C$.}
Consequently, the module-size bounds imply
$\cE_d(J,T)\ge c_d(JT)^{-1/d}$ for every $1\le J\le T$.
\end{lemma}
\begin{proof}
Take the $n^d$ centers of grid cubes of side $1/n$ and assign arbitrary
values $v_i\in\{-1/(4n),1/(4n)\}$. These data satisfy the unit
Euclidean-Lipschitz condition. The function
\[
 x\longmapsto\min_i\{v_i+\|x-x_i\|_2\},
\]
clipped to $[-1/(4n),1/(4n)]$, extends the data to a member of
$\cF_d^{\mathrm{Lip}}$. Uniform error strictly below $1/(4n)$ for every
such target would realize all binary labelings on the grid. Choose
$n=\lfloor V^{1/d}\rfloor+1$. Then $n^d>V$ and
$n\le2(V+1)^{1/d}$, proving the first assertion, including $V=0$.

For the capacity bound, treat each target-dependent parameter as a real
input to the evaluator; there are at most $P$ such inputs. Target-independent
coefficients are fixed, although they are included in $P$.
Affine operations, each ReLU comparison and the final threshold test use
$O(U+1)$ exact arithmetic and comparison operations. The parameter--runtime
theorem therefore gives $V\le C(P+1)(U+1)$
\citep[Theorem~2.3]{goldberg1995bounding}. Reusing a stored parameter does
not create another independent real input.

Under the module-size bounds, $P\le q_d(J+2)$ and $U\le u_d(T+2)$.
Thus $V+1\le C_dJT$ for positive $J,T$. The constants are uniform over
fixed graphs, coefficients and schedules. Taking the infimum over these
designs after the worst-case error bound proves the last assertion.
\end{proof}

\paragraph{The same witness for H\"older targets.}
\label{par:paper-snowflake-witness}
For $0<\alpha\le1$, replace the grid values above by
$v_i\in\{-a,a\}$ with $a=1/(4n^\alpha)$ and use the distance
$\|x-y\|_2^\alpha$. This is a metric because
$(s+t)^\alpha\le s^\alpha+t^\alpha$. Distinct grid centers are at least
$1/n$ apart, so the assigned values satisfy the unit H\"older condition.
The same minimum extension and clipping, with this metric and range
$[-a,a]$, preserve that condition and the assigned values. Thus sign
capacity $V$ forces worst-case uniform error at least
\[
 a=\frac1{4n^\alpha}\ge\tfrac18(V+1)^{-\alpha/d},
 \qquad n=\lfloor V^{1/d}\rfloor+1,
\]
for the unit H\"older class with range $[-1,1]$. The constant $1/8$
uses $\alpha\le1$.

\Needspace{20\baselineskip}
\subsection{Constant-depth modules for finite \texorpdfstring{$L^p$}{Lp} error}
\label{app:paper-finite-lp}
{For finite $p$, bounded errors on sufficiently thin grid transition
regions contribute arbitrarily little to the $L^p$ error
\citep[Appendix~A.2]{zhang2023compositions}. A single grid therefore
suffices, allowing six-layer modules to attain the joint $J,T$ upper rate.}

\begin{proposition}[Finite \texorpdfstring{$L^p$}{Lp} approximation]
\label[proposition]{prop:paper-finite-lp}
For every integer $d\ge1$, $1\le p<\infty$ and integers $1\le J\le T$,
there is a multi-stage architecture chosen independently of the target with exactly $J$ modules and at most
$T$ calls such that every $f\in\cF_d^{\mathrm{Lip}}$ admits an assignment with
\begin{equation}
 \|f-\Phi\|_{L^p([0,1]^d)}\le C\sqrt d\,(JT)^{-1/d},
 \label{eq:paper-finite-lp-rate}
\end{equation}
where $C$ is absolute. The modules have state dimension $4d+10$, width
$24d+42$ in every hidden layer, and six hidden layers. In this construction,
both the input map $A_{\mathrm{in}}$ and the readout
$R_{\mathrm{out}}=A_{\mathrm{out}}$ are affine. The full costs satisfy
\[
 P=O((J+1)d^2),\qquad U=O((T+1)d^2).
\]
The module topology depends only on $d$. For each $p,J,T$, we choose
the fixed coefficients independently of $f$ and the remaining weights
separately for each $f$. Coefficient magnitude and precision are unrestricted.
\end{proposition}

We use the block codes and reflected traversal of
\cref{lem:finite-spatial-decoder,app:decoder-machine}. On a single grid,
a two-layer box selector suffices to locate the input within a block or cell.

\begin{proof}[Proof of \cref{prop:paper-finite-lp}]
\emph{Step 1. Select a box in two layers.}
For a box with origin $v$ and side length $b$, take $0<2\tau<b$ and
$0\le\lambda\le1$. Define
\begin{equation}
 S_\lambda(x;v,b)=\rho\!\left(\lambda-
 \sum_{i=0}^{d-1}\left[
 \rho\!\left(\frac{v_i+\tau-x_i}{\tau}\right)+
 \rho\!\left(\frac{x_i-v_i-b+\tau}{\tau}\right)
 \right]\right).
 \label{eq:paper-lp-selector}
\end{equation}
Every term in the sum is nonnegative. All terms vanish inside the box
with a margin $\tau$ removed, {whereas at least one term is $\ge1$ outside the open box.} Hence $S_\lambda$ lies in $[0,\lambda]$, equals $\lambda$
on the smaller box, and is zero outside the open box. This uses $2d+1$
ReLUs in two layers. In particular, $S_0$ vanishes everywhere.
Use the two-hinge ReLU gate $G_R$ from \cref{app:paper-log-depth};
its identity $G_R(0,z)=0$ holds even for unbounded unused candidates.

\emph{Step 2. Realize one complete decoding update.}
Let $n,m\ge1$ be integers, and put
\[
 B=n^d,\qquad F=m^d,\qquad M=nm,\qquad
 L=\lceil\log_3(2M+1)\rceil.
\]
Each block code contains $L$ digits for the initial value and $F-1$ increments.
Write $a_0$ for the initial-value accumulator of \cref{app:decoder-machine}.
Keep the $s=4d+10$ state variables
\[
 (x,z,o,a_0,q,y,c,b,{N_A,N_F},p_L,p_A,p_F,p_D).
\]
The four vectors $x,o,c,b$ have dimension $d$ and all other state variables
are scalar. Initially, the input is $x$, all direction bits and $p_L$
equal one, and all other state variables equal zero. A module stores its coarse
origin $v_j$, last-loading flag $\zeta_j$, and target code $e_j$.
For $0<\tau<(2M)^{-1}$, use
\[
 \theta_L=\beta+(1-\beta)S_1(x;v_j,1/n),\qquad
 \theta_F=S_{p_F}(x-o;c/M,1/M),\qquad
 \beta=\mathbf1_{\{B=1\}}.
\]
Thus the fine selector already includes its phase flag. The singleton
coarse grid uses the same graph with a constant loading selector.

With these selectors, the code $z$, accumulator $a_0$, current value $q$
and output $y$ follow \eqref{eq:paper-log-register-updates} of
Appendix~\ref{sec:paper-log-update} for one copy, with $w_r=e_j$ and
$a_r=a_0$. The digit reader is $\operatorname{dig}_4(z)$, and
$s_F=\rho(p_F-\iota)$ with $\iota=E_0(N_F)$ enables the fine-phase code
shift only after the first fine call. The fine selector also needs the
origin of the selected block, which is stored at loading by
\[
 o_i^+=o_i+G_1(p_L,\theta_L v_{j,i}).
\]
Both $e_j$ and $v_{j,i}$ enter as affine coefficients. As in Step~4 of
Appendix~\ref{sec:paper-log-update}, each prefix of the blocked-axis bits
needs one ReLU to compute its carry. These prefix tests run in a single
layer with $O(d^2)$ coefficients and scalar operations. The fine
selector reads the current cell before the traversal advances. For $m=1$,
every axis is blocked and the cell stays fixed.

Normalize the raw state intervals affinely to $[0,1]^s$, and clip to that
cube only at the end of the call. The raw intervals are $[0,1]$ for
$x,o,b$ and the flags, $[0,2/3]$ for $z$, $[0,6]$ for $a_0$,
$[-1,1]$ for $q,y$, $[0,\max\{1,m-1\}]$ for each $c_i$,
$[0,L]$ for ${N_A}$, and $[0,F]$ for ${N_F}$. All scales are positive.

{The counters, directions and phases follow the valid trajectory of
\cref{app:decoder-machine} independently of the decoded registers.
Outside the grid face strips, exactly one coarse selector loads
$(z,o)=(e_j,v_j)$. Initial-value calls preserve a legal code suffix and
decoded prefix.}

{On the first fine call, $q=0$, so the increment candidate
$q+(\operatorname{dig}_4(z)-1)/M$ lies in $[-1/M,1/M]$. Since $a_0-1\in[-1,1]$,
the radius-two gate selects this decoded initial value.
Later calls read valid increments and write $y$ only at the matching cell.
Hence the register bounds hold, clipping is inactive, and after $B+L+F$
calls $y$ is the encoded cell value.}
Clipping bounds the output on the remaining inputs, and the done phase
makes further calls to the last module preserve it.

\emph{Step 3. Count six hidden layers.}
The two selectors use $4d+2$ ReLUs. The traversal and its gated updates
use $14d$, and the origin writes use $2d$. Scalar operations use another
$30$: four digit-reader hinges, two for selecting the current value,
six code-write hinges, two each for the initial value, value and output writes,
four for $\iota$ and $s_F$, and eight for the phase-completion tests.
The total is therefore $N=20d+32$.

\Needspace{5\baselineskip}
{The longest path is the reflected traversal. Its five levels compute
the endpoint tests, blocked bits, prefix carries, signed moves, and gated
counter or direction updates in turn. Both box selectors and the decoded
value are available by level two, so the origin and output writes fit at
level three. All these updates use the old state.}

As in \cref{app:paper-log-depth}, carry the $s$ normalized nonnegative
inputs and the ReLU values already computed. Width $w=s+N=24d+42$
therefore suffices. {The sixth hidden layer clips the updated state.} It
uses $2s$ clipping hinges and retains the $s$ original inputs, with
$3s\le w$. The final affine map
returns the clipping differences, or the retained input in identity mode.
Every hidden layer is padded to the same width $w$;
there are no skip connections. The complete dense counts are
\begin{align}
 q_{\mathrm{lp}}
   &=w(s+1)+5w(w+1)+s(w+1),\nonumber\\
 b_{\mathrm{lp}}&=s(d+1)+(s+1)=s(d+2)+1.
 \label{eq:paper-lp-dense-counts}
\end{align}
Here $b_{\mathrm{lp}}$ counts affine initialization and scalar readout.
Both counts are $O(d^2)$ and include every fixed coefficient and zero entry.
The exact scalar-operation counts have the same order.

\emph{Step 4. Bound the integral error and fit the budgets.}
At each fine-cell center $x_{j,k}$, encode
$q_{j,k}=\lfloor Mf(x_{j,k})\rfloor$.
Neighboring centers are $1/M$ apart, so their quantized values have
increments in $\{-1,0,1\}$. The good-region error is at most
$(1+\sqrt d/2)/M$. The union of the fine-grid face strips has measure
at most $2d(M+1)\tau\le4dM\tau$ and contains the coarse-grid boundaries.
Since the target and output both lie in $[-1,1]$,
\[
 \|f-\Phi\|_p\le\frac{1+\sqrt d/2}{M}
                       +2(4dM\tau)^{1/p}.
\]
Taking $\tau=(2^{p+2}dM^{p+1})^{-1}$ makes the second term $1/M$
and satisfies $0<2\tau<1/M$. Thus the error is at most
$(2+\sqrt d/2)/M$.

For $T\ge8\cdot4^d$, use the grids of \cref{lem:paper-grid-budget};
the decoder above accepts these choices of $n,m$. Since
\[
 \frac{2+\sqrt d/2}{M}\le\frac{3(1+\sqrt d/2)}{M},
\]
the budget calculation in \cref{thm:paper-log-frontier} gives
\eqref{eq:paper-finite-lp-rate}. Below that threshold, use zero output
and the same small-budget estimate, since its $L^p$ error is at most one.
The identity mode and \cref{lem:exact-stage-count} give exactly $J$
stages and at most $T$ calls in every case, with no change of local topology.
Copied modules occupy separate parameter vectors. Hence
$P\le Jq_{\mathrm{lp}}+b_{\mathrm{lp}}$ and
$U=O(Tq_{\mathrm{lp}}+b_{\mathrm{lp}})$, as claimed.
\end{proof}

The norm-dependent choice is the strip width and the associated weights.
In particular, $\tau^{-1}=2^{p+2}dM^{p+1}$ grows with $p$ and resolution.
The argument applies to each finite $p$ and does not give a uniform-error
guarantee for one fixed numerical network by sending $p$ to infinity.

\subsection{Uniform approximation of H\"older functions}
\label{app:paper-holder}
The Lipschitz condition controls how much neighboring grid values can differ.
Changing the quantization scale allows the same decoder to handle H\"older
functions. Choosing the quantization scale from target regularity is already
part of the finite-alphabet coding approach \citep{yarotsky2020phase}.
The result below transfers our joint storage--call bounds to this class;
it does not require a new decoder. For $0<\alpha\le1$, define
\[
 \mathcal H_d^\alpha
 =\{f:[0,1]^d\to[-1,1]:|f(x)-f(y)|\le\|x-y\|_2^\alpha
                         \text{ for all }x,y\}.
\]
Let $\cE_{d,\alpha}(J,T)$ denote \eqref{eq:paper-minimax} with
$\cF_d^{\mathrm{Lip}}$ replaced by $\mathcal H_d^\alpha$, under the same
module-size bounds. In particular, $\cE_{d,1}=\cE_d$.

\begin{corollary}[H\"older uniform approximation frontier]
\label[corollary]{cor:paper-holder}
For every $d\ge1$ and $0<\alpha\le1$, there are $c_{d,\alpha}>0$ and an
absolute constant $C>0$ such that, for all integers $1\le J\le T$,
\begin{equation}
 c_{d,\alpha}(JT)^{-\alpha/d}
 \le\cE_{d,\alpha}(J,T)
 \le C d^{\alpha/2}(JT)^{-\alpha/d}.
 \label{eq:paper-holder-frontier}
\end{equation}
The upper bound uses the module dimensions of \cref{lem:paper-log-decoder}
and the same full resource counts \eqref{eq:paper-main-dense-cost}.
The topology is independent of $\alpha,J,T$. For each $\alpha,J,T$, the fixed
numerical coefficients are chosen independently of the target, with
unrestricted magnitude and precision.
\end{corollary}
\begin{proof}
\emph{Upper bound.}
Use the grids and shifts in \cref{lem:paper-shifted-grids}. At resolution
$M=nm$, replace its normalized targets by
\[
 \lambda_M=3^\alpha M^{1-\alpha},\qquad
 g_r(v)=\lambda_M^{-1}f\!\left(\operatorname{clip}_{[0,1]^d}
                    (3v-\boldsymbol1-3\delta_r\boldsymbol1)\right).
\]
Since $\lambda_M\ge1$, we have $|g_r|\le1$. Clipping is nonexpansive,
so neighboring fine-cell centers $v,w$ satisfy
\[
 |g_r(v)-g_r(w)|
 \le\lambda_M^{-1}(3/M)^\alpha=M^{-1}.
\]
Thus $q=\lfloor Mg_r\rfloor$ lies in $[-M,M]$ and has successive
increments in $\{-1,0,1\}$. These are precisely the code conditions of
\cref{lem:finite-spatial-decoder}; global Lipschitz regularity of $g_r$
is unnecessary.

{We reuse the circuit constructed in the proof of
\cref{lem:paper-log-decoder}, rather than its Lipschitz-only approximation
statement. The circuit reads any block codes satisfying the conditions of
\cref{lem:finite-spatial-decoder}, as the H\"older codes above do. Its
spatial features, state bounds, gates and $B+L+F$ calls are unchanged.}
Replace the final output scaling by
$\lambda_M$, so that the output is $\lambda_M\operatorname{med}_r y_r$.
For a good shifted copy, $y_r=q/M$ at a center within distance
$\sqrt d/(2M)$ of $u_r(x)$, and hence
\[
 |f(x)-\lambda_M y_r(x)|
 \le \left(\frac{3\sqrt d}{2M}\right)^\alpha+\frac{\lambda_M}{M}
 =3^\alpha\bigl[1+(\sqrt d/2)^\alpha\bigr]M^{-\alpha}.
\]
The shifted-grid argument still makes a strict majority of copies good at
every input, so the median has the same bound. Scaling changes only the
existing final affine coefficients of the median network; all recurrent
state variables retain their original ranges.

For $t\ge0$, $1+t^\alpha\le2(1+t)^\alpha$, so the grid error is at most
\[
 2\left[\frac{3(1+\sqrt d/2)}M\right]^\alpha.
\]
Use the grid choice, stage splitting and padding from
\cref{thm:paper-log-frontier}. With $A_d\le C_0\sqrt d$ as in that proof,
the resulting error is at most
\[
 2A_d^\alpha(JT)^{-\alpha/d}
       \le C d^{\alpha/2}(JT)^{-\alpha/d},
\]
where $C$ is absolute. In the zero-output branch of that proof,
$1\le A_d(JT)^{-1/d}$; raising this inequality to $\alpha$ proves the
same bound. Both branches retain the same topology and full parameter
and operation counts.

\emph{Lower bound.}
Fix a network design and let $V$ be the VC dimension of its threshold class.
The \hyperref[par:paper-snowflake-witness]{H\"older version of the grid witness
in Appendix~\ref*{app:paper-capacity}} gives worst-case uniform error at least
$\tfrac18(V+1)^{-\alpha/d}$ on $\mathcal H_d^\alpha$.
The parameter--runtime part of
\cref{lem:paper-capacity-error} is independent of the target class and gives
$V+1\le C_dJT$ uniformly over admissible network designs. Taking the infimum
over designs proves the lower bound.
\end{proof}

For fixed $d$ and $\alpha$, uniform accuracy $\varepsilon$ therefore requires
$JT$ of order $\varepsilon^{-d/\alpha}$. Less regular targets need a larger
budget, while the same exchange between stored modules and calls remains
available. This can inform representation budgets for spatial surrogates
with a known H\"older bound. It is a worst-case approximation statement;
the output scale grows with resolution when $\alpha<1$, and no bound on
numerical precision is imposed.

\Needspace{14\baselineskip}
\section{Proofs for prescribed call sequences}
\label{app:paper-allocation}
{The proof of \cref{thm:paper-allocation} has two upper-bound constructions.
Appendix~\ref{app:paper-sequence-upper} first gives the simpler
$H^{-1/d}$ bound by loading selected codes before a shared decoding window.
Appendix~\ref{app:paper-multi-window} allows several windows and attains
$W^{-1/d}$ with the same module-size bounds. Together with the capacity
lower bound in Appendix~\ref{app:paper-sequence-capacity}, this proves the
matching rate in Theorem~\ref{thm:paper-allocation}.
Appendices~\ref{app:paper-sequence-consequences}
and~\ref{app:paper-contiguous-allocations} apply these bounds to call-order
comparisons and contiguous-stage allocations. The single-window construction
also explains why $H$ still characterizes retention of the budget frontier.}

Throughout, $\sigma$ is fixed independently of the input and target, visits
all $J$ modules, and has length $T$. Modules are relabelled by first
appearance. The quantities $\tau_j,H,W$ and the minimax class are those
of \cref{sec:paper-allocation}. {For the proof, write
$R_j=T-\tau_j+1$ for the calls from module $j$'s first visit onward,
including that visit. Then $H(\sigma)=\max_{1\le j\le J}jR_j$.}
The common module-size bounds include the construction below. Input and
output maps are evaluated once and counted.

\subsection{{Decoding after the last selected load}}
\label{app:paper-sequence-upper}
The normalized decoder of \cref{lem:paper-log-decoder} uses $B=n^d$
coarse blocks, $F=m^d$ fine cells with $m\in4\mathbb N$, $M=nm$, and
$L=\lceil\log_3(2M+1)\rceil$. {Its $B$ loading updates are followed by
$L+F$ decoding updates, which together form a single shared
\emph{decoding window}.}
The uniform error is at most $3(1+\sqrt d/2)/M$.
Write $D_j$ for its loading module for block $j$ and $p_L$ for the loading
flag. By \cref{lem:paper-decoder-reuse}, each $D_j$ preserves the normalized
state cube, all $D_j$ agree on $p_L=0$, and their layered realizations retain
the original input coordinates. Thus an earlier loading module can perform
later decoding, with its inputs available for the gate below.

Using an auxiliary state to switch between repeated maps is an established
construction \citep[Proposition~3.3 and Appendix~E]{zhang2023compositions}.
Here the added control tracks loading progress: it must load each selected
module only once, then allow every later visit to perform the common update.
The next lemma supplies this rule and its module dimensions.

\begin{lemma}[Loading on first visits]
\label[lemma]{lem:paper-clocked-log-decoder}
\label{par:paper-selected-loads}
Choose any $B\le J$ modules $G_{i_1},\ldots,G_{i_B}$, listed in order of first visit.
If $R_{i_B}\ge 1+L+F$, the decoder can load block $j$ on the first visit
to $G_{i_j}$ and finish decoding along the prescribed sequence. The
modules have dimensions
\begin{equation}
 s=13d+11,\qquad w=108d+45,\qquad
 h=9+\lceil\log_2d\rceil.
 \label{eq:paper-clocked-log-dimensions}
\end{equation}
Every hidden layer has width $w$. {Each call performs a loading or
decoding update, or preserves the state.} The affine input and ReLU median output
maps remain outside the recurrent modules. {Each recurrent module has
$q$ dense parameters, and the input and output maps together have $b$, where}
\begin{align}
 q={}&w(s+1)+(h-1)w(w+1)+s(w+1)
        =O(d^2\log(d+1)),\nonumber\\
 b={}&s(d+1)+w_{\mathrm{out}}(s+1)
 +(h_{\mathrm{out}}-1)w_{\mathrm{out}}(w_{\mathrm{out}}+1)
 +w_{\mathrm{out}}+1
 =O(d^2\log^2(d+1)),
 \label{eq:paper-clocked-log-cost}
\end{align}
where $w_{\mathrm{out}},h_{\mathrm{out}}$ are the median network dimensions
in \cref{app:paper-log-depth}. Thus $P\le Jq+b$ and $U=O(Tq+b)$.
\end{lemma}
\begin{proof}
\emph{Enable each load once.}
Give $G_{i_j}$ loading rank $j$ and the base map $D_j$ for block $j$.
The last-load flag is set only at rank $B$. Give every unselected module
rank zero and a copy of the same base map $D_0$, with a fixed coarse-block
origin and zero codes. Let $c\in[0,1]$ record loading progress, initially
zero. Writing $C_{01}(v)=\rho(v)-\rho(v-1)$, the gate at rank $j$ is
\begin{align}
 e_j(c)&=C_{01}(j-Bc),&
 a_j&=e_j(c)-\rho(e_j(c)-p_L),\nonumber\\
 \beta_j&=1-p_L+a_j,&c^+&=c+a_j/B.
 \label{eq:paper-sequence-control}
\end{align}
For each normalized base-state coordinate, use
\begin{equation}
 z_i^+=\rho(z_i-\beta_j)+D_{j,i}(z)
                           -\rho(D_{j,i}(z)-\beta_j).
 \label{eq:paper-sequence-update}
\end{equation}
Both updates read the old state. On the whole cube,
$a_j=\min\{e_j,p_L\}$ gives $0\le a_j\le p_L$ and $0\le\beta_j\le1$.
For every rank $0\le j\le B$,
\[
 0\le Bc^+\le Bc+C_{01}(j-Bc)\le\max\{Bc,j\}\le B.
\]
The state update equals
$\rho(z_i-\beta_j)+\min\{D_{j,i}(z),\beta_j\}$, which lies in $[0,1]$.
It equals $z_i$ at $\beta_j=0$ and $D_{j,i}(z)$ at $\beta_j=1$.
Thus the complete enlarged cube remains invariant.

\emph{Follow the prescribed sequence.}
Initially $p_L=1$ and $Bc=0$. Suppose $k<B$ blocks have been loaded
and $Bc=k$, with $p_L=1$.
A call to an unselected or already loaded module has rank $j\le k$,
so $e_j=\beta_j=0$ and the state waits. The next selected module to
appear has rank $k+1$, so $a_j=\beta_j=1$ and its call loads the block
and increments $Bc$. The final load switches $p_L$ to zero. From then
on $\beta_j=1$ at every rank, so all modules, including those of rank
zero, perform the common decoding update of \cref{lem:paper-decoder-reuse}.
There are $R_{i_B}-1\ge L+F$ calls
after the last load. Once decoding is complete, further calls preserve the output.

\emph{Realize the gate within the stated module size.}
The base realization carries its original normalized inputs through every
hidden layer. Three additional channels suffice. In the first layer they
are $c,u_+=\rho(j-Bc),u_-=\rho(j-Bc-1)$; in the second they become
\[
 c,\qquad e=\rho(u_+-u_-),\qquad
 v=\rho(u_+-u_--p_L).
\]
Carry $c,e,v$ thereafter. The quantities $a_j=e-v$, $\beta_j$, and $c^+$
are affine in these channels and the original $p_L$, so the width is
$w_g+3=108d+45$ throughout the original $h_g$ layers.
Append one hidden layer containing, for each base coordinate, $D_{j,i}(z)$
and the two gating hinges in \eqref{eq:paper-sequence-update}, together
with $c^+$. These nonnegative values need $3s_g+1$ channels, which fit
within the same width. The final affine layer forms the differences.
Hence $s=s_g+1$ and $h=h_g+1$, giving
\eqref{eq:paper-clocked-log-dimensions}. Padding unused channels and
counting all matrix entries and biases gives
\eqref{eq:paper-clocked-log-cost}. The output map assigns zero weight
to $c$. Every scheduled call evaluates its selected
module in full, including calls that preserve the state.
\end{proof}

\paragraph{Grid sizes for every budget.}
{Choose an index $a$ attaining} $H=\max_j jR_j$, set $k=\lceil a/2\rceil$,
and write $R=R_k$. Since first visits are distinct calls,
$\tau_a-\tau_k\ge a-k$, so $R_k\ge a-k+1\ge k$.
Also $kR_k\ge aR_a/2=H/2$.
If $R\ge8\cdot4^d$, apply \cref{lem:paper-grid-budget} with $(K,S)=(k,R)$.
It supplies $B\le k$, $F=m^d$ with $m\in4\mathbb N$, and $B+L+F\le R$,
with
\[
 BF\ge\frac{kR}{64\cdot4^d}\ge\frac{H}{128\cdot4^d}.
\]
Select the first $B$ modules. Since $B\ge1$ and $R_B\ge R$, at least
$L+F$ calls remain after module $B$ first appears.
Applying \cref{lem:paper-clocked-log-decoder} gives error at most
$12(1+\sqrt d/2)128^{1/d}H^{-1/d}\le C\sqrt d\,H^{-1/d}$.
If $R<8\cdot4^d$, then $H\le2kR\le2R^2<128\cdot16^d$;
zero output gives the same bound since $16\le12(1+\sqrt d/2)$.
All grid choices and fixed coefficients depend only on $d,\sigma$, before
the target. {This proves the single-window upper bound
$\cE_d(\sigma)\le C\sqrt d\,H^{-1/d}$. Appendix~\ref{app:paper-multi-window}
uses several windows to obtain the matching upper bound in
\cref{thm:paper-allocation}.}

\subsection{Capacity along a fixed call sequence}
\label{app:paper-sequence-capacity}
We use the standard activation-pattern partition of parameter space and
polynomial sign counting \citep[Section~4 and Lemma~17]{bartlett2019nearly}.
{For a prescribed sequence, the additional step is to track when each
module's parameters first enter the computation. We group calls while the
number of visited modules stays within a factor of two, which bounds the
parameter variables available in each group. Repeated visits add operations
without introducing new variables, so the total group cost is controlled by
$W$.}

\Needspace{16\baselineskip}
\begin{lemma}[Capacity of a prescribed call sequence]
\label[lemma]{lem:paper-allocation-capacity}
For every fixed admissible design with sequence $\sigma$, the class
$\{\mathbf1[\Phi_{\mathcal A,\theta}>0]:\theta\}$ has VC dimension at most
$C_dW(\sigma)$. The constant is uniform over designs and sequences under the
module-size bounds.
\end{lemma}
\begin{proof}
Fix $n\ge1$ sample inputs. Let $n_t$ count the distinct modules visited
by call $t$. {Because $n_t$ is nondecreasing, the following groups of
calls are contiguous:}
\[
 I_i=\{t:2^i\le n_t<2^{i+1}\},\qquad
 0\le i\le\lfloor\log_2J\rfloor.
\]
{Throughout $I_i$, fewer than $2^{i+1}$
modules have been reached, so parameters of later modules cannot yet enter
the computed state.}
Include the input map in the first interval and the output map and final
threshold test in the last. Let $g_i\ge1$ bound the operations in interval
$i$ and $p_i\ge1$ the parameter variables available by its end. The common
module-size bounds give
\[
 g_i\le C_d(|I_i|+2),\qquad p_i\le C_d2^i.
\]
In particular,
\begin{equation}
 \sum_i p_i g_i\le C_dW(\sigma),\qquad \sum_i p_i\le C_dJ.
 \label{eq:app-dyadic-cost}
\end{equation}
Indeed, $2^i\le n_t$ on $I_i$, so
{$2^i|I_i|\le\sum_{t\in I_i}n_t$. Summing over the groups gives
$\sum_i2^i|I_i|\le W$.} The bound
$\sum_i2^i\le2J$ absorbs the input and output costs because $W\ge J$.

Fix a region of parameter space on which all preceding activation
decisions, for every sample, are specified. Incoming state coordinates
then have fixed polynomial expressions in the preceding parameters.
Within any subsequent branch, every preactivation is a polynomial of
degree at most $D=C_d(T+2)$. An affine layer increases parameter degree
by at most one, and a fixed ReLU branch either preserves its input or
returns zero. This uses the affine/ReLU model, without multiplication
of two computed states.

For one sample, enumerate all branches within group $i$ and all predicates
on those branches. There are at most $(g_i+1)2^{g_i}$ predicates. Their
union over the samples contains at most
$M_i=n(g_i+1)2^{g_i}$ polynomials, each involving at most $p_i$ variables
and of degree at most $D$. The signs of this union determine the actual
branch of every sample, hence their joint activation pattern. Unrealizable
branches only enlarge the union.
Polynomial sign counting bounds the number of refinements by
$[CD(M_i+1)]^{p_i}$ for all $M_i,p_i\ge1$; the trivial $2^{M_i}$ bound
suffices when $M_i<p_i$ \citep[Lemma~17]{bartlett2019nearly}.
{We use the strict threshold $\mathbf1[z>0]$, which assigns zero to $z=0$; polynomial zero sets are included in the sign count.} The logarithm of this
uniform bound is at most
\[
 C_d p_i\bigl[g_i+\log(n(T+2))\bigr],
\]
where the constants depend only on the module-size bounds and $d$.
Restricting sign vectors to a preceding region cannot increase their number.
The bound is uniform over its polynomial expressions and does not require
the region to be connected.

Let $\Pi(n)$ denote the largest number of binary output labelings realizable
on any $n$ inputs. Multiplying the refinement counts and using \eqref{eq:app-dyadic-cost}
therefore gives the growth-function estimate
\begin{equation}
 \log\Pi(n)\le C_dW(\sigma)+C_dJ\log(n(T+2)).
 \label{eq:app-allocation-growth}
\end{equation}
If these $n$ samples are shattered, $\log\Pi(n)=n\log2$. Using
$\log x\le C\sqrt x$ separately for $n$ and $T+2$ gives
\[
 n\le C_d\bigl[W(\sigma)+J\sqrt n+J\sqrt T\bigr]
   \le \tfrac12 n+C'_d\bigl[W(\sigma)+J^2+T\bigr]
   \le \tfrac12 n+C''_dW(\sigma).
\]
The middle inequality is Young's inequality; the last uses
$W\ge T$ and $W\ge J(J+1)/2$. Thus every shattered sample has
$n\le C_dW(\sigma)$, uniformly over fixed designs, proving the claim.
\end{proof}

The grid argument in \cref{lem:paper-capacity-error} now gives
$c_dW(\sigma)^{-1/d}$ as a uniform lower bound on approximation error.
Taking the infimum over designs proves the lower half of
\cref{thm:paper-allocation}.

\paragraph{{Capacity after fixing a subset of the weights.}}
\label{par:paper-conditional-capacity}
\begingroup\par
For the unequal descriptions in \cref{app:paper-unequal-descriptions},
fix the input, output and initialization and all modules outside a
set $\mathcal V$. Let $K=|\mathcal V|\ge1$ and
$T'=\max_{j\in\mathcal V}R_j$. Up to the first call to $\mathcal V$ the
state is fixed on each sample. In the remaining $T'$ calls, group by the
number of distinct modules from $\mathcal V$ already visited. The same
branch count as above applies with at most $C_d2^i$ free variables in
group $i$ and degree at most $C_d(T'+2)$. Count operations of every
call in the group, since a fixed module can process states that already
depend on free parameters. The sum of the group costs is then at most
$C_d W_{\mathcal V}$, where $W_{\mathcal V}=\sum_{j\in\mathcal V}R_j$
counts the visited free modules across the tail. Thus the threshold
growth function with only these parameters free satisfies
\begin{equation}
 \log \Pi_{\mathcal V}(n)
 \le C_d W_{\mathcal V}+C_dK\log\bigl(n(T'+2)\bigr).
 \label{eq:app-conditional-growth}
\end{equation}
The estimate is uniform over the fixed coefficients. If $\mathcal V$ is
empty there is a single function.
\par\endgroup

\subsection{Frontier retention and the same-count comparison}
\label{app:paper-sequence-consequences}
The timing criterion follows from the elementary comparison
\begin{equation}
 \frac{W^2}{4JT}\le H\le W\le JT.
 \label{eq:app-allocation-comparison}
\end{equation}
For the first inequality, set $k=\lceil W/(2T)\rceil\in\{1,\ldots,J\}$.
{Double counting gives $W=\sum_{b=1}^J R_b$. Since the remaining-call
counts are nonincreasing,}
\[
 W=\sum_{b=1}^J R_b\le(k-1)T+JR_k<\frac W2+JR_k.
\]
Thus $k\ge W/(2T)$ and $R_k>W/(2J)$, giving $H\ge kR_k\ge W^2/(4JT)$.
For the remaining inequalities, every $b$ satisfies
$bR_b\le\sum_{j=1}^bR_j\le W$, and $R_b\le T$.

\begin{corollary}[Enough calls after enough first visits]
\label[corollary]{cor:paper-timing}
Fix constants $a,b\in(0,1]$. If some first visit $\tau_k$ satisfies
\begin{equation}
 k\ge aJ,\qquad R_k\ge bT,
 \label{eq:paper-suffix-condition}
\end{equation}
then, under fixed module-size bounds large enough for the construction,
\[
 \cE_d(\sigma)\asymp_{d,a,b}(JT)^{-1/d}.
\]
Conversely, if $\cE_d(\sigma)\le K(JT)^{-1/d}$ for a fixed $K>0$, there is
$a>0$, depending only on $d,K$ and the module-size bounds, and an index $k$ with
$k\ge aJ$ and $R_k\ge aT$.
\end{corollary}

\begin{proof}
{Condition \eqref{eq:paper-suffix-condition} gives $W\ge kR_k\ge abJT$.}
The rate follows from \cref{thm:paper-allocation} and $W\le JT$.
Conversely, the lower bound gives $W\ge cJT$ for some $0<c\le1$
depending only on $d,K$ and the module-size bounds. The index used to prove
\eqref{eq:app-allocation-comparison} then satisfies
$k\ge W/(2T)\ge cJ/2$ and $R_k>W/(2J)\ge cT/2$.
This gives the explicit first-visit condition with $a=c/2$.
\end{proof}
This proves the characterization in \cref{sec:paper-timing-criterion}:
along a sequence of budgets, attaining the frontier with a fixed error
multiplier is equivalent to $H$ (or $W$) remaining a fixed fraction of $JT$.
The fractions depend only on that multiplier, $d$, and the module-size bounds, independently of the budgets.

Every sequence has $R_1=T$ and $R_j\ge J-j+1$, because modules not yet
visited must still appear. Consequently,
\begin{equation}
 H\ge\max\{T,J^2/4\}.
 \label{eq:paper-allocation-baseline}
\end{equation}

\begin{figure}[t]
\centering
\includegraphics[width=\linewidth]{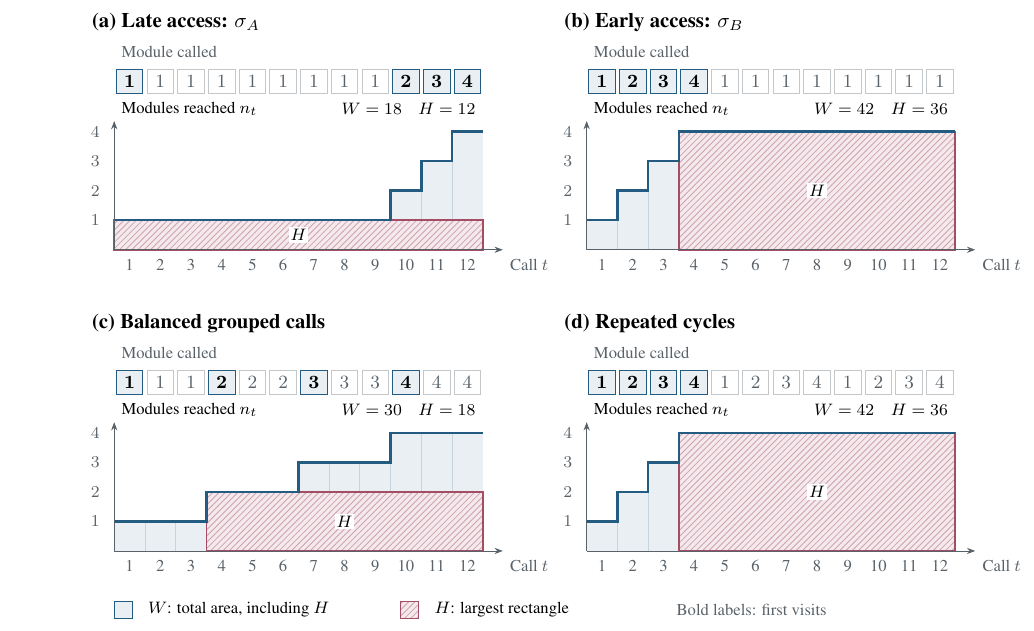}
\caption{Call sequences and their access curves for $J=4$ and $T=12$.
Each timeline entry is a module label, aligned with one call below.
Panels (a,b) have identical per-module counts but delay or advance access to
modules $2,3,4$. Panels (c,d) call each module three times, either consecutively
or cyclically. The full area under each curve, including the {hatched} rectangle, gives $W$;
the {hatched} rectangle attains $H$.
{Balanced grouped calls and repeated cycles both retain the
$(JT)^{-1/d}$ approximation order.}
{$W$ determines the minimax error up to dimension-dependent constants;
$H$ describes the single-window construction.}}
\label{fig:paper-sequence-access-comparison}
\end{figure}

\paragraph{{Repeated cycles and balanced grouped calls.}}
For a sequence of $r$ repetitions of $(1,\ldots,J)$, we have $T=Jr$ and
$\tau_j=j$, so
\[
 W=JT-\frac{J(J-1)}2,\qquad
 H=\max_{j\le J}j(T-j+1)\ge JT/4.
\]
The last inequality follows by taking $j=\lceil J/2\rceil$.
Any sequence beginning with {an initial full pass} through its modules has the
same first-visit times. {For balanced grouped calls, the rounded uniform
allocation in \cref{prop:paper-uniform-robustness} gives $H\ge JT/4$; the same
order holds when no module receives more than a fixed multiple of $T/J$ calls.}
{Figure~\ref{fig:paper-sequence-access-comparison}(c,d) illustrates the
access curves for balanced grouped calls and repeated cycles.}
\paragraph{Identical counts, different access times.}
For $\sigma_A$ in \eqref{eq:paper-same-count-sequences},
$R_1=T$ and $R_j=J-j+1$ for $j\ge2$. Hence
\[
 W=T+J(J-1)/2,\qquad H\asymp T+J^2.
\]
For $\sigma_B$, $\tau_j=j$ and the preceding calculation gives
$H\asymp W\asymp JT$. Theorem~\ref{thm:paper-allocation} therefore proves
\eqref{eq:paper-same-count-rates}, under the same local size bounds.
{Figure~\ref{fig:paper-sequence-access-comparison}(a,b) shows how these
identical call counts produce different access curves and values of $H,W$.}
Each sequence has its own design and target-dependent parameter assignment.

{For this pair the error ratio is of order $[JT/(T+J^2)]^{1/d}$.
Since $(T+J^2)/(JT)=1/J+J/T$, the ratio diverges exactly when
$J\to\infty$ and $J/T\to0$. For any sequence, $J\le J_0$ implies
{$W\ge T\ge JT/J_0$, and $J\ge aT$ implies
$W\ge J(J+1)/2\ge aJT/2$.} Thus every
sequence retains the main frontier in either regime. Attaining
$O(T^{-2/d})$ is possible exactly when $J=\Omega(T)$.}

\paragraph{{Harmonic remaining-call counts.}}
\label{par:paper-harmonic-sequence}
\begingroup\par
At the frontier, \eqref{eq:app-allocation-comparison} gives $H\asymp W\asymp JT$,
so a single window suffices. Away from the frontier, how much can it lose?
Since $H\ge T$ and $R_b\le\min\{T,H/b\}$, monotonicity of the integrand gives
\begin{equation}
 H\le W\le T+\int_1^J\min\{T,H/x\}\,dx
       =H[1+\log(JT/H)].
 \label{eq:app-schedule-log-gap}
\end{equation}
The single-window guarantee $O_d(H^{-1/d})$ thus differs from the matching
$W^{-1/d}$ scale by at most a factor of order $[1+\log(JT/H)]^{1/d}$.
The following sequence realizes a logarithmic separation between $W$ and $H$.

Fix $J>1$ and $T\ge2J^2$, and set
$\tau_j=T-\lfloor T/j\rfloor+1$. These visits are distinct because
$T/j-T/(j+1)>1$ for $j<J$. Fill every other call with $G_1$.
Then $R_j=\lfloor T/j\rfloor$, so $jR_j\le T$ with equality at $j=1$,
whereas $\sum_j R_j\asymp T\log J$. Hence $H=T$ and $W\asymp T\log J$.

\Cref{thm:paper-allocation} therefore gives the matching rate
\[
 \cE_d(\sigma)\asymp_d(T\log J)^{-1/d}.
\]
The single-window construction of Appendix~\ref{app:paper-sequence-upper}
gives only an upper bound of order $T^{-1/d}$. Its selected codes wait
until the common decoding window begins. The multiple windows in
Appendix~\ref{app:paper-multi-window} use earlier calls as well, improving
this guarantee by a factor of order $(\log J)^{1/d}$.
\par\endgroup

\paragraph{{Viewing a cycle as one larger block.}}
Grouping one cycle into $\mathcal B=G_J\circ\cdots\circ G_1$ gives
$\mathcal B^r$, but this larger block stores and evaluates all constituents.
If each has parameter count $q$, depth $h$, and work $u$, the concatenated
graph has $O(Jq)$ parameters, $O(Jh)$ depth, and $O(Ju)$ work per cycle.
Its $r$ repetitions remain $T=Jr$ constituent calls. It is not one module
of size bounded independently of $J$.

\subsection{Consequences for contiguous-stage allocations}
\label{app:paper-contiguous-allocations}
For an allocation vector $r=(r_1,\ldots,r_J)$ of positive integers with
sum $T$, set
\[
 \sigma=\bigl(\underbrace{1,\ldots,1}_{r_1\text{ calls}},\ldots,
              \underbrace{J,\ldots,J}_{r_J\text{ calls}}\bigr),
\]
and write $\cE_d(r)=\cE_d(\sigma)$.
{Thus $\cE_d(r)$ fixes a contiguous allocation with exactly $T$ calls;
$\cE_d(J,T)$ in \eqref{eq:paper-minimax} also minimizes over stage lengths
with at most $T$ calls.}
Since $\tau_j=1+\sum_{i<j}r_i$, we have exactly
\[
 R_j=\sum_{i=j}^Jr_i,\qquad H(r)=\max_j jR_j,\qquad
 W(r)=\sum_j j r_j.
\]
All results below follow from the fixed-sequence theorem. {We quantify concentration at one stage and then the robustness of uniform repetition.}

\subsubsection{Concentrating the additional calls at one stage}

Now let $r_j=1+(T-J)\mathbf1[j=k]$ and put $E=T-J$. Then
\[
 R_b=J-b+1+E\mathbf1[b\le k],\qquad
 W=\frac{J(J+1)}2+kE.
\]
{Writing $S=J^2+kT$, the formula for $W$ gives
$W\le S$, $W\ge J^2/2$, and
$kT=k(T-J)+kJ\le2W$, since $k\le J$.
Thus $S/4\le W\le S$, and \cref{thm:paper-allocation} gives}
\begin{equation}
 \cE_d(r)\asymp_d(J^2+kT)^{-1/d}.
 \label{eq:paper-concentrated}
\end{equation}
{Placing the extra calls at a stage $k\ge aJ$ for fixed $a>0$
therefore retains the $(JT)^{-1/d}$ frontier. When $J=o(T)$, this condition
is also necessary up to constants: $J^2=o(JT)$, so $kT$ must be of order
$JT$. For every $k$, a single window suffices for the rate in
\eqref{eq:paper-concentrated}. Indeed, the mandatory calls give $H\ge J^2/4$,
and $b=\lceil k/2\rceil$ gives $bR_b=b(T-b+1)\ge kT/4$.
Hence $H\asymp W\asymp J^2+kT$.}

If $J\asymp T^\eta$ and $k\asymp T^\beta$, with
$0\le\beta\le\eta<1$, the polynomial error exponent is
$\max\{2\eta,1+\beta\}/d$, with matching bounds up to constants.
For $0<\eta<1$ and $\beta<\eta$,
the exponent is smaller than $(1+\eta)/d$ by
$\min\{1-\eta,\eta-\beta\}/d$.  The two contributions cross at
$k$ of order $J^2/T$ when this falls within the integer range.

\subsubsection{Uniform repetition and redistribution of calls}
For example, allocations with $r_1\le\cdots\le r_J$ have $R_k\ge T/2$ at
$k=\lfloor J/2\rfloor+1$, so $H\ge JT/4$.  More generally, if
$r_j\le KT/J$ for fixed $K\ge1$, take $k=\lfloor J/(2K)\rfloor+1$.
At most $T/2$ calls precede this stage, and $H\ge JT/(4K)$.
The next result gives a sharper bound for a specific integer rounding of
uniform allocation and shows that its approximation order survives large
changes in the calls per stage.

\begin{proposition}[Uniform allocation and redistribution of calls]
\label[proposition]{prop:paper-uniform-robustness}
Define the positive integer allocation
\begin{equation}
 r_j^{\mathrm{unif}}=\left\lfloor\frac{jT}{J}\right\rfloor
                  -\left\lfloor\frac{(j-1)T}{J}\right\rfloor.
 \label{eq:paper-uniform-profile}
\end{equation}
Then
\[
 H(r^{\mathrm{unif}})\ge\frac{JT}{4}
                  \ge\frac14\max_r H(r).
\]
More generally, for a positive integer allocation $r$ with the same total,
let
\begin{equation}
 \Delta(r)=\frac12\sum_{j=1}^J|r_j-r_j^{\mathrm{unif}}|.
 \label{eq:paper-allocation-perturbation}
\end{equation}
If $\Delta(r)\le\delta T$ with $0\le\delta<1$, then
\[
 H(r)\ge\frac{(1-\delta)^2}{4}JT,
 \qquad \cE_d(r)\asymp_{d,\delta}(JT)^{-1/d}.
\]
More precisely, for every $0\le\delta\le1$,
\begin{equation}
 \max_{\substack{r\in\mathbb N^J,\ \sum_jr_j=T\\
                         \Delta(r)\le\delta T}}\cE_d(r)
 \asymp_d\bigl[T+J^2+(1-\delta)^2JT\bigr]^{-1/d}.
 \label{eq:paper-redistribution-rate}
\end{equation}
Here $\mathbb N=\{1,2,\ldots\}$, and the constants are independent of
$\delta,J,T$. Each error $\cE_d(r)$ allows its own admissible design.
\end{proposition}
\begin{proof}
Put $\varepsilon=1-\delta$ and $S=T+J^2+\varepsilon^2JT$.
We first bound $H$ for every allocation with $\Delta(r)\le\delta T$.
Equal totals imply that $\Delta=\Delta(r)$ is both the sum of the positive
differences and the absolute sum of the negative differences. Thus it counts
the calls moved, and every suffix loses at most $\Delta$ calls.
If $\varepsilon>0$, take $b=\lceil\varepsilon J/2\rceil\in\{1,\ldots,J\}$.
{Since $b-1<\varepsilon J/2$ and $\Delta\le(1-\varepsilon)T$,
the telescoping definition of the uniform allocation gives}
\[
 R_b\ge T-\left\lfloor\frac{(b-1)T}{J}\right\rfloor-\Delta
      \ge\frac{\varepsilon}{2}T.
\]
Together with $b\ge\varepsilon J/2$, this gives
$H\ge\varepsilon^2JT/4$, which also holds at $\varepsilon=0$.
Every positive allocation also has $H\ge T$ and $H\ge J^2/4$ by
\eqref{eq:paper-allocation-baseline}. Combining the three inequalities
gives {$S\le9H\le9W$}, so \cref{thm:paper-allocation} proves the upper bound in
\eqref{eq:paper-redistribution-rate}, uniformly over $0\le\delta\le1$.

For a matching lower bound, write $u_j=r_j^{\mathrm{unif}}$, set
$K=\max\{1,\lceil\varepsilon J\rceil\}$, and move all calls beyond
the mandatory first call at stages $j>K$ to stage one:
\[
 L=\sum_{j>K}(u_j-1),\qquad
 r_1=u_1+L,\quad r_j=u_j\ (2\le j\le K),\quad r_j=1\ (j>K).
\]
Since $u_j-1\le T/J$ and $J-K\le\delta J$, this allocation has
$\Delta(r)=L\le\delta T$. Moreover,
\[
 W(r)=\frac{J(J+1)}2+\sum_{j\le K}j(u_j-1)+L
 \le J^2+\frac TJ K^2+T
 \le J^2+2\varepsilon^2JT+3T\le3S.
\]
Here $K\le\varepsilon J+1$ and $J\ge1$. The lower bound in
\cref{thm:paper-allocation} applied to this allocation completes
\eqref{eq:paper-redistribution-rate}.

Taking $\delta=0$ in this bound on $H$ gives
$H(r^{\mathrm{unif}})\ge JT/4$; $H\le JT$ gives the comparison with
$\max_r H(r)$. For any fixed $\delta<1$, the same bound and $W\le JT$
give the claimed rate for every admissible allocation by \cref{thm:paper-allocation}.
\end{proof}

Thus uniform allocation attains the best possible order without optimizing
individual call counts. Maximizing $H$ instead can improve the factor
$H^{-1/d}$ in this construction guarantee by at most $4^{1/d}$. This is a
comparison of guaranteed upper bounds, not an exact ratio of minimax errors.
The matching redistribution bound also quantifies the deterioration when
the movable fraction tends to one. It reaches the first-stage concentration
scale once $(1-\delta)^2JT$ is no larger than $T+J^2$.

Moving $\Delta\le r_i-1$ calls from stage $i$ to stage $k>i$
increases $R_b$ by $\Delta$ exactly for $i<b\le k$.
It increases $W$ by $(k-i)\Delta$ and weakly increases $H$.
A strict improvement in $H$ requires one of the changed products to exceed
the previous maximum.  These facts about the bounds do not prove monotonicity
of the minimax error or of training performance.

\subsection{{Matching bounds from multiple decoding windows}}
\label{app:paper-multi-window}
\begingroup\par
In Appendix~\ref{app:paper-sequence-upper}, decoding begins only after the
last selected code has been loaded. Codes loaded earlier may therefore wait
while other modules are reached. We use this waiting time by grouping
modules with comparable remaining call counts and assigning each group its
own decoding window. Each input needs only one block code per shifted grid,
so modules within a group can share that window. Earlier groups receive
longer windows and cover larger blocks at the same fine-grid resolution.
\Cref{fig:paper-decoding-windows} compares the two arrangements; each window
reuses the value recovery and fine-cell traversal illustrated in
\cref{fig:paper-spatial-construction}. The new construction changes how
spatial blocks are assigned to modules and when their codes are decoded;
the underlying spatial decoding primitives remain the same.

\begin{figure}[!ht]
\centering
\vspace{1.4pt}
\includegraphics[width=\linewidth]{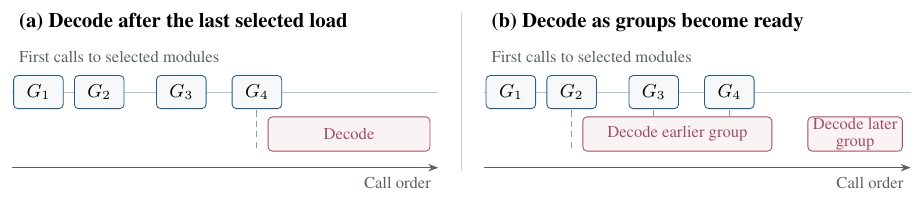}
\caption{{Loading and decoding for the same order of first visits.
Panel (a) follows the timing in \cref{fig:paper-spatial-construction}.
Panel (b) starts decoding the earlier group's codes while later modules
are still being reached. Positions and durations are schematic.}}
\label{fig:paper-decoding-windows}
\vspace{-1.4pt}
\end{figure}

\begin{lemma}[Multiple decoding windows]
\label[lemma]{lem:paper-multi-window-upper}
Fix a sequence $\sigma$ independently of the input and target, visiting all
$J$ modules in $T$ calls. Under exact evaluation, every
$f\in\cF_d^{\mathrm{Lip}}$ admits an approximation with uniform error at
most $C_d W(\sigma)^{-1/d}$. The architecture and all scheduling coefficients
are fixed across the target class. The construction fits the state, width
and depth bounds in \eqref{eq:paper-clocked-log-dimensions}, with the same
orders of dense module and end-map costs in
\eqref{eq:paper-clocked-log-cost}. The constant $C_d$ is independent of
$J,T,\sigma$ and $f$.
\end{lemma}
\begin{proof}
We use the digit reader and reflected traversal of Appendix~\ref{app:decoder-machine}
within each block and the majority argument of \cref{lem:paper-shifted-grids}
across shifted grids. It remains to assign blocks to windows and realize
their updates within the prescribed calls and module size.

\smallskip
\noindent\textbf{1. Allocate decoding windows.}
Write $R_j=T-\tau_j+1$, so $W=\sum_j R_j$. Put $Q=2d+1$ and take $K$ to
be the least power of two at least $4Q$. Group modules by the window scale
$D_j=2^{\lfloor\log_2 R_j\rfloor}$. Modules in a group of scale $D$
have between $D$ and $2D-1$ calls remaining at their first visits.
For $D\ge K$ they share a window of $Q$ slots of $D/K$ calls, one per shifted copy. Its
first call has $D-1$ calls remaining, after all modules assigned to it
have been reached. Its last has $D-QD/K\ge 3D/4$ calls remaining, counting
itself. The next dyadic window starts below $D/2$, so they are disjoint.

Reserve $L_*=1+(d+2)\lceil\log_2(2W+2)\rceil$ calls per slot for setup and
reading the block header. Let $\mathcal I=\{j:D_j\ge 2KL_*\}$. For each
$j\in\mathcal I$, let $F_j$ be the largest power of $2^d$ at most $D_j/(2K)$.
The remaining modules have distinct $R_j<4KL_*$ and contribute at most
$(4KL_*)^2$ to $W$. For fixed $d$ and sufficiently large $W$, this leaves
$\sum_{j\in\mathcal I}R_j\ge W/2$. Choose $M^d$ as the largest power of
$2^d$ at most $\sum_{j\in\mathcal I}F_j$. Since $R_j/(4K2^d)\le F_j\le R_j$
for $j\in\mathcal I$, we obtain $M^d\asymp_d W$ and $M^d\le W$.
For bounded $W$, including the case $M<2$, the zero output gives error at most one.

\smallskip
\noindent\textbf{2. Tile the common fine grid.}
Since each $F_j$ is a power of $2^d$, the choice of $M^d$ gives
$F_j\le M^d$ for every $j\in\mathcal I$. Order the unit cells of
$[0,M]^d$ by interleaving the
binary digits of their coordinates. For $F$ a power of $2^d$, an interval
of $F$ indices starting at a multiple of $F$ forms an aligned cube.
Take the eligible cubes in decreasing order of volume, starting each at
the first unused index. Both $M^d$ and the volume already placed are
multiples of the next cube volume, so it fits whenever space remains.
Since the eligible cubes have total volume at least $M^d$, this fills
the grid. The modules used form a subset $\mathcal U\subseteq\mathcal I$
with $\sum_{j\in\mathcal U}F_j=M^d$. Each stores its cube origin $o_j$,
side $m_j$, window scale $D_j$ and code $p_j$.

\smallskip
\noindent\textbf{3. Encode the cell values and bound the uniform error.}
Let $g(v)=f(\operatorname{clip}_{[0,1]^d}(3v/M-\boldsymbol 1))/3$ and
quantize it as $\lfloor Mg\rfloor$ at the cell centers. The function $g$
is $1/M$-Lipschitz, so along the reflected snake of
Appendix~\ref{app:decoder-machine}, successive quantized values differ
by $-1$, $0$, or $1$. In each base-four code, the header records the
origin, side minus one and initial quantized value plus $M$ in $d+2$
binary fields of $B=\lceil\log_2(2M+1)\rceil$ digits. The remaining digits
record the $F_j-1$ increments shifted by one. With $L=(d+2)B$, setup,
the header and the traversal take $1+L+F_j\le L_*+D_j/(2K)\le D_j/K$ calls.

In unit-cell coordinates $X=M(x+\boldsymbol 1)/3$, the shifts from
\cref{lem:paper-shifted-grids} become $\widehat\delta_k=M\delta_k=(k-d)/Q$
for $0\le k<Q$. The shifted inputs $X+\widehat\delta_k\boldsymbol1$ lie inside the grid. The
coordinate residues modulo one are spaced by $1/Q$. At most one copy
per coordinate comes within $\eta=1/(4Q)$ of a grid face, so at least
$d+1$ copies are good at every $x$.

For a good copy $k$, let $\bar X_k$ be the center of the cell containing
$X+\widehat\delta_k\boldsymbol 1$. The shift and half a cell contribute at most
$|\widehat\delta_k|+1/2\le1$ per coordinate. If this copy returns the stored
integer $y_k=M+\lfloor Mg(\bar X_k)\rfloor$, its rescaled output differs
from $3g(\bar X_k)$ by at most $3/M$. Since $f(x)=3g(X)$ and $g$ is
$1/M$-Lipschitz,
\[
 \bigl|3(y_k/M-1)-f(x)\bigr|
 \le \frac3M\bigl(1+\|\bar X_k-X\|_2\bigr)
 \le \frac{3(1+\sqrt d)}{M}.
\]
The good copies form a strict majority, so recovering their values gives
the same bound for the median of the rescaled outputs at every input.
Since $M^d\asymp_d W$ by Step~1, this gives uniform error $O_d(W^{-1/d})$.

\smallskip
\noindent\textbf{4. Decode the shifted copies with shared working registers.}
Each copy has its own pending word $w_k$, window scale $b_k$ and output
$y_k$, all initially zero. A slot resets the shared decoding registers
and writes only to the output of the copy selected by the clock.

All updates read the old state. With $\rho$ denoting ReLU, use
$C(v)=\rho(v)-\rho(v-1)$ and $E(v)=\rho(v+1)-2\rho(v)+\rho(v-1)$ to test
$v\ge1$ and $v=0$ on integers. Set $P_b(v)=\rho(v+K_0(b-1))$ and
$G_b(v)=P_b(v)-P_b(-v)$. Choose $K_0$ independently of the target to
bound all gate arguments in absolute value, including $v+\gamma$,
$4z-\gamma$ and $q-y_k$. Such a choice exists by continuity on the
clipped state box and the code interval $[0,2/3]$. For binary $b$,
$G_b(v)=bv$ and, for $v\ge0$,
$P_b(v)=bv$.

\emph{Clock.}
Initialize $(r,D,k_0,a)=(T,2^{\lfloor\log_2 T\rfloor},0,0)$, where
$r$ counts remaining calls and $(k_0,a)$ are the slot and its offset.
Set
\begin{align*}
 u&=\rho\bigl(C(2r-D)+C(D-r)+C(D-K+1)+C(Q-k_0)-3\bigr),\\
 e&=E(2r-D),\qquad
 s=\rho\bigl(u+\rho(1-a)-1\bigr),\qquad
 f_*=\rho\bigl(u+E(a+1-D/K)-1\bigr),\\
 r^+&=r-1,\qquad D^+=D-P_e(D/2),\\
 k_0^+&=P_{1-e}(k_0)+f_*,\qquad a^+=P_{1-e-f_*}(a)+u-f_* .
\end{align*}
The active flag $u$ starts the slots at $r=D-1$ for $D\ge K$.
Within a slot, $s$ marks setup at $a=0$ and $f_*$ ends it at $a=D/K-1$.
During slot $k_0$ the clock satisfies
\[
 r=D-1-k_0D/K-a,\qquad 0\le a<D/K.
\]
At $f_*=1$ the clock advances $k_0$ and resets $a$, giving $D/K$ calls
per slot. Once $k_0=Q$, both counters wait until
$r=D/2$, when $e$ halves $D$ and resets them. The slots finish before this
switch, so $e$ and $f_*$ never coincide. The clock reads no data registers.

\emph{Loading.}
Keep $X$ fixed. On a call to a module $j$ with a cube, put
$L_c=\min_i(X_i-o_{j,i})$ and $U_c=\min_i(o_{j,i}+m_j-X_i)$, and set
\begin{align*}
 \theta_k&=C\bigl(\min\{L_c+\widehat\delta_k,U_c-\widehat\delta_k\}/\eta\bigr),&
 w_k^+&=\max\{w_k,\theta_kp_j\},&
 b_k^+&=\max\{b_k,\theta_kD_j\}.
\end{align*}
Modules without a cube have zero loading candidates. For a good copy $k$,
only its containing cube has a nonzero selector, and that selector equals
one. Thus $(w_k,b_k)=(p_j,D_j)$ from the first visit to its module onward.
Loading uses the fixed input coordinates and is independent of the active slot.

\emph{Slot update.}
The slots reuse a word $z$, the origin $o$, side minus one $m$, shifted
value $q$, and cell offsets and directions $(c_i,v_i)$. Initialize these
to zero except $v_i=1$. Let $I_k=E(k_0-k)$, $B_k=E(b_k-D)$,
$S_k=\rho(s+I_k+B_k-2)$ and $\gamma=\operatorname{dig}_4(z)$, using
\eqref{eq:safe-base-four-shift}. The update
\[
 z^+=P_{1-s}(4z-\gamma)+\sum_k P_{S_k}(w_k)
\]
selects the matching word at setup and shifts it otherwise. For the $i$th
header field, set $\chi_i=C(a-(i-1)B)-C(a-iB)$. Its register $v$
(an origin coordinate, $m$ or $q$) updates to
$P_{1-s}(v)+P_{\chi_i}(v+\gamma)$. This resets it at setup and implements
$2v+\gamma$ while the field is read.

For the traversal, put $\varphi=C(a-L)$ and let $v_i=1$ denote forward
motion. Test which axes are blocked and form their prefix tests:
\begin{align*}
 \beta_i&=\rho\bigl(\rho(1-c_i)-v_i\bigr)
           +\rho\bigl(E(c_i-m)+v_i-1\bigr),\\
 \kappa_0&=1,\qquad
 \kappa_i=\rho\Bigl(\sum_{h=1}^{i}\beta_h-i+1\Bigr),\qquad
 A_i=\kappa_{i-1}-\kappa_i,\quad L_i=\kappa_i-\kappa_d.
\end{align*}
Even in a transition strip the two terms of $\beta_i$ are bounded by
$1-v_i$ and $v_i$, respectively. Hence $0\le\beta_i\le1$ and
$1=\kappa_0\ge\kappa_1\ge\cdots\ge\kappa_d\ge0$ throughout the clipped state box.
On a valid traversal the first unblocked axis moves and the faster axes reverse, as in
Appendix~\ref{app:decoder-machine}. The update resets the cell and
directions at setup and leaves both fixed at the terminal cell:
\begin{align*}
 c_i^+&=P_{1-s}(c_i)
       +G_\varphi\bigl(\rho(A_i+v_i-1)-\rho(A_i-v_i)\bigr),\\
 v_i^+&=P_{1-s}(v_i)+s+G_\varphi\bigl(L_i-2\rho(L_i+v_i-1)\bigr).
\end{align*}
Add $G_{\rho(\varphi-\kappa_d)}(\gamma-1)$ to the header update for $q$,
so each move applies its increment. To read the current cell, use
$L_f=\min_i(X_i-o_i-c_i)$, $U_f=\min_i(o_i+c_i+1-X_i)$ and
$\theta_f=C(\min\{L_f+\widehat\delta_{k_0},U_f-\widehat\delta_{k_0}\}/\eta)$, with
$\widehat\delta_{k_0}=(k_0-d)/Q$. Then
\[
 A_k^{\mathrm{out}}=\rho(\varphi+I_k+B_k-2),\qquad
 y_k^+=y_k+G_{\min\{\theta_f,A_k^{\mathrm{out}}\}}(q-y_k).
\]
\emph{Timing and isolation.} For a good copy $k$, let $j$ index its
containing cube. By Step~1, the first visit to module $j$ precedes window
$D_j$, so $w_k=p_j$ when the slot for $k$ begins. At $a=0$ we have $s=1$
and $\chi_i=\varphi=0$. The update loads $w_k$ into $z$, clears the
header registers and cell offsets, and resets every direction to one.
These values are independent of the preceding slot, even if its copy lay
in a transition strip.

The header is read at $a=1,\ldots,L$. At $a=L+1,\ldots,L+F_j$, each call
reads the current cell and value before moving and applying the next
increment. At the terminal cell $\kappa_d=1$, so the cell and value stay
fixed on any spare calls. The slot thus needs $1+L+F_j$ calls, and its
fine selector writes the value of the containing cell to $y_k$.
In another copy's slot $I_k=0$, and in a different window $B_k=0$ for
this good copy. Either condition forces $A_k^{\mathrm{out}}=0$, since
the other flags lie in $[0,1]$. The decoded value therefore remains in
$y_k$ for the median in Step~3.

\medskip\noindent\textbf{5. State and module size.}
Use intervals $[0,M]$ for $X,o_i,c_i,m$, $[0,2M]$ for $q,y_k$,
$[0,2/3]$ for the words, $[0,1]$ for the directions, $[0,T]$ for
$b_k,r,D,a$, and $[0,Q]$ for $k_0$. Affine normalization and clipping
as in \cref{sec:paper-log-update} bound the state and preserve the
clock and all good-copy updates. There are $10d+10$ coordinates: $d$ fixed input coordinates,
$3Q$ pending-word, window-marker and output coordinates, four clock
coordinates, and $3d+3$ working coordinates. The working coordinates
are shared across slots, rather than duplicated for the $Q$ shifted grids.
For each update before clipping, the table gives the number of ReLU nodes
and the last hidden layer it uses, with $\ell=\lceil\log_2 d\rceil$.
A two-term minimum or maximum uses one node, and $C,E,P,G$ use two,
three, one and two, respectively.
\begin{center}
\begin{tabular}{@{}lcc@{}}
\toprule
Update & ReLU nodes & Last hidden layer \\
\midrule
Four balanced coordinate minima & $4(d-1)$ & $\ell$ \\
Pending words and window markers & $(1+2+2)Q$ & $\ell+3$ \\
Slot tests, setup flags and word selection & $(3+3+1+1)Q$ & $5$ \\
Fine selector and output writes & $3+(1+1+2)Q$ & $\ell+4$ \\
Clock, digit reader and word shift & $21+(4+1)$ & $4$ \\
Header, traversal, phase and value updates & $6(d+2)+16d+5$ & $5$ \\
\bottomrule
\end{tabular}
\end{center}

The clock uses $8+3+1+3+3+3=21$ nodes. In the final row, each header field uses four nodes for
$\chi_i$ and two for its update. Each traversal axis uses $6+1+5+4$ for
the blocked test, prefix test, position update and direction update.
The remaining five implement the phase test, increment flag and signed
value gate. With $Q=2d+1$, these updates use $60d+59$ nodes before clipping.

\emph{Layer dependencies.} The clock flag $u$ is available at layer $2$, $s$ at layer $3$,
$S_k$ at layer $4$, and word selection at layer $5$. The traversal
successively computes $\beta_i$, $\kappa_i$, motion candidates and signed
gates at layers $2,3,4,5$. The fine-selector path uses the coordinate
minima through layer $\ell$, a two-term minimum at $\ell+1$, the nodes
for $C$ at $\ell+2$, the output minimum at $\ell+3$, and the signed gates
at $\ell+4$. The update before clipping therefore has depth $\max\{5,\ell+4\}$.

\emph{Width, clipping and padding.} To obtain an ordinary layered ReLU network, carry the nonnegative
normalized inputs and all previously computed ReLU outputs through each
layer, as in Appendix~\ref{app:paper-log-depth}. Signed intermediate
minima are affine combinations of these values and need no separate
signed registers. The state and the $60d+59$ node outputs fit in
$70d+69$ channels.
Clipping uses two nodes per coordinate and gives hidden depth at most
$\max\{6,5+\ell\}$. With the state padded to $13d+11$ coordinates,
the inputs and these outputs fit in $73d+70\le108d+45$ channels for $d\ge1$.
The clipping layer uses $2(13d+11)$ nodes, or $3(13d+11)$ channels
if inputs are also carried; both fit the same width. Good-copy decoded
values, coordinates and directions already lie in the stated intervals,
and the clock is exact, so clipping leaves all correct updates unchanged.
The depth is at most $9+\ell$, so identity layers pad the realization
to the architecture in \eqref{eq:paper-clocked-log-dimensions}.

The affine initializer and the median readout $3(\operatorname{med}_k
y_k/M-1)$ fit the end maps of Appendix~\ref{app:paper-log-depth}.
Only the code coefficients depend on the target. The block geometry,
window assignment and clock depend on the prescribed sequence and budgets.
Thus this is one admissible design for the entire target class, completing
the upper-bound proof.
\end{proof}

\begin{corollary}[Matching error for a prescribed sequence]
\label[corollary]{cor:paper-multi-window-matching}
Under exact evaluation and the local size bounds of
\cref{thm:paper-allocation}, every prescribed call sequence satisfies
$\cE_d(\sigma)\asymp_d W(\sigma)^{-1/d}$.
\end{corollary}
\begin{proof}
\Cref{lem:paper-multi-window-upper} supplies the upper bound. The capacity
lower bound in Appendix~\ref{app:paper-sequence-capacity} applies to the
same admissible class and gives the reverse inequality, completing the proof of
\cref{thm:paper-allocation}.
\end{proof}
\par\endgroup

\Needspace{8\baselineskip}
\section{{Finite descriptions and rounded execution}}
\label{app:paper-descriptions}
The total-budget result formalizes the information bottleneck discussed in
\cref{sec:paper-discussion}.
{We first distinguish the information needed to select a weight
assignment from the bits needed to store its coefficient arrays. We then
impose separate description budgets on the components and examine how
unequal module budgets interact with first-visit times. These results
assume exact evaluation. Finally, Appendix~\ref{app:paper-rounded-execution}
gives sufficient arithmetic precision under rounding for both the budget frontier and the fixed-sequence rates, including
the multi-window construction of Appendix~\ref{app:paper-multi-window}.}
\subsection{A total description budget}
\label{app:paper-total-descriptions}
\label{sec:paper-information}
A small number of real-valued parameters can contain a long code. The
{parameter--computation frontier} therefore leaves a further question: how much
target information is needed to benefit from additional calls? Combining
the main theorem with classical encoding entropy gives a direct answer
\citep{yarotsky2020phase,guhring2021encodable}.

Suppose $I$ bits specify the complete target-dependent parameter assignment,
including the module, input/output and initialization values. For a fixed
network design this permits at most $2^I$ assignments. A fixed map $\Gamma$
selects the assignment from its bit string; its description and offline
computation are unrestricted, and the selected parameters are evaluated
exactly. A target-independent copying or padding rule can be incorporated
into $\Gamma$ without increasing $I$, even though each copied module still
stores its own parameters. Write $\cE_d^{\rm FI}(I,J,T)$ for the resulting
minimax uniform error, with the graph and schedule chosen before the target; FI denotes
finite information.

\begin{corollary}[Total description budget]
\label[corollary]{prop:paper-global}
Under the same module-size bounds, for all integers $I\ge1$ and $1\le J\le T$,
\begin{equation}
 \cE_d^{\rm FI}(I,J,T)\asymp_d
 [1+\min\{I,JT\}]^{-1/d}.
 \label{eq:paper-global}
\end{equation}
\end{corollary}

\begin{proof}
Choose at most $2^I$ Lipschitz representatives so that every target lies within
$C_d(1+I)^{-1/d}$ of one of them in the uniform norm \citep[Section~7]{yarotsky2020phase}.
Apply \cref{thm:paper-main} to these representatives using one fixed graph
and schedule, and let $\Gamma$ return the parameters for the selected
representative.
The triangle inequality gives
\[
 \text{error}\le C_d(1+I)^{-1/d}+C_d(JT)^{-1/d}
 \le C'_d[1+\min\{I,JT\}]^{-1/d}.
\]
For the lower bound, the at most $2^I$ assignments give a finite function
class $\mathcal H$ with $|\mathcal H|\le2^I$. Its sign VC dimension is at
most $I$, since shattering $N$ points requires $2^N$ distinct functions.
\Cref{lem:paper-capacity-error} therefore gives error at least
$\tfrac18(1+I)^{-1/d}$. Combining this with the computation lower bound
in \cref{thm:paper-main} proves the result, including small budgets.
\end{proof}

\begin{figure}[htbp]
\centering
\includegraphics[width=.72\linewidth]{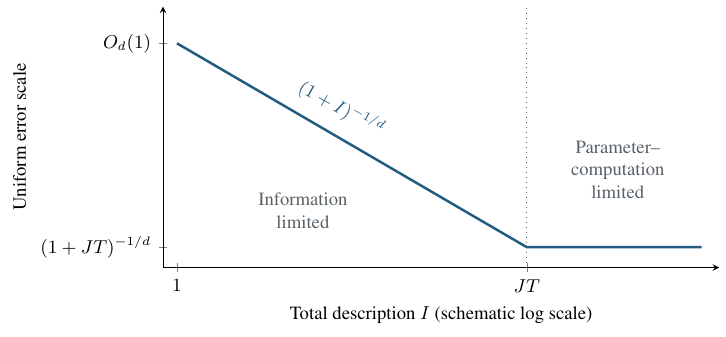}
\vspace{-4mm}
\caption{Description length limits the benefit of computation. At fixed $J,T$,
the error scale decreases as $(1+I)^{-1/d}$ until the description budget reaches
order $JT$, then stays at order $(1+JT)^{-1/d}$. The plot shows the two regimes
of \cref{prop:paper-global} on symbolic logarithmic axes, with unspecified
multiplicative constants.}
\label{fig:paper-information}
\end{figure}

When $I\ll JT$, additional
calls cannot improve the best approximation order without more target
information. When $JT\ll I$, {the module and call budgets limit approximation}.
{Figure~\ref{fig:paper-information} illustrates these two regimes.}

This has a direct implication for parameter compression. If each of the
$P$ stored parameters is specified by at most $b$ bits, the target description
uses at most $bP$ bits. Applying the same code-length argument
\citep[Definition~3.1 and Observation~3.2]{guhring2021encodable} gives
\begin{equation}
 \text{worst-case uniform error}\ \ge c_d(1+bP)^{-1/d}.
 \label{eq:paper-bit-lower}
\end{equation}
{To attain error $O_d((JT)^{-1/d})$, this inequality requires
$bP\gtrsim_d JT$. Since the local size bounds give $P=O_d(J)$, a
uniform per-parameter description limit must satisfy $b\gtrsim_d T$.
This is a necessary bound on the allowed description length, not a claim
that every weight carries that many bits. At $J\asymp T$ and $P\asymp_d J$,
it recovers the requirement $b\gtrsim_d P$ for error $O_d(P^{-2/d})$.
}

{The $I$ bits select an assignment through $\Gamma$. We next ask
how many bits it takes to store the selected coefficients themselves.}

\subsubsection{{A budget on stored coefficient bits}}
\label{sec:paper-dense-storage}
\begingroup\par
In \cref{prop:paper-global}, an $I$-bit index selects the target-dependent
weights through a rule fixed across the function class. The index can be short
even when the selected weights require many bits to store. Let $S$ bound
the combined length of the coefficient arrays of all $J$ modules and both
end maps in the encoding of \cref{sec:paper-coefficient-bits}.
This includes zeros, biases, fixed coefficients and separately stored
copies. The graph and call schedule are fixed across targets, and the
stored coefficients are evaluated exactly. Write
$\cE_d^{\mathrm{dense}}(S,J,T)$ for the resulting minimax error, with
the same design and fitting order as in \eqref{eq:paper-minimax}.

\begin{proposition}[Total coefficient storage]
\label[proposition]{prop:paper-dense-storage}
There is a constant $C_d$ such that, for $1\le J\le T$ and integer
$S\ge C_dJ$,
\[
 \cE_d^{\mathrm{dense}}(S,J,T)\asymp_d
 [1+\min\{S,JT\}]^{-1/d}.
\]
\end{proposition}

\begin{proof}
\emph{Lower bound.}
For a fixed design, fewer than $2^{S+1}$ strings of length at most $S$
give sign VC dimension at most $S$. By \cref{lem:paper-capacity-error},
this gives a lower bound of order $(1+S)^{-1/d}$. The exact class is also
subject to the computation lower bound in \cref{thm:paper-main}.
Taking the larger lower bound proves the claimed order from below.

\emph{Upper bound.}
We choose a smaller construction whose storage fits the budget, then
append identity modules if needed. Let $A_d\ge1$ bound the storage of the
$(j,t)$ construction by $A_djt$ using \cref{prop:paper-coefficient-bits},
and let $D_d\ge1$ bound the storage of a single identity module of the
same topology on the normalized cube. Such a module uses only fixed
$0,1$ entries. Assume $S\ge2\max\{A_d,D_d\}J$ and set
\[
 s=\left\lfloor\min\{JT,S/(2A_d)\}\right\rfloor
   \asymp_d \min\{JT,S\}.
\]
\Needspace{7\baselineskip}
If $s\le J^2$, take $j=t=\lfloor\sqrt{s}\rfloor$ and append $J-j$
single-call identity modules before readout. There are exactly $J\le T$
calls.

If $s>J^2$, use all $J$ modules by taking $j=J$ and $t=\lfloor s/J\rfloor$.
Then $J\le t\le T$, and the construction uses at most $t$ calls.

Both choices give $jt\asymp s$. The construction takes at most $A_djt\le S/2$
bits and the identities take at most $D_d(J-j)\le S/2$ bits. Its error is
$O_d((jt)^{-1/d})$, proving the upper bound.
\end{proof}

At a fixed error multiplier, reaching the full frontier thus requires a
stored-bit budget of order $JT$. The construction achieves this order while
accounting for every coefficient. For a prescribed sequence, the corresponding storage scale is its access area.

\smallskip\noindent\textbf{Storage for a prescribed sequence.}
Fix $\sigma$ and write $W=W(\sigma)$. In the tiling of
Appendix~\ref{app:paper-multi-window}, the used modules $\mathcal U$
cover $\sum_{j\in\mathcal U}F_j=M^d\le W$ fine cells. Each $j\in\mathcal U$ stores
$F_j-1$ base-four increments and a header of length $L=O_d(\log(T+2))$.
Thus its code has magnitude at most $2/3$ and denominator at most
$4^{L+F_j-1}$. For the gate bound $K_0$, take the smallest power of
two at least $16(M+T+Q+1)$. The clipped header and value registers have
magnitude at most $2M$, clock candidates are bounded by $2(T+Q)$, and
the individual traversal increments have bounded magnitude.
The other target-independent constants (grid coordinates, thresholds, shifts and
normalization spans) have rational height $O_d(\log(T+2))$.
As in \cref{sec:paper-coefficient-bits}, each dense entry combines
$O_d(1)$ of these constants and code values. Including unused modules
and both end maps, the construction therefore uses at most
\[
 C_d\Bigl[\sum_{j\in\mathcal U}F_j+(J+1)\log(T+2)\Bigr]=O_d(W)\quad\text{bits}.
\]
Indeed $W\ge T$ and $W\ge J(J+1)/2$ by distinct first visits, so
$J\log(T+2)=O(J\sqrt T)=O(J^2+T)=O(W)$. The bounded-$W$
constant approximant also satisfies this estimate. Conversely, the
same counting lower bound $c_d(1+S)^{-1/d}$ used above applies with
$\sigma$ fixed. Thus, for a fixed error multiplier and growing $W$,
order $W$ bits are necessary and sufficient to attain error of order
$W^{-1/d}$ under exact evaluation. This identifies the storage needed
at the optimal fixed-sequence rate; the smaller-budget error law above
allows the call allocation to be chosen. The execution of the stored network
under rounding is treated separately in \cref{app:paper-rounded-execution}.
\par\endgroup

\FloatBarrier
\Needspace{19\baselineskip}
\subsection{Componentwise description budgets}
\label{app:paper-local-descriptions}
In the contiguous-stage model, give each stored module, the input map
(including initialization), and the
output map its own codebook of at most $2^\ell$ entries. Each entry specifies
the component's entire parameter vector. The codebooks are fixed for each
budget before the target is known. Only the indices may depend on the
target, at a cost of at most $\ell$ bits per component. Storage of the
fixed codebooks is outside this budget. Write
$\cE_d^{\rm loc}(\ell,J,T)$ for the resulting minimax uniform error under
exact evaluation.

\begin{theorem}[Description budget per component]
\label{thm:paper-local}
Under the module-size bounds of \cref{sec:paper-model}, there are constants
$a_d,c_d,C_d,T_d>0$ such that, for integers $T\ge T_d$, $1\le J\le T$
and $\ell\ge a_d\log_2(T+2)$,
\begin{equation}
 c_d[J\min\{\ell,T\}]^{-1/d}
 \le\cE_d^{\rm loc}(\ell,J,T)
 \le C_d[J\min\{\ell,T\}]^{-1/d}.
 \label{eq:paper-local}
\end{equation}
The lower bound holds for all positive integers $\ell,J,T$ with $J\le T$.
\end{theorem}

\begin{proof}
\emph{Lower bound.} The $J$ module indices and the two end-map indices
together specify the complete parameter assignment. Applying
\cref{prop:paper-global} with $I=(J+2)\ell\le3J\ell$ gives the lower
bound in \eqref{eq:paper-local} for every $\ell\ge1$.

\emph{Upper bound.} Each loading module stores one block code for each of
the $Q=2d+1$ shifted grids. We choose the grid so that each module's codes
fit in $\ell$ bits and the entire decoder fits in $T$ calls. Take
\begin{equation}
 n=\left\lfloor\min\{J,T/8\}^{1/d}\right\rfloor,\qquad
 m=4\left\lfloor\frac{[\min\{\ell,T\}/(16Q)]^{1/d}}4\right\rfloor.
 \label{eq:paper-local-allocation}
\end{equation}
Write $B=n^d$, $F=m^d$, $M=nm$ and $L=\lceil\log_3(2M+1)\rceil$.
Choose the dimension-dependent constants $a_d,T_d$ large enough that
$\min\{\ell,T\}/(16Q)\ge4^d$ throughout the stated range. Then $n\ge1$
and $m\in4\mathbb N$, so the main decoder applies directly.

Each code uses $L$ digits for the initial value and $F-1$ for the
increments, with two bits sufficient for each digit in $\{0,1,2\}$.
Since $M^d=BF\le T^2$, we have $L=O_d(\log(T+2))$. The hypothesis
$\ell\ge a_d\log_2(T+2)$ allows us to reserve $2QL\le\ell/2$ bits for
the initial values by choosing $a_d$ large enough. The choice of $m$
gives $2QF\le\ell/8$, so the full tuple fits in
$2Q(L+F-1)\le\ell$ bits.

As in the proof of \cref{lem:paper-grid-budget}, $L\le n+m\le B+F$.
The number of calls is bounded by
\[
 B+L+F\le2(B+F)\le T/4+T/(8Q)<T.
\]
The inequality $\lfloor v\rfloor\ge v/2$ for $v\ge1$ gives
\[
 BF\ge4^{-d}\min\{J,T/8\}\frac{\min\{\ell,T\}}{16Q}
       \ge\frac{J\min\{\ell,T\}}{128Q\,4^d}.
\]
At this resolution, a loading module's codebook can contain every valid
tuple. Its spatial features and counter coefficients are fixed across
targets, and the input and output maps use singleton codebooks.
\Cref{lem:paper-log-decoder} gives uniform error $O_d((BF)^{-1/d})$, so
the bound on $BF$ gives the upper rate in \eqref{eq:paper-local}.
The splitting and padding of \cref{lem:exact-stage-count} preserve this
error with exactly $J$ stages and at most $T$ calls. Each copy uses the original module's
codebook, and each identity module uses a singleton.
\end{proof}

In the matching range, once $T$ exceeds $\ell$, the error is of order
$(J\ell)^{-1/d}$. For any fixed $A>0$ and sufficiently large $T$, the
lower bound shows that attaining error at most $A(JT)^{-1/d}$ requires
$\ell\gtrsim_{d,A}T$. A cap $\ell\ge C_dT$ suffices to attain the
frontier up to constants. A code loaded in one stage can be decoded in
later stages, and their call counts can be chosen along with the codebooks.
Appendix~\ref{app:paper-unequal-descriptions} examines how the time of
first access matters when module budgets differ and the call sequence
is prescribed. Appendix~\ref{app:paper-rounded-execution} treats rounding
during evaluation.

\subsection{{Unequal description budgets and first visits}}
\label{app:paper-unequal-descriptions}
\begingroup\par
Fix a sequence $\sigma$ as in \cref{sec:paper-allocation} and write
$R_j=T-\tau_j+1$ for the calls from module $j$'s first visit onward.
Give module $j$ a codebook of at most $2^{\ell_j}$ complete coefficient
vectors, and give the input, readout and initialization a joint codebook
of at most $2^{I_0}$ entries. The design and codebooks are fixed before
the target is known. Only the indices depend on the target, and
the selected network is evaluated exactly. Let
$\cE_d^{\mathrm{cb}}(\sigma;\boldsymbol{\ell},I_0)$ be the minimax uniform
error obtained by optimizing the design and codebooks before the target,
then selecting indices for that target.

\begin{proposition}[Description budgets and first visits]
\label[proposition]{prop:paper-information-access}
For nonnegative integer budgets $\ell_j,I_0$,
\begin{equation}
 \cE_d^{\mathrm{cb}}(\sigma;\boldsymbol{\ell},I_0)
 \ge c_d\left[1+I_0+\sum_{j=1}^J\min\{\ell_j,R_j\}\right]^{-1/d}.
 \label{eq:paper-unequal-lower}
\end{equation}
When the input, readout and initialization are target-independent
($I_0=0$), for any fixed $\alpha\in(0,1]$,
\begin{equation}
 1+\sum_{j=1}^J\min\{\ell_j,R_j\}\ge\alpha JT
 \quad\Longrightarrow\quad
 \cE_d^{\mathrm{cb}}(\sigma;\boldsymbol{\ell},0)
 \le C_{d,\alpha}(JT)^{-1/d}.
 \label{eq:paper-unequal-upper}
\end{equation}
\end{proposition}

When all target information is in the modules, the full frontier is
attained exactly when $\sum_j\min\{\ell_j,R_j\}$ is of order $JT$.
Equivalently, a fixed fraction of the modules have a bit allowance
$\ell_j\ge cT$ and are first reached with $R_j\ge cT$ calls remaining,
for some budget-independent $c>0$.

\begin{proof}[Lower bound]
Fix a design and its codebooks. The minimum $\min\{\ell_j,R_j\}$
comes from combining codebook enumeration with the first-visit capacity
argument of Appendix~\ref{app:paper-sequence-capacity}. For $\ell_j\le R_j$, we count
the module's possible coefficient choices. Enumerating these choices
together with the end maps and initialization gives at most $2^{b_0}$
assignments, with $b_0=I_0+\sum_{\ell_j\le R_j}\ell_j$. For each assignment,
we allow arbitrary real coefficients in the other modules
$\mathcal V=\{j:\ell_j>R_j\}$ and bound their capacity using the calls
remaining from their first visits.
If $\mathcal V$ is empty, the threshold VC dimension is at most $b_0$.
Otherwise put $K=|\mathcal V|$ and $T'=\max_{j\in\mathcal V}R_j$.
The union of the relaxed classes, by \eqref{eq:app-conditional-growth}
in Appendix~\ref{app:paper-sequence-capacity},
has growth function bounded by
\[
 \log\Pi(n)\le b_0\log 2+C_d W_{\mathcal V}
                  +C_d K\log(n(T'+2)).
\]
If $n$ inputs are shattered, the left side equals $n\log 2$. The same
logarithm and Young inequalities used for \eqref{eq:app-allocation-growth}
then give $n\le C_d(1+b_0+W_{\mathcal V})$, since
$W_{\mathcal V}\ge T'$ and the distinct first visits give
$W_{\mathcal V}\ge K(K+1)/2$.
In either case the threshold VC dimension is at most
$C_d[1+I_0+\sum_j\min\{\ell_j,R_j\}]$. Apply the Lipschitz grid argument
in \cref{lem:paper-capacity-error} and take the infimum over designs and
codebooks to obtain \eqref{eq:paper-unequal-lower}.
\end{proof}

\begin{proof}[Upper bound]
We choose modules that can store a block's codes and are reached early
enough to decode them in a common window.

\emph{Find eligible modules.}
If $JT<2/\alpha$, the constant zero output suffices after enlarging
$C_{d,\alpha}$. Otherwise the sum in \eqref{eq:paper-unequal-upper}
is at least $\alpha JT/2$. Put $b=\alpha/4$ and let $k$ be the number
of modules with both $\ell_j\ge bT$ and $R_j\ge bT$. Each of these
modules contributes at most $T$, and every other module contributes
less than $bT$. Hence $k\ge bJ$.

\emph{Fit the grid and codes.}
Storing one digit for each of the $Q=2d+1$ shifted copies costs at most
$2Q$ bits. Thus $s=\lfloor bT/(2Q)\rfloor$ can serve as a common budget
for the digits per copy and the calls in the construction. Set
$k'=\min\{k,s\}$. If $s<8\cdot4^d$, $T$ is bounded in terms of $d,\alpha$
and zero output again suffices. Otherwise apply
\cref{lem:paper-grid-budget} with $(K,S)=(k',s)$. This gives $B$ coarse
blocks and $F$ fine cells per block with $B\le k'$, $B+L+F\le s$ and
$BF\ge k's/(64\cdot4^d)$. Since $s\ge bT/(4Q)$ and
$k'\ge bJ/(4Q)$, we have $BF\gtrsim_{d,\alpha}JT$.

\emph{Run the decoder.}
Use the first $B$ eligible modules in their first-visit order. Each
stores $Q$ codes of $L+F-1$ digits and can select them from a fixed
codebook with at most $2Q(L+F-1)\le bT$ selection bits. All other
modules use singleton codebooks. When the last selected module is first
called, at least $bT\ge s\ge 1+L+F$ calls remain, including that call.
This meets the timing condition of \cref{lem:paper-clocked-log-decoder} in
Appendix~\ref{app:paper-sequence-upper}. The selected modules load on their
first visits, and later calls complete decoding. The input and readout are
target-independent.
The grid error in \cref{lem:paper-log-decoder} is
$O_d((BF)^{-1/d})$, proving \eqref{eq:paper-unequal-upper}.
\end{proof}

\begin{corollary}[Moving the same bit budget to a later module]
\label[corollary]{cor:paper-early-late-information}
Let $\sigma$ call $G_1$ for $T-1$ calls followed by one call to $G_2$.
Set $I_0=0$ and $\ell_*=\lceil A_dT\rceil$ for sufficiently large $A_d$.
For all sufficiently large $T$,
\[
 \cE_d^{\mathrm{cb}}(\sigma;(\ell_*,0),0)\asymp_d T^{-1/d},
 \qquad
 \cE_d^{\mathrm{cb}}(\sigma;(0,\ell_*),0)\asymp_d 1.
\]
\end{corollary}
\begin{proof}
Here $R_1=T$ and $R_2=1$. Assigning $\ell_*\ge T$ bits to $G_1$ gives
$\sum_j\min\{\ell_j,R_j\}=T=JT/2$. The lower bound of
\cref{prop:paper-information-access} and its upper bound with
$\alpha=1/2$ therefore give error of order $T^{-1/d}$. Moving the same budget
to $G_2$ reduces the sum to one. The lower bound is then a positive
constant depending only on $d$, and the zero output has error at most one.
\end{proof}
\par\endgroup

\subsection{{Evaluating the constructions with rounding}}
\label{app:paper-rounded-execution}
\begingroup\par
We now quantify the precision needed to evaluate the constructions for
\cref{thm:paper-main} and the prescribed-sequence constructions of
Appendices~\ref{app:paper-sequence-upper} and~\ref{app:paper-multi-window}
with rounding. All three constructions keep their states in a normalized
cube. Projecting the rounded state back to this cube after each call keeps
subsequent inputs in the domain where the error estimates apply.

The evaluator rounds the coefficients, external input and each scalar
arithmetic result in a fixed order. It uses exact ReLU comparisons on
represented numbers and keeps the input in $[0,1]^d$. After initialization
and each complete module call, it clips the state to the normalized cube
using the representable endpoints $0$ and $1$. The exact trajectory
already lies in this cube, so clipping leaves it unchanged.

Under fixed-point arithmetic, the grid has step $2^{-p}$ and sufficient
integer range.
In binary floating point, we use rounding to nearest with $p$ significant
bits, smallest normal exponent $e_{\min}\le0$ and gradual underflow.
For an in-range value $v$, the absolute error bounds are $2^{-p}$ and
$2^{-p}\max\{|v|,2^{e_{\min}}\}$, respectively. The floating-point bound
follows from normal spacing and the uniform spacing of subnormal values.
The format, rounding rule and evaluation order are fixed before the
target is known.

\begin{proposition}[Sufficient precision for the approximation constructions]
\label[proposition]{prop:paper-rounded-frontier}
Let $\Phi$ be the approximant for \cref{thm:paper-main}, the single-window approximant of
Appendix~\ref{app:paper-sequence-upper}, or the multi-window approximant of
Appendix~\ref{app:paper-multi-window} with the clock normalization below. For any
$0<\varepsilon\le1$, either arithmetic convention admits a rounded
evaluator $\widehat\Phi$ with
\[
 \|\widehat\Phi-\Phi\|_\infty\le\varepsilon,\qquad
 p=O_d(T+\log(1/\varepsilon)).
\]
At most $O_d(\log(T+2))$ additional bits per scalar suffice for the sign
and integer or exponent range. In particular, $O_d(T)$ bits per scalar
suffice to attain error $O_d((JT)^{-1/d})$, $O_d(H(\sigma)^{-1/d})$, and $O_d(W(\sigma)^{-1/d})$
in the respective constructions. Storing the $O_d(J)$ coefficients (including the end maps) in this common
arithmetic format uses $O_d(JT)$ bits, whereas the $O_d(W)$ storage bound in
Appendix~\ref{sec:paper-dense-storage} uses a variable-length rational encoding.
\end{proposition}

\begin{lemma}[Rounding one map]
\label[lemma]{lem:paper-local-rounding}
For each construction, the exact modules and end maps have
Lipschitz constants bounded by a polynomial in $T$ on their bounded
input domains. Evaluating any one map with rounding at the same
represented input changes its output by at most $P_d(T)2^{-p}$
for some polynomial $P_d$. A polynomial in $T$ also bounds all
intermediate magnitudes, including products and partial sums.
\end{lemma}
\begin{proof}
\emph{Range.} By \cref{prop:paper-coefficient-bits}, the dense coefficients of the
multi-stage construction are bounded by a polynomial $M_d(T)$.
The gate in \cref{app:paper-sequence-upper} adds only the loading rank,
$B\le T$, $1/B$ and a bounded number of affine operations per coefficient,
so the same type of bound holds for the prescribed-sequence modules.
For the multi-window construction, the target-independent coefficients
are polynomially bounded and the block codes lie in $[0,2/3]$
(Appendix~\ref{sec:paper-dense-storage}). Depth and fan-in depend only on $d$.

If incoming activations are bounded by $A$, each product and partial sum
in the layer is bounded by $C_d(M_d(T)+1)(A+1)$. The factor can absorb
rounding, whose in-range result has magnitude at most $2|v|+1$.
Iterating the bound over the fixed number of layers gives a polynomial
range. Choose the format with room beyond this bound so that the same
induction also ensures no operation overflows. This uses
$O_d(\log(T+2))$ additional bits for fixed point. In floating point,
lower and upper exponents of magnitude
$O_d(\log(T+2))$ suffice.

\emph{One-map error.} Within this range, coefficient and scalar
rounding errors are at most a polynomial times $2^{-p}$. In each product, write
$av-\widehat a\widehat v=a(v-\widehat v)+(a-\widehat a)\widehat v$.
The first term propagates the incoming error by a polynomial factor.
The second term, the bias error and the arithmetic roundings add
at most a polynomial times $2^{-p}$. ReLU is nonexpansive.
Iterating across the layers proves the local estimate. The exact
cube projection can only reduce the distance to the exact state.
The same per-layer operator-norm bounds give the polynomial Lipschitz
constant.
\end{proof}

\begin{proof}[Proof of \cref{prop:paper-rounded-frontier}]
\Cref{lem:paper-local-rounding} controls one call. Iterating its polynomial
Lipschitz bound over $T$ calls would give a sufficient precision of order
$T\log(T+2)$ at the approximation scales in the proposition. To obtain
linear precision, we order the state registers so that a call amplifies
errors within each group by at most a constant depending only on $d$.
Polynomial factors occur only when errors pass to a later group.

\smallskip
\noindent\textbf{1. Dependencies within a module.}
In the raw coordinates of Appendix~\ref{app:paper-log-depth}, the final
clips are nonexpansive. With earlier groups fixed, the following
updates have Lipschitz constants depending only on $d$.
\begin{center}
\begin{tabularx}{\linewidth}{@{}L{.31\linewidth}Y@{}}
\toprule
State group & Update with earlier groups fixed \\
\midrule
Input, counters, directions and phase flags &
Reads only this group. Counter thresholds enter as translations.
Increments, carry rules and phase updates use constant gate radii
and $O_d(1)$ operations. \\
Shared spatial features $(A,D)$ &
Adds functions of the first group and clips, with Lipschitz constant
at most one in the features. \\
Registers of the shifted copies &
Uses fixed selectors. The digit reader is $12$-Lipschitz and
$M^{-1}\le1$, giving a constant bound in these registers. \\
\bottomrule
\end{tabularx}
\end{center}

\emph{Prescribed calls.} The single-window construction adds a leading
group with the loading flag $p_L$ and raw progress $k=Bc$, removing $p_L$
from the original control group. The updates
$k^+=k+\min\{C_{01}(j-k),p_L\}$ and
$\beta=1-p_L+\min\{C_{01}(j-k),p_L\}$ at loading rank $j$ have
Lipschitz constants independent of $B$. After the gate in
\eqref{eq:paper-sequence-update}, the flag update is
\[
 p_L^+=\rho(p_L-\beta)+\min\{(1-\zeta_j)p_L,\beta\},
\]
where $\zeta_j\in\{0,1\}$ marks the last load. This equals $p_L$ when
$\zeta_j=0$ and $\rho(p_L-\beta)$ when $\zeta_j=1$. It therefore reads
only the leading group and is at most $3$-Lipschitz in $(k,p_L)$ in the
maximum norm, independently of $B$. For any other raw
coordinate $x_i\in[a_i,a_i+h_i]$, the gate becomes
\[
 a_i+\rho(x_i-a_i-h_i\beta)+
 \min\{D_i^{\mathrm{raw}}(x)-a_i,h_i\beta\},
\]
where $D^{\mathrm{raw}}$ is the exact base update. Holding $\beta$
fixed, the two terms are nonexpansive in $x_i$ and
$D_i^{\mathrm{raw}}(x)$, respectively. Each original group thus retains
a constant Lipschitz bound in its own variables. The rounded projection
follows the entire gate, including the progress update.

\smallskip
\noindent\emph{Multi-window calls: exact clock.}
Use the gate radius specified in Appendix~\ref{sec:paper-dense-storage}.
Normalize the raw clock coordinates $r,D,a$ by the least power of two
at least $\max\{T,2\}$ and $k_0$ by the least power of two at least $Q$.
Clipping to these enlarged spans leaves the exact clock trajectory unchanged
and requires no additional layer. The clock rows read only clock channels.
Their coefficients are assembled from integers, the dyadic factor $1/K$,
the gate radius and the dyadic spans and reciprocals. At an integral raw
clock state, all products and partial sums on these paths, including the
slot-end test, are dyadic with numerator and denominator at most
$(T+2)^{C_d}$: the number of operations in a single call depends only on $d$.
Taking $p\ge C'_d\log_2(T+2)$ and, for floating point, a lower exponent
sufficiently far below zero to represent these dyadics exactly, makes every
such operation exact. Induction from the exact initializer therefore keeps
the clock and its Boolean flags identical in both executions. No exactness
is required of flags computed from the data.

\noindent\begin{minipage}{\linewidth}
\emph{Multi-window calls: data registers.}
With the clock fixed, the following order separates sensitivity to a
register's own error from errors passed on by earlier registers. The bounds
hold on the entire clipped data box.
\begin{center}
\begin{tabularx}{\linewidth}{@{}lY@{}}
\toprule
Raw registers & Dependence with earlier registers fixed \\
\midrule
$X$ & Carried unchanged.\\
$(w_k,b_k)$ & Takes maxima with candidates determined by $X$; nonexpansive.\\
$z$ & Reads pending words; the shift $4z-\operatorname{dig}_4(z)$ is at most $16$-Lipschitz.\\
$(o,m)$ & Reads the digit from $z$; header doubling has slope at most two.\\
$(c_i,v_i)$ & Reads $m$; traversal tests have dimension-only slopes and the motion gate has a fixed clock flag.\\
$q$ & Header doubling has slope at most two; increments read digits and traversal flags.\\
$(y_k)$ & In $y_k+G_b(q-y_k)$ the flag is independent of $y_k$, and $G_b$ is at most two-Lipschitz in its argument.\\
\bottomrule
\end{tabularx}
\end{center}
\end{minipage}\par
In particular, a large slope in selecting a pending word can affect the
digit register. The pending word evolves independently of that register,
so this factor enters only when an error passes from one group to another.

\smallskip
\noindent\textbf{2. Propagate the errors.}
Each output group depends only on itself and earlier groups.
The between-group Lipschitz constants are bounded by a polynomial
$Q_d(T)\ge1$ by \cref{lem:paper-local-rounding} and the polynomial
bounds on raw spans and their reciprocals. Identity padding satisfies
the same bounds. Let $e_i$ be the infinity-norm difference between two states in group $i$,
measured in raw coordinates. Then for some constant $a_d$,
\[
 e_i^+\le a_de_i+Q_d(T)\sum_{h<i}e_h .
\]
Set $\lambda=1+2Q_d(T)$. In the weighted norm $\max_i\lambda^{-(i-1)}e_i$,
the earlier groups contribute at most $Q_d(T)/(\lambda-1)=1/2$, so each exact
call is $C_d$-Lipschitz with $C_d\ge2$ independent of $T$. For multi-window
calls the estimate uses the identical clock values established in Step~1.
With at most seven groups, conversion to and from the normalized infinity
norm costs only a polynomial factor.

\smallskip
\noindent\textbf{3. Choose the precision.}
In the common norm, the error $u_t$ after call $t$ satisfies
$u_{t+1}\le C_du_t+P_d(T)2^{-p}$. The first term propagates the
previous error, and the second bounds the rounding error at the
same projected input by \cref{lem:paper-local-rounding}. Input rounding
and initialization give $u_0\le P_d(T)2^{-p}$. Enlarging the polynomial
to include norm conversion and readout, after at most $T$ calls we have
\[
 \|\widehat\Phi-\Phi\|_\infty\le P_d(T)C_d^T2^{-p}.
\]
Choose $p$ large enough for the clock and for
$p\ge T\log_2 C_d+\log_2(P_d(T)/\varepsilon)$. For each construction, take $\varepsilon$ equal to its exact
error scale. Since $1\le H(\sigma)\le W(\sigma)\le JT\le T^2$, we have
$\log(1/\varepsilon)=O_d(\log(T+2))$, so $O_d(T)$ bits per scalar suffice.
\end{proof}

\paragraph{Precision needed at the full frontier.}
Consider a deterministic evaluator with $P=O_d(J)$ coefficient words
of common bit length $b_{\mathrm{word}}$ that specify all target-dependent
choices. For a fixed design and arithmetic there are at most
$2^{b_{\mathrm{word}}P}$ output functions. By
\cref{lem:paper-capacity-error}, its worst-case uniform error is at least
\begin{equation}
 c_d(1+b_{\mathrm{word}}P)^{-1/d}.
 \label{eq:paper-rounded-lower}
\end{equation}
Attaining error at most $A(JT)^{-1/d}$ therefore requires
$b_{\mathrm{word}}=\Omega_{d,A}(T)$ for large $T$. This rules out the full frontier at fixed precision
regardless of call order. The count depends only on the number of coefficient
bits, however, and does not distinguish when those coefficients are first
used. A rounded-execution lower bound matching the $W(\sigma)^{-1/d}$
upper bound of \cref{prop:paper-rounded-frontier} remains open. These estimates specify the required representation precision;
the computational cost of arithmetic at that precision depends on the
implementation.
\par\endgroup

\section{\appendixtitle{A training comparison of call orders}}
\label{app:paper-call-order-experiment}
\begingroup\par
The example in \cref{eq:paper-same-count-sequences} compares the best
approximation attainable under each order. To examine how call order affects
the approximation obtained through training, we fit affine-ReLU modules under $\sigma_A$
and $\sigma_B$ with matching parameter counts and per-module call counts.

\paragraph{Targets.}
We use three signed 100-peak targets in each of $d=2$ and $d=3$.
On a partition with $q_i$ cells along coordinate $i$, the unscaled
function on cell $\boldsymbol{k}$ is
\[
 a_{\boldsymbol{k}}\bigl[1-2\max_{1\le i\le d}
                  |q_i x_i-k_i-1/2|\bigr]_+ .
\]
The pyramids vanish at the cell boundaries. We draw the signed heights
uniformly in $[-1,1]$. The same heights
fill $10\times10$ cells in two dimensions and $5\times5\times4$ cells
in three. For each draw, we rescale and shift the two-dimensional
target to match the mean and standard deviation of the test function
in \citet[Section~4.1]{zhang2023compositions} on the training inputs.
We then match the three-dimensional target to these same statistics
on its training inputs.
For evaluation and visualization, we normalize each scaled-and-shifted
target by the corresponding two-dimensional Lipschitz bound; the reported
residuals use the same factor. This bounds both the absolute value and the
Lipschitz constant of each normalized target by one.
\Cref{fig:paper-target-example} shows one of the normalized 2D targets.

\begin{figure}[!htbp]
\centering
\includegraphics[width=\linewidth]{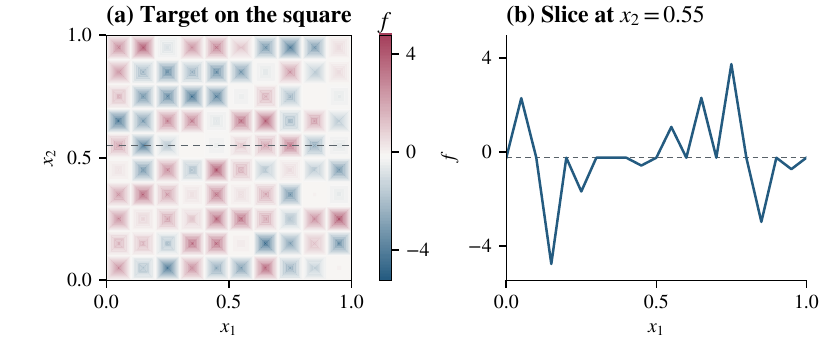}
\caption{{One normalized 100-peak target used in the two-dimensional
experiment. The map shows the varying signs and heights across the $10\times10$
cells. The dashed line in (a) locates the slice in (b), where the horizontal
guide marks the common cell-boundary value. Values are in units of $10^{-2}$.}}
\label{fig:paper-target-example}
\end{figure}

\paragraph{Paired fits.}
We compare $(J,T)=(4,16),(5,25),(6,36)$. Each model has a width-32 state,
an affine input and scalar readout, and $J$ stored updates
$G_j(z)=\rho(W_jz+b_j)$. We initialize each module with zero bias and
identity plus $0.1$ times the default linear weight initialization.
We run five paired fits per target. Across seeds, the initial weights and
sampled minibatch sequences vary, while the $8{,}192$ uniform training inputs
are generated once with a separate fixed data seed. The target function and
evaluation grid also remain fixed. Within each seed, both orders start from
identical weights and use the same training inputs and minibatch indices,
with batches of size $256$. Each order is fitted
separately by minimizing mean squared error. We run $10{,}000$ Adam
updates with gradient norm clipped at $1$. The learning rate follows
cosine decay from $10^{-3}$ to $10^{-4}$ for the first $3{,}000$ updates
and stays at $10^{-4}$ thereafter. We evaluate the final fits on the
training inputs and on separate grids of $201^2$ and $41^3$ points
in two and three dimensions, respectively. The fits use PyTorch 2.11.0 on CPU.

\paragraph{Reporting variability.}
For each budget and seed, we average each metric over the three fixed targets,
then compute the mean and sample standard deviation across the five seeds.
The same seeds and batch sequences are reused across targets, so the fifteen
fits are not treated as independent repetitions.
\Cref{tab:paper-call-order-experiment} reports mean errors and their standard deviations, and
\cref{tab:paper-call-order-paired-variability} reports the paired differences
$e_A-e_B$, computed within each seed before summarizing across seeds.
Positive differences favor $\sigma_B$.

\begin{table}[!t]
\centering\small
\setlength{\tabcolsep}{4pt}\renewcommand{\arraystretch}{1.15}
\begin{threeparttable}
\caption{{Call-order comparison: mean errors and seed-to-seed variability after $10{,}000$ training updates.}}
\label{tab:paper-call-order-experiment}
\begin{tabular}{@{}cc*{4}{c}@{\hspace{10pt}}*{4}{c}@{}}\toprule
 & & \multicolumn{4}{c}{Training inputs} & \multicolumn{4}{c}{Test grid}\\
\cmidrule(lr){3-6}\cmidrule(lr){7-10}
\multirow{2}{*}{$d$} & \multirow{2}{*}{$(J,T)$} & \multicolumn{2}{c}{RMSE} & \multicolumn{2}{c}{Max. error} & \multicolumn{2}{c}{RMSE} & \multicolumn{2}{c}{Max. error}\\
\cmidrule(lr){3-4}\cmidrule(lr){5-6}\cmidrule(lr){7-8}\cmidrule(lr){9-10}
 & & $\sigma_A$ & $\sigma_B$ & $\sigma_A$ & $\sigma_B$ & $\sigma_A$ & $\sigma_B$ & $\sigma_A$ & $\sigma_B$\\\midrule
\multirow{3}{*}{$2$} & $(4,16)$ & \shortstack{$6.567$\\$\pm 0.521$} & \shortstack{$\mathbf{6.175}$\\$\pm 0.257$} & \shortstack{$33.965$\\$\pm 2.221$} & \shortstack{$\mathbf{30.348}$\\$\pm 1.810$} & \shortstack{$6.787$\\$\pm 0.493$} & \shortstack{$\mathbf{6.413}$\\$\pm 0.261$} & \shortstack{$38.612$\\$\pm 3.158$} & \shortstack{$\mathbf{34.762}$\\$\pm 1.459$}\\[3pt]
 & $(5,25)$ & \shortstack{$6.144$\\$\pm 0.728$} & \shortstack{$\mathbf{5.461}$\\$\pm 0.279$} & \shortstack{$32.341$\\$\pm 3.803$} & \shortstack{$\mathbf{28.733}$\\$\pm 1.853$} & \shortstack{$6.430$\\$\pm 0.673$} & \shortstack{$\mathbf{5.773}$\\$\pm 0.276$} & \shortstack{$36.761$\\$\pm 3.681$} & \shortstack{$\mathbf{33.427}$\\$\pm 3.040$}\\[3pt]
 & $(6,36)$ & \shortstack{$5.677$\\$\pm 0.621$} & \shortstack{$\mathbf{5.131}$\\$\pm 0.440$} & \shortstack{$29.051$\\$\pm 4.093$} & \shortstack{$\mathbf{27.175}$\\$\pm 1.210$} & \shortstack{$5.982$\\$\pm 0.591$} & \shortstack{$\mathbf{5.475}$\\$\pm 0.375$} & \shortstack{$34.579$\\$\pm 3.849$} & \shortstack{$\mathbf{32.578}$\\$\pm 0.994$}\\[3pt]
\midrule
\multirow{3}{*}{$3$} & $(4,16)$ & \shortstack{$5.962$\\$\pm 0.278$} & \shortstack{$\mathbf{5.489}$\\$\pm 0.217$} & \shortstack{$30.526$\\$\pm 2.283$} & \shortstack{$\mathbf{29.924}$\\$\pm 1.436$} & \shortstack{$7.090$\\$\pm 0.235$} & \shortstack{$\mathbf{6.619}$\\$\pm 0.210$} & \shortstack{$44.005$\\$\pm 2.174$} & \shortstack{$\mathbf{43.332}$\\$\pm 2.344$}\\[3pt]
 & $(5,25)$ & \shortstack{$5.440$\\$\pm 0.223$} & \shortstack{$\mathbf{4.961}$\\$\pm 0.119$} & \shortstack{$30.627$\\$\pm 2.396$} & \shortstack{$\mathbf{28.247}$\\$\pm 0.544$} & \shortstack{$6.743$\\$\pm 0.195$} & \shortstack{$\mathbf{6.225}$\\$\pm 0.082$} & \shortstack{$43.140$\\$\pm 0.865$} & \shortstack{$\mathbf{40.762}$\\$\pm 2.862$}\\[3pt]
 & $(6,36)$ & \shortstack{$5.336$\\$\pm 0.416$} & \shortstack{$\mathbf{4.973}$\\$\pm 0.097$} & \shortstack{$30.325$\\$\pm 2.998$} & \shortstack{$\mathbf{29.217}$\\$\pm 1.630$} & \shortstack{$6.705$\\$\pm 0.377$} & \shortstack{$\mathbf{6.238}$\\$\pm 0.110$} & \shortstack{$42.956$\\$\pm 3.092$} & \shortstack{$\mathbf{41.729}$\\$\pm 3.963$}\\[3pt]
\bottomrule\end{tabular}
\begin{tablenotes}[flushleft]\footnotesize
\item Entries show the mean above $\pm$ sample SD, in units of $10^{-3}$. Each seed is first averaged over the three fixed targets; SD is across five seeds. Bold marks the lower mean within each A/B pair. Max. error is the maximum absolute error computed for each fit before averaging.
\end{tablenotes}\end{threeparttable}\end{table}

\begin{table}[!t]
\centering\small
\setlength{\tabcolsep}{9pt}\renewcommand{\arraystretch}{1.15}
\begin{threeparttable}
\caption{{Paired variability in the call-order comparison after $10{,}000$ training updates.}}
\label{tab:paper-call-order-paired-variability}
\begin{tabular}{@{}cc*{4}{c}@{}}\toprule
 & & \multicolumn{2}{c}{Training inputs} & \multicolumn{2}{c}{Test grid}\\
\cmidrule(lr){3-4}\cmidrule(lr){5-6}
$d$ & $(J,T)$ & RMSE & Max. error & RMSE & Max. error\\\midrule
\multirow{3}{*}{$2$} & $(4,16)$ & $0.392\pm 0.414$ & $3.616\pm 2.270$ & $0.375\pm 0.401$ & $3.849\pm 3.099$\\[3pt]
 & $(5,25)$ & $0.683\pm 0.634$ & $3.608\pm 3.485$ & $0.657\pm 0.544$ & $3.334\pm 3.524$\\[3pt]
 & $(6,36)$ & $0.546\pm 0.457$ & $1.876\pm 3.308$ & $0.507\pm 0.417$ & $2.001\pm 3.609$\\[3pt]
\midrule
\multirow{3}{*}{$3$} & $(4,16)$ & $0.473\pm 0.231$ & $0.602\pm 1.052$ & $0.471\pm 0.183$ & $0.673\pm 2.408$\\[3pt]
 & $(5,25)$ & $0.479\pm 0.147$ & $2.380\pm 2.010$ & $0.518\pm 0.146$ & $2.378\pm 3.317$\\[3pt]
 & $(6,36)$ & $0.363\pm 0.470$ & $1.108\pm 4.178$ & $0.467\pm 0.469$ & $1.227\pm 5.904$\\[3pt]
\bottomrule\end{tabular}
\begin{tablenotes}[flushleft]\footnotesize
\item Entries show the paired difference $e_A-e_B$, mean $\pm$ sample SD, in units of $10^{-3}$; positive values favor B. Each seed is first averaged over the three fixed targets; sample SD is across five paired seed averages.
\end{tablenotes}\end{threeparttable}\end{table}

\paragraph{Results.}
The earlier-access order $\sigma_B$ lowers mean test-grid RMSE by
$5.5$--$10.2\%$ and mean test-grid maximum error by $1.5$--$10.0\%$
across the six settings. These results are consistent with the direction
of the theoretical call-order comparison. The RMSE advantage is generally
clearer relative to its seed-to-seed variation, while the maximum-error
advantage is less consistent, particularly in 3D.

\paragraph{Training effects.}
The observed advantage does not grow consistently with the budget.
These experiments measure trained errors on three fixed targets, whereas
the theoretical rates describe best worst-case approximation over the
function class. Optimization may also affect how the additional capacity
is used as the networks become deeper.
Increasing $T$ makes the unrolled network deeper, so gradients pass through
a longer composition of modules. The fully connected affine--ReLU blocks
use no residual connections or normalization, while every budget receives
the same $10{,}000$ updates with near-identity initialization, gradient clipping,
and learning-rate decay. Deeper networks can therefore be harder to optimize,
so additional approximation capacity and differences between call orders
may not be fully reflected in the trained errors.
{This experiment does not separate differences in approximation
capability from differences in optimization difficulty; both may contribute
to the observed gap between the two call orders.}

The training objective may also contribute to the maximum-error variability.
Minibatch mean-squared error targets average error rather than directly
constraining the maximum error. Different runs can leave different local
residuals, making maximum error more variable even when average errors are
similar.
\par\endgroup

\end{document}